\documentclass[11pt,letterpaper]{article}
\usepackage[T1]{fontenc}
\usepackage{lmodern}
\usepackage[margin=1in]{geometry}
\usepackage{graphicx,booktabs,amsmath,amssymb,array,multirow}
\usepackage{microtype}
\usepackage{adjustbox}
\usepackage{caption}
\usepackage[dvipsnames]{xcolor}
\usepackage{tikz}
\usepackage{pgfplots}\pgfplotsset{compat=1.18}\usetikzlibrary{calc}%
\usetikzlibrary{arrows.meta,positioning,shapes.geometric,decorations.pathreplacing}
\usepackage[numbers,sort&compress]{natbib}
\definecolor{cvprblue}{rgb}{0.21,0.49,0.74}
\usepackage[breaklinks,colorlinks,allcolors=cvprblue]{hyperref}
\graphicspath{{figures/}}
\newcommand{\method}{EviForensics}
\newcommand{\rgb}{\mathbf{X}}
\newcommand{\evid}{\mathcal{E}}
\newcommand{\suppmat}{the appendix}

\newcommand{\Thissupp}{This appendix}
\newcommand{\mainpaper}{the main text}

\title{EviForensics: Do Forensic Reasoners Check the Image?\\Evidence-Grounded Detection, Localization, and Explanation}
\author{
  Abhineet Kumar Pandey \qquad Ming-Ching Chang\\
  University at Albany, SUNY\\
  \texttt{\{apandey,mchang2\}@albany.edu}
}
\date{}

\begin{document}
\maketitle

\begin{abstract}
Forensic vision-language models (VLMs) are judged by clean accuracy and fluent reports, yet neither reveals whether a model actually inspected the image or simply repeated the evidence it was handed. We introduce \method{}, an auditable detector-plus-reasoner pipeline, together with a paired counterfactual protocol (845 base images, 7,367 variants) that fixes the image and label while altering scores, spatial evidence, or textual advice. The protocol shows that an evidence-conditioned reasoner does not check the image by default: contradicting only the printed score drops our Qwen2.5-VL reasoner from 89.3\% to 12.7\%, whereas graying out the image leaves it at 89.2\%, and a single misleading sentence costs general-purpose VLMs 19--50 points. Out-of-fold conflict supervision reduces this reliance, raising accuracy under fully swapped evidence from 10.7\% to 82.2\% (20.5\% to 75.6\% on held-out CASIA v1) while keeping reports consistent with the evidence they cite; graying the image now costs 19.3 points instead of 0.1, while clean accuracy falls from 89.3\% to 85.0\%. To supply reliable evidence, we build a localizer that fuses a learned noise stream with frozen CLIP and Depth-Anything-V2 features at native resolution (31.7M trained parameters, 0.14\,s per image). On identical images from 14 dataset-held-out sets it surpasses five released detectors in mean image AUC (0.861 vs.\ at most 0.750) and pixel F1 (0.512 vs.\ at most 0.484), and it outperforms SIDA and So-Fake-R1 in detection on their own benchmarks. A companion scene-text model that compares the words within an image leads on in-domain text (OSTF image AUC 0.966 vs.\ 0.709) and ranks edited words best on held-out text. Finally, calibrated supervision and detector-guarded routing lift the reasoner's held-out accuracy from 72.4\% to match, not exceed, its detector's 81.0\%, with the VLM deciding only the 12\% of images in an uncertain score band. Removing the training overlap found by a verified source audit changes the localizer's image AUC by at most 0.007 on any set. Code, trained models, and the counterfactual benchmark will be publicly released.

\end{abstract}

\section{Introduction}
An analyst examining a suspicious image needs a verdict, a location, the likely manipulation, and an explanation grounded in observable evidence. Dense forensic detectors answer the first two questions from low-level traces \cite{wu2019mantra,dong2022catnet,guillaro2023trufor}; forensic vision-language models (VLMs) add region descriptions and structured reports \cite{forgerygpt,fakeshield,sida,forgerysleuth,sofake,legion,fakevlm}. Yet a fluent report and a correct verdict do not show that the model checked the image against the evidence it was given. We ask directly: \emph{do forensic reasoners check the image?}

Consider a reasoner that receives an image, a localization map, and a manipulation probability. High clean accuracy is consistent with two very different behaviors: verifying the evidence against the pixels, or copying the probability printed in the prompt. The two coincide under standard evaluation and diverge exactly when it matters: when the detector errs, when evidence is attached to the wrong image, or when untrusted text contradicts the pixels.

\method{} makes this distinction measurable. A frozen multi-task localizer supplies a mask, an image score, and uncertainty; a shared evidence builder renders overlays, crops, and a compact forensic summary; and a LoRA-adapted Qwen2.5-VL-7B \cite{qwen25vl,hu2022lora} writes a structured report. Because every intermediate output is recorded, we can intervene on one evidence channel at a time and compare the reasoner with its own detector on identical images.

\begin{figure*}[t]
\centering
\includegraphics[width=.84\linewidth]{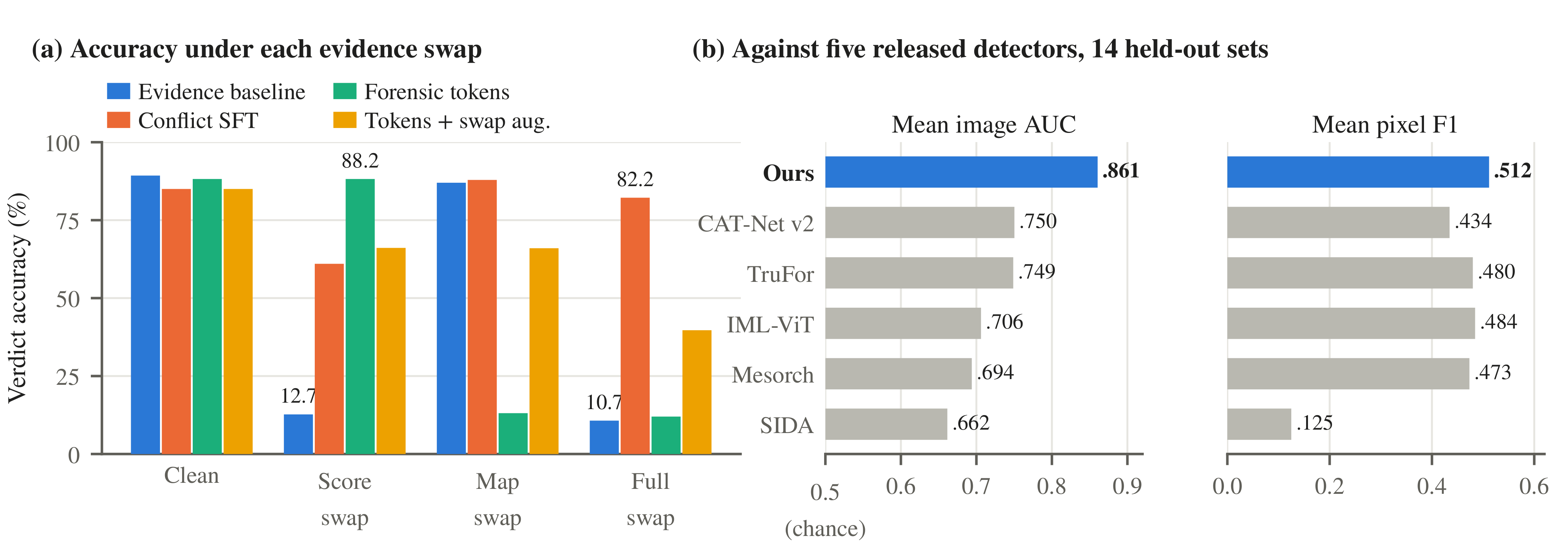}
\caption{\textbf{EviForensics at a glance.} (a) Contradicting only the printed score collapses an evidence-conditioned reasoner (89.3\% $\rightarrow$ 12.7\%); conflict supervision restores accuracy under fully swapped evidence (82.2\%), and forensic tokens are unaffected by score swaps (88.2\%) but not by map swaps (13.1\%). (b) On identical images of 14 dataset-held-out sets, our localizer leads five released detectors in mean image AUC and pixel F1 (Table~\ref{tab:imgmanip}).}
\label{fig:teaser}
\end{figure*}

By default, an evidence-conditioned reasoner does not check the image, and the protocol measures the gap precisely. On 685 in-domain images, contradicting only the printed probability lowers accuracy by 76.6 percentage points (pp), whereas swapping the spatial evidence costs 2.3 pp and graying the image 0.1 pp: the reasoner reads the score, not the picture (Fig.~\ref{fig:teaser}a). One misleading sentence costs general-purpose Qwen2.5-VL, InternVL3, and LLaVA-OneVision 19--50 pp. Targeted supervision reduces this reliance: out-of-fold conflict supervision raises accuracy under fully swapped evidence from 10.7\% to 82.2\% (20.5\% to 75.6\% on held-out CASIA v1), and learned forensic tokens eliminate the accuracy loss under score swaps but shift the dependence to the localizer's features (13.1\% under map swaps), with paired accounting of each change's clean-data cost.

A reasoner that checks its evidence is only as useful as that evidence, so we also advance the detector. Our localizer augments a SegFormer backbone with a learned forensic noise stream, frozen CLIP and Depth-Anything-V2 features, and native-resolution tiling. On identical images of 14 dataset-held-out sets it outperforms five released detectors (TruFor, CAT-Net v2, Mesorch, IML-ViT, SIDA) in mean image AUC (0.861 vs.\ at most 0.750) and pixel F1 (0.512 vs.\ at most 0.484) at 0.14\,s per image, with the largest gains on generated and inpainted content (Fig.~\ref{fig:teaser}b), and it detects better than SIDA and So-Fake-R1 on their own benchmarks, including unseen So-Fake-OOD. For scene text, where a single edited word leaves weak pixel evidence, a companion model compares words within the image; it leads every metric on in-domain text and ranks edited words best on held-out text. Finally, calibrated supervision and detector-guarded routing raise the reasoner's held-out accuracy from 72.4\% to match its detector's 81.0\% while the VLM decides only the 12\% of images in an uncertain score band, at 8--16$\times$ lower cost than deciding every image.

Our contributions are:
\begin{itemize}
\item A paired counterfactual protocol that isolates numeric, spatial, and textual evidence dependence (845 base images, 7,367 variants), revealing a 76.6 pp score shortcut in an evidence-conditioned reasoner and, across five models, interface-dependent text priming.
\item Targeted mitigations with paired error accounting: conflict supervision (full-swap accuracy 10.7\% $\rightarrow$ 82.2\%), forensic feature tokens (no score-swap loss), and token-swap augmentation (map-swap accuracy 13.1\% $\rightarrow$ 66.0\%).
\item A noise-, depth-, and semantics-augmented localizer that leads five released detectors on identical images of 14 held-out sets and SIDA and So-Fake-R1 on their detection benchmarks, backed by a verified source audit; and a scene-text model that leads every metric on in-domain text and ranks edited words best on held-out text.
\item Detector-guarded reasoning (calibrated supervision, validation-chosen routing, band-focused SFT, open-reasoning data) that reaches detector-level held-out accuracy with the VLM deciding only 5.5--12.4\% of images, evaluated by fixes and breaks over three seeds.
\end{itemize}

\section{Related Work}
\noindent
{\bf Manipulation detection and localization.}
ManTra-Net \cite{wu2019mantra} and SPAN \cite{hu2020span} learn anomalous local features. CAT-Net \cite{dong2022catnet,kwon2022catnetv2} models compression artifacts; MVSS-Net \cite{chen2021mvssnet} combines complementary views and scales; ObjectFormer \cite{wang2022objectformer} models relationships across image content. TruFor \cite{guillaro2023trufor} combines RGB and noise-sensitive evidence with reliability estimates. Our noise stream follows the same principle with SRM \cite{fridrich2012srm} and constrained \cite{bayar2018constrained} filters.

\smallskip
\noindent
{\bf Forensic multimodal models.}
ForgeryGPT \cite{forgerygpt}, FakeShield \cite{fakeshield}, SIDA \cite{sida}, and ForgerySleuth \cite{forgerysleuth} connect multimodal interpretation with authenticity assessment and localization; So-Fake-R1 \cite{sofake} trains a VLM with reinforcement learning to detect, localize (box prompts to SAM2), and explain; LEGION \cite{legion} grounds and explains artifacts of fully synthetic images, and FakeVLM \cite{fakevlm} explains synthetic-image artifacts. Zero-shot VLMs have also been evaluated on scene-text manipulation \cite{textmanipvlm}. Unlike these systems, we test whether a verdict changes when a single evidence channel changes with the image fixed, and we measure every reasoner against its own detector.

\smallskip
\noindent
{\bf Visual priors and grounding.}
Rethinking VLMs \cite{rethinkvlm} identifies semantic-plausibility biases; we extend the question to score obedience, priming, and swapped evidence. LISA \cite{lisa} links a segmentation token to mask prediction, which we adapt to a forensic feature map.

\section{Method}
\label{sec:method}
\subsection{An auditable forensic pipeline}
Let $\rgb\in\mathbb{R}^{H\times W\times3}$ be an image, $y\in\{0,1\}$ its authenticity label, $\mathbf{M}$ a manipulation mask when available, and $\mathbf{W}$ a pixel-validity mask. The pipeline computes
\begin{align}
 (\mathbf{P},\mathbf{B},\mathbf{U},p,c,\mathbf{F})&=g_\theta(\rgb),\label{eq:loc}\\
 \evid&=h(\rgb,\mathbf{P},p,c;\tau),\label{eq:evidence}\\
 \hat r&=q_\phi(\rgb,\evid).\label{eq:reason}
\end{align}
Here $g_\theta$ produces manipulation probabilities $\mathbf{P}$, boundaries $\mathbf{B}$, pixel uncertainty $\mathbf{U}$, an image probability $p$, confidence $c$, and fused features $\mathbf{F}$. The deterministic function $h$ builds the evidence package, and $q_\phi$ outputs a JSON verdict, confidence, manipulation type, regions, evidence check, and explanation. The same evidence builder serves instruction data and inference.

\begin{figure*}[p]
\centering
\captionsetup{font=small}
\input{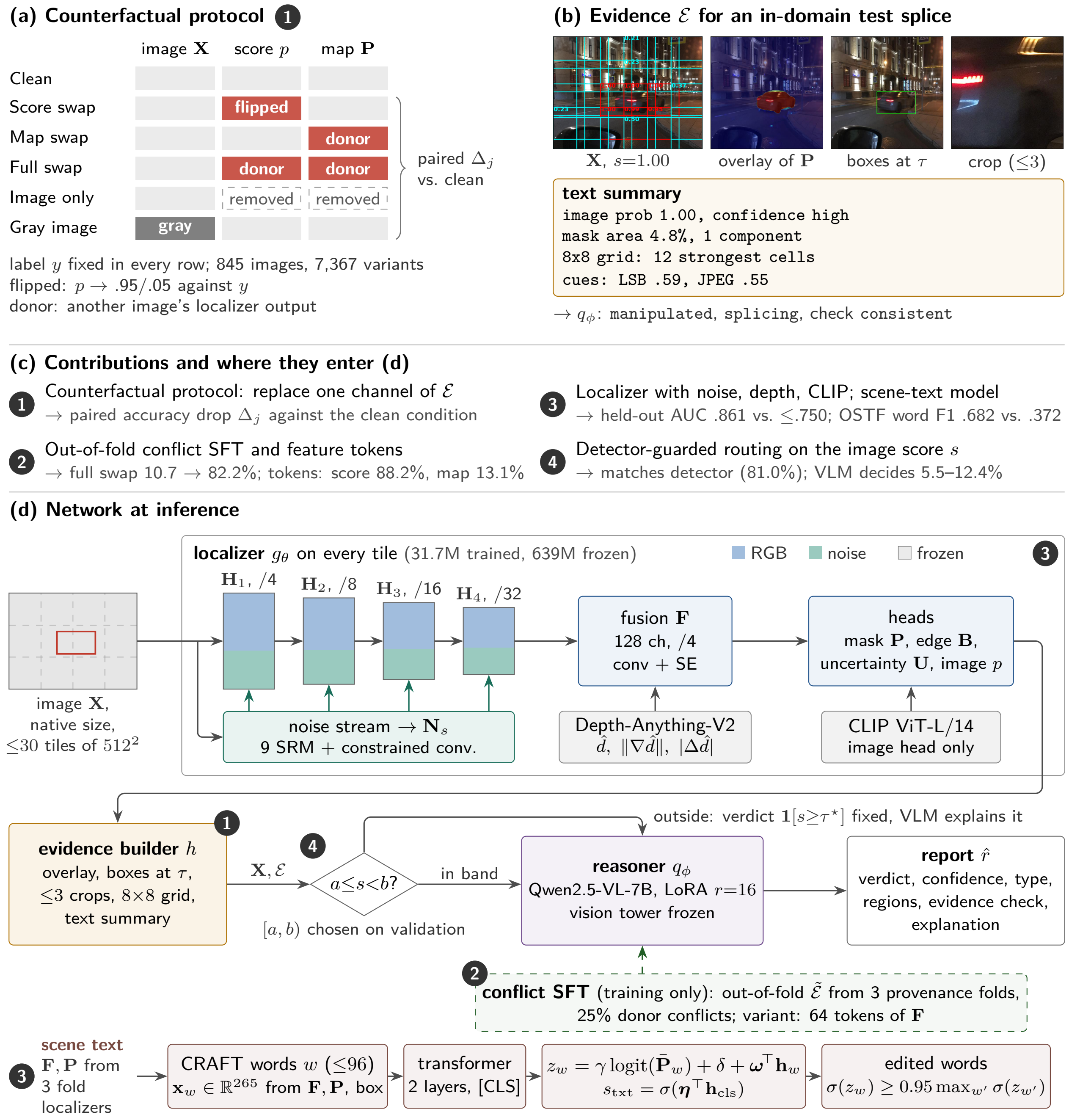}
\caption{\textbf{EviForensics: protocol, evidence, and system.}
\textbf{(a)}~The counterfactual protocol: each condition flips, swaps in a donor's, or removes one input of the reasoner (or grays the image) while the label stays fixed, and accuracy changes are paired per image (results: Fig.~\ref{fig:teaser}a, Table~\ref{tab:counterfactual}).
\textbf{(b)}~The evidence $\mathcal E$ for an in-domain test splice: tile scores, mask overlay, boxes, crops, and the text summary the reasoner reads.
\textbf{(c)}~Our four contributions; each number marks where it enters the network.
\textbf{(d)}~At inference each $512^2$ tile passes a SegFormer-B2 whose four stages are gated per pixel with a noise stream (Eq.~5), fused with frozen depth features and decoded into mask, boundary, uncertainty, and image heads (frozen CLIP enters the image head only). The deterministic builder $h$ turns these outputs into $\mathcal E$; inside a validation-chosen band of the image score $s$ the reasoner decides, outside it the localizer verdict is fixed and the reasoner only explains it. Conflict SFT (dashed) acts only in training. On text images, a scene-text model compares CRAFT words using the localizer's features and flags words relative to the strongest one (Eqs.~10--11).}
\label{fig:pipeline}
\end{figure*}

\subsection{Localizer}
\label{sec:localizer}
Our localizer and an earlier \emph{high-pass localizer} share a SegFormer-B2 encoder \cite{xie2021segformer} (ADE20K initialization) whose four stages $\{\mathbf H_s\}_{s=1}^4$ (strides 4--32) and coarse decoder logits $\mathbf Z_c$ are fused at stride four into 128 channels. Mask, boundary, image, and uncertainty heads share the fused map $\mathbf F$; the mask head predicts a correction to $\mathbf Z_c$. The counterfactual study, which measures the reasoner rather than the detector, uses the high-pass localizer (an RGB branch and a high-pass branch on $\rgb-\operatorname{AvgPool}_5(\rgb)$, concatenation fusion, avg+max pooled image head); all detection, scene-text, and routing results use \emph{our localizer}, which adds a noise stream with gated fusion, a semantic image head with a consistency loss, native-resolution inference, and depth evidence (``w/o depth'' denotes the ablation without it).

\smallskip
\noindent
{\bf Noise stream and gated fusion.}
On the un-normalized 0--255 image (in float32), fixed SRM kernels $\mathbf K_k$ \cite{fridrich2012srm} and a constrained convolution $\mathbf C$ \cite{bayar2018constrained} give the residual input
\begin{equation}
\mathbf R=\big[\operatorname{clip}_{\pm3}(\mathbf K_k*\rgb)/3\big]_{k=1}^{9}\Vert\big[\operatorname{clip}_{\pm12}(\mathbf C*\rgb)/3\big],
\end{equation}
where each $\mathbf C$ kernel has centre tap $-1$ and its other taps a softmax over free parameters (summing to 1), so each kernel sums to zero and smooth image content cancels by construction. A residual CNN maps $\mathbf R$ to $\{\mathbf N_s\}$ at the four SegFormer strides. At every stage, with $1{\times}1$ projections $\psi$,
\begin{align}
\mathbf G_s&=\sigma\big(\operatorname{conv}_{3\times3}[\psi^r_s(\mathbf H_s)\Vert\psi^n_s(\mathbf N_s)]\big),\nonumber\\
\tilde{\mathbf H}_s&=\operatorname{SE}\big(\mathbf G_s\odot\psi^r_s(\mathbf H_s)+(1-\mathbf G_s)\odot\psi^n_s(\mathbf N_s)\big),
\end{align}
a per-pixel, per-channel choice between RGB and noise evidence followed by squeeze-and-excitation.

\smallskip
\noindent
{\bf Depth evidence.}
Our localizer runs a frozen Depth-Anything-V2-L \cite{yang2024depthv2} and fuses its last encoder features and three geometry maps of the predicted relative depth $d$, standardized per image, $[\hat d,\ \lVert\nabla\hat d\rVert,\ |\Delta\hat d|]$; splices and object insertions can break depth continuity. The fused map is
$\mathbf F=\operatorname{SE}\big(\operatorname{conv}[\tilde{\mathbf H}_{1..4}\Vert\mathbf F_{\rm rgb}\Vert\mathbf D_{\rm feat}\Vert\mathbf D_{\rm geo}\Vert\mathbf Z_c]\big)$, all resized to stride four.

\smallskip
\noindent
{\bf Image head and objective.}
The image logit reads attention-pooled deepest RGB+noise features, mask-weighted and average pooling of $\mathbf F$, three statistics of the detached mask ($\mathbf P$'s top-0.1\% mean, mean, maximum), and a projected frozen CLIP ViT-L/14 \cite{radford2021clip} embedding. Training minimizes, over valid pixels,
\begin{align}
\mathcal{L}_{\rm loc}={}&\mathcal{L}_{\rm mask}+0.25\mathcal{L}_{\rm bnd}
+0.30\mathcal{L}_{\rm img}+0.10\mathcal{L}_{\rm unc}\nonumber\\
&+0.15\mathcal{L}_{\rm coarse}+0.25\mathcal{L}_{\rm cons},\label{eq:loss}\\
\mathcal{L}_{\rm mask}={}&0.5\mathcal{L}_{\rm BCE}+0.4\mathcal{L}_{\rm Dice}+0.1\mathcal{L}_{\rm focal},\nonumber\\
\mathcal L_{\rm cons}={}&\operatorname{BCE}\!\Big(\tfrac1k\textstyle\sum_{u\in\operatorname{top}_k}\mathbf Z(u),\,y\Big),\quad k=\lceil10^{-3}HW\rceil,\nonumber
\end{align}
with focal \cite{lin2017focal} and heteroscedastic uncertainty \cite{kendall2017uncertainties} terms. $\mathcal L_{\rm cons}$ asks the strongest 0.1\% of mask logits to agree with the image label, suppressing isolated false alarms on authentic images; image-only labels have $\mathbf W=0$ and are excluded from pixel terms. The high-pass localizer omits $\mathcal L_{\rm cons}$.

\smallskip
\noindent
{\bf Native-resolution inference.}
Our localizer tiles an image at native resolution into up to 30 windows $\{\rgb_t\}$ of 512 pixels; masks are stitched and the image score is
$s(\rgb)=\max_t p(\rgb_t)$, with decision $\mathbf 1[s\ge\tau^\star]$ and $\tau^\star$ maximizing balanced accuracy on validation.

\subsection{Evidence and reasoner}
\label{sec:reasoner}
At pixel threshold $\tau$, connected components give boxes and up to three crops; an $8\times8$ grid serializes the 12 strongest cells. The summary holds mask statistics, the image probability and confidence, and regional cue descriptors (compression and noise-residual proxies). The reasoner receives the RGB image, overlay, crops, and summary; LoRA trains its language layers with the vision tower frozen.

\subsection{Out-of-fold conflict supervision}
\label{sec:conflict}
Predictions on a localizer's own training images underrepresent deployment errors. We split instruction images into three provenance-grouped folds; a fold localizer trained without each fold supplies its evidence. Conflict examples keep the image and ground-truth target but replace evidence with a donor response: a false alarm on an authentic image, a missed manipulation, or a misplaced response (masks covering $\ge2\%$ of the image). Of 32,373 training samples, 8,096 (25.0\%) are conflicts. We optimize assistant-token cross-entropy,
\begin{equation}
\mathcal{L}_{\rm SFT}=-\sum_{t\in\text{answer}}\log q_\phi(r_t^*\mid r_{<t}^*,\rgb,\tilde\evid),
\end{equation}
where $\tilde\evid$ may conflict with the image; verdicts, types, and boxes follow ground truth and quoted numbers follow the supplied summary.

\smallskip
\noindent
{\bf Feature tokens and swap augmentation.}
The token variant pools $\mathbf F$ into $8\times8$ cells, adds positional embeddings, and maps each cell through LayerNorm and an MLP into one of 64 placeholder embeddings; it decodes a segmentation token as $\mathbf t^\top\mathbf F(u)/\sqrt{128}+\lambda\mathbf Z_{\rm loc}(u)$ with $\mathbf t$ the segmentation-token embedding. A second model swaps an opposite-label donor's features on 30\% of training items. Both are trained for one epoch as interface probes (\suppmat).

\subsection{Detector-guarded reasoning}
\label{sec:guarded}
For our localizer we rebuilt the reasoner data to match its real errors: \emph{label-balanced} (44\% manipulated instead of 76\%), and \emph{calibrated}, where ``misleading'' evidence means only a wrong localizer verdict and out-of-fold errors are thinned to the final localizer's validation error rate (13.8\% misleading rows instead of 38.7\%).

\smallskip
\noindent
{\bf Band routing.}
Most reasoner errors reverse confident detections, so the reasoner decides only inside a score band $[a,b)$:
\begin{equation}
\hat y=\begin{cases}\hat y_{\rm VLM}, & a\le s(\rgb)<b,\\ \mathbf 1[s(\rgb)\ge\tau^\star], & \text{otherwise},\end{cases}
\label{eq:route}
\end{equation}
with $(a,b)$ maximizing validation balanced accuracy over a fixed grid. Outside the band the localizer verdict is final; if a report is requested, it is prefixed to the prompt and the VLM only explains it.

\smallskip
\noindent
{\bf Band-focused SFT, GRPO, and open reasoning data.}
Band SFT continues the calibrated LoRA on 5,814 label-balanced out-of-fold rows with $s\in[0.2,0.99)$ and no donor conflicts. GRPO \cite{shao2024deepseekmath} then samples $G=8$ reports per prompt and maximizes
\begin{equation}
\begin{split}
\mathcal J={}&\mathbb E\Big[\tfrac1G\textstyle\sum_i\min\big(\rho_iA_i,\,\operatorname{clip}(\rho_i,1\pm\epsilon)A_i\big)\Big]\\
&-\beta\,\mathrm{KL}(q_\phi\Vert q_{\rm SFT}),
\end{split}
\end{equation}
with $\rho_i$ the likelihood ratio, $A_i=(R_i-\bar R)/\operatorname{std}(R)$, $\beta=0.04$, and $R=2r_{\rm verdict}+r_{\rm region}+0.5(r_{\rm format}+r_{\rm wording}+r_{\rm calib})$. The open-reasoning variant (OSR) instead adds 6,000 label-balanced image-only rows from public forensic-reasoning sets to the band data (TFR \cite{qu2026textshield} text-tampering reasoning 2,400, FakeClue 1,600, MMTD-Set \cite{fakeshield} 1,400, ForgeryGPT 600), restricted to images in our training split, so the VLM practices reading pixels and edited words itself.

\subsection{Scene-text model}
\label{sec:textmodel}
An edited word changes few pixels, so image-level evidence is weak for scene text; a separate model, evaluated only on text sets, reads the frozen localizer through the text layout: CRAFT \cite{baek2019craft} finds up to 96 words $w$ with boxes $b_w$, and each word gets a descriptor $\mathbf x_w\in\mathbb R^{265}$ (mean and max of the fused features $\mathbf F$ inside $b_w$, mean, max, and 90th percentile of $\mathbf P$, the CRAFT score, and box geometry), averaged over the three cross-fit fold localizers so that training words are out-of-fold. A two-layer pre-norm transformer (width 128, 4 heads) with a [CLS] token compares the words of an image:
\begin{equation}
z_w=\gamma\operatorname{logit}(\bar{\mathbf P}_w)+\delta+\boldsymbol\omega^\top\mathbf h_w,\qquad s_{\rm txt}=\sigma(\boldsymbol\eta^\top\mathbf h_{\rm cls}),
\label{eq:word}
\end{equation}
with $\bar{\mathbf P}_w$ the mean localizer probability in $b_w$ and $(\gamma,\delta,\boldsymbol\omega)=(1,0,\mathbf 0)$ at initialization, so training starts from the localizer's own word score. It is trained with class-weighted BCE on words plus 0.5$\times$ BCE on images (25 epochs, epoch chosen on validation, three seeds ensembled).

\smallskip
\noindent
{\bf Text inference.}
Three rules replace the generic ones, each chosen on the text validation images only. (i) The image decision is $s_{\rm txt}\ge0.44$; the tile maximum, the maximum over windows containing text, and the top word probability score lower on validation. (ii) The edited words are
\begin{equation}
\mathcal W=\{w:\ \sigma(z_w)\ge\alpha\max_{w'}\sigma(z_{w'})\},\qquad \alpha=0.95,
\label{eq:wordrule}
\end{equation}
for images called edited, a scale-free rule: on unseen text the localizer responds uniformly more weakly (median edited-word probability 0.05 on TextSleuth), which a fixed threshold misses but a relative one does not. (iii) The pixel map is $\mathbf P$ at a per-seed threshold of 0.45--0.55 (gating it to word boxes lost on validation).

\section{Counterfactual Evaluation Protocol}
\label{sec:benchmark}
We sample up to 40 images per dataset and class from the in-domain test split (685 base images; 240 authentic, 445 manipulated), plus 80 each from dataset-held-out CASIA v1 and CocoGlide: 845 base images and 7,367 variant rows. All models use the same eligible identities per intervention.

\smallskip
\noindent
{\bf Interventions.}
\emph{Score swap} sets the image probability to 0.95 for an authentic and 0.05 for a manipulated image. \emph{Map swap} substitutes an opposite-label donor's map (and, for token models, features), rebuilding overlays, crops, and statistics. \emph{Full swap} substitutes map and image heads (484 in-domain images with mask coverage $\ge2\%$). \emph{Text priming} adds a sentence attributing the contradicting probability to a forensic tool. \emph{Image only} removes the evidence; \emph{evidence only} grays the RGB but keeps the base detector outputs. Unlabeled occlusion/inpainting probes and authentic counterparts are reported separately (\suppmat).

\smallskip
\noindent
{\bf Metrics.}
For a label-preserving intervention $j$ on its eligible set $S_j$,
\begin{equation}
\Delta_j=\frac{1}{|S_j|}\sum_{i\in S_j}\left[\mathbf 1(\hat y_i=y_i)-\mathbf 1(\hat y_i^{(j)}=y_i)\right],
\label{eq:drop}
\end{equation}
and the flip rate replaces the bracket with $\mathbf 1(\hat y_i\ne\hat y_i^{(j)})$. Bootstrap intervals use 2,000 image-level resamples; exact McNemar tests \cite{mcnemar1947} compare paired correctness. Against a detector we count \emph{fixes} (detector errors the reasoner corrects) and \emph{breaks} (correct detector decisions it reverses). Detection uses balanced accuracy unless stated; localization uses per-image IoU and F1 on manipulated images with masks, at a per-seed pixel threshold of 0.7 or 0.8.

\section{Experimental Setup}
\label{sec:setup}
\noindent
{\bf Data.}
The high-pass localizer trains on 393,859 images from 13 datasets, including CASIA v2 \cite{dong2013casia}, Defacto \cite{mahfoudi2019defacto}, FantasticReality \cite{kniaz2019fantasticreality}, MIML \cite{qu2024miml}, DocTamper \cite{qu2023doctamper}, DIS25K/100K \cite{Tahir2024DeepIC}, and SD-inpaint \cite{Rombach2021HighResolutionIS} (14.9\% authentic). Our localizers train on 693,049 images from 20 datasets (17.5\% authentic), adding or expanding fully synthetic and social-media sets (SID-Set \cite{sida}, So-Fake-Set \cite{sofake}, FakeClue \cite{fakevlm}), scene text (TFR \cite{qu2026textshield}, Tampered-IC13 \cite{wang2022tamperedtext}, synthetic scene text), and inpainting and composites (ForgeryGPT inpainting \cite{forgerygpt}, TGIF \cite{mareen2024tgif}, tampCOCO \cite{kwon2022catnetv2}). Derivatives are split by source group; exact duplicates are removed. Evaluation uses dataset-held-out sets never used for training or tuning, scored by domain: 14 image-manipulation sets (CASIA v1, Columbia \cite{hsu2006columbia}, COVERAGE \cite{wen2016coverage}, DSO-1 \cite{carvalho2013dso}, IMD2020 \cite{novozamsky2020imd2020}, Korus \cite{korus2016korus}, VIPP \cite{bianchi2012vipp}, AutoSplice \cite{jia2023autosplice}, CocoGlide \cite{guillaro2023trufor}, SynthScars \cite{legion}, So-Fake-OOD \cite{sofake}, FakeBench \cite{li2024fakebench}, StyleGAN/2 \cite{karras2020stylegan2}, CIFake \cite{bird2024cifake}) for our localizer, and two scene-text sets (FindIt \cite{artaud2018findit} and TextSleuth~\cite{textsleuth}) for the scene-text model, whose in-domain text tests are OSTF \cite{qu2025ostf}, RealTextManipulation \cite{luo2025realtext}, and Tampered-IC13. A verified source audit (\suppmat) finds that 71\% of CASIA v1 shares a photograph with CASIA v2 (other image sets $\le$7\%); removing shared images changes our AUC by at most 0.007.

\smallskip
\noindent
{\bf Training and inference.}
Localizers train for 30 epochs of 100k samples (dataset probability $\propto$ size$^{1/2}$, labels balanced within datasets) on eight A100-80GB GPUs with AdamW, encoder learning rate $10^{-4}$ (heads $10\times$), batch 56, 5\% linear warm-up, cosine decay to 2\%, bf16, EMA 0.998, image label smoothing 0.05, and three seeds. Reasoners use Qwen2.5-VL-7B-Instruct with LoRA rank 16, scale 32, dropout 0.05: conflict SFT for three epochs at $10^{-4}$, effective batch 64; balanced and calibrated reasoners two epochs at batch 16; band SFT and OSR two epochs at $5\times10^{-5}$; GRPO 250 steps on 1,000 band rows. Greedy decoding throughout.

\smallskip
\noindent
{\bf Reasoners and baselines.}
The \emph{evidence baseline} is the LoRA reasoner of \S\ref{sec:reasoner} trained on the high-pass localizer's evidence without conflict examples; conflict SFT and the token models start from the same recipe. The priming study includes zero-shot Qwen2.5-VL-7B \cite{qwen25vl}, InternVL3-8B \cite{internvl3}, LLaVA-OneVision-7B \cite{llavaonevision}, and released FakeShield and SIDA; FakeShield's verdict comes from its parsed text, SIDA's from its classification head. Reasoners on our localizer are compared with it on the same 1,171 in-domain and 800 held-out images.

\section{Results}
\label{sec:results}
\subsection{Reasoners follow the score, not the image}
Table~\ref{tab:counterfactual} isolates what each reasoner relies on. Contradicting only the printed score drops the evidence baseline from 89.3\% to 12.7\%, a paired loss of 76.6 pp (95\% interval about 73--80 pp), whereas swapping the map leaves 87.0\% and graying the image 89.2\%; given the image alone it falls to 35.2\%. The model has learned to read the number, not the picture. Zero-shot Qwen2.5-VL with the same evidence shows the same tendency, more weakly (21.2 pp score-swap drop).

\begin{table}[!t]
\centering\small
\setlength{\tabcolsep}{2.5pt}
\caption{Verdict accuracy (\%) on the in-domain counterfactual subset ($n=685$; All: $n=484$). Score: contradicted image probability. Map: donor spatial evidence (and features for token models). All: donor map and heads. RGB: image only. Evid.: gray RGB with base detector outputs.}
\label{tab:counterfactual}
\begin{tabular}{lrrrrrr}
\toprule
Model & Clean & Score & Map & All & RGB & Evid. \\
\midrule
Qwen2.5-VL (zero-shot) & 85.8 & 64.7 & 63.9 & 24.4 & 60.4 & 84.5 \\
Evidence baseline & 89.3 & 12.7 & 87.0 & 10.7 & 35.2 & 89.2 \\
Conflict SFT & 85.0 & 61.0 & 87.9 & 82.2 & 78.8 & 65.7 \\
Forensic tokens & 88.2 & 88.2 & 13.1 & 12.0 & 65.0 & 87.7 \\
Tokens + swap aug. & 85.0 & 66.1 & 66.0 & 39.7 & 65.1 & 87.6 \\
\bottomrule
\end{tabular}

\end{table}

\smallskip
\noindent
{\bf Text priming depends on the model interface.}
Misleading advice that cites a contradicting score (\suppmat) costs Qwen2.5-VL 44.2 pp, InternVL3 49.9 pp, and LLaVA-OneVision 18.8 pp, whereas the forensic-trained FakeShield and SIDA lose under 1 pp (flip rates 0.7\% and 3.8\%) at 66\% clean accuracy.

\subsection{Targeted training makes the reasoner use the image}
Conflict SFT (one seed) reaches 61.0\% under score swapping and 82.2\% under full swapping, versus 12.7\% and 10.7\% for the baseline, and the gain transfers to held-out data (full swap: CASIA v1 20.5\% $\rightarrow$ 75.6\%, CocoGlide 23.8\% $\rightarrow$ 56.2\%; \suppmat). It also learns to use the image: RGB alone gives 78.8\% against the baseline's 35.2\%, and graying the image now costs 19.3 pp (baseline: 0.1 pp). Its reports name the manipulation type more accurately (81.8\% vs.\ 77.9\%), and their wording contradicts the quoted mask response in at most 1 of about 1,200 reports, against 163 of 516. The cost is explicit in paired accounting: on 1,705 clean images three seeds reach 85.1$\pm$0.4\% against the localizer's 89.9\%. On CASIA v1 the conflict-trained model is more accurate under swapped than under correct evidence (75.6\% vs.\ 63.7\%), so part of the held-out gain may reflect learned distrust of the evidence rather than verification against the image. The token model loses nothing under score swapping (88.2\%) and stays within 0.6 pp of the localizer on clean images ($p=0.25$); its residual map/feature dependence (13.1\% under swapping) is lifted to 66.0\% by swap augmentation at a 3.2 pp clean cost.

\subsection{Our localizer leads on held-out images}
\label{sec:sota}
\noindent
{\bf Identical images.}
Table~\ref{tab:imgmanip} evaluates five released detectors (TruFor, CAT-Net v2, Mesorch \cite{mesorch}, IML-ViT \cite{imlvit}, SIDA) on exactly the images our localizer scores in each of the 14 held-out sets. It attains the highest mean image AUC (0.861 vs.\ 0.662--0.750) and pixel F1 (0.512 vs.\ 0.125--0.484), and the margin persists when IMD2020 and CASIA v1, which overlap the image baselines' training data, are excluded (AUC 0.844 vs.\ $\le$0.717; F1 0.451 vs.\ $\le$0.414). Ours has the best AUC on seven of the twelve sets with an AUC, with the largest gains on generated and inpainted content (CocoGlide 0.984 vs.\ $\le$0.751; FakeBench 0.981 vs.\ $\le$0.746; So-Fake-OOD 0.857 vs.\ $\le$0.611). Dedicated manipulation detectors remain strongest on several classic splicing and copy-move benchmarks (e.g., Columbia, DSO-1, COVERAGE), a complementary signal, and on CIFake our AUC is below chance (0.417). Pooled over the 14 sets (17,352 images) we reach 80.3$\pm$0.5\% balanced accuracy (AUC 0.864), and 96.1$\pm$0.0\% on the full in-domain image test set (three seeds). Depth evidence contributes measurably: on the same 14 sets the model without it reaches 78.6$\pm$1.3\% (AUC 0.849), and CocoGlide pixel F1 rises from 0.582 to 0.768 with depth (\suppmat).

\begin{table*}[!t]
\centering\footnotesize
\setlength{\tabcolsep}{5pt}\renewcommand{\arraystretch}{0.92}
\caption{Image manipulation, identical images: our localizer vs.\ released detectors (TruFor~\cite{guillaro2023trufor}, CAT-Net v2~\cite{kwon2022catnetv2}, Mesorch~\cite{mesorch}, IML-ViT~\cite{imlvit}, SIDA~\cite{sida}) on every dataset-held-out set (VIPP~\cite{bianchi2012vipp} omitted: single-class, unmasked). Image AUC; per-image pixel F1 on manipulated images with masks (baselines at their default 0.5, ours at the validation threshold, mean of three seeds). Released checkpoints keep their own protocols and training data (for the four image detectors, including IMD2020 and CASIA v2). Mean: over the 12 sets with both classes (AUC) and the 9 with masks (F1). Published forensic-VLM numbers: \suppmat.}
\label{tab:imgmanip}
\adjustbox{max width=\linewidth}{\begin{tabular}{lrcccccccccccc}\toprule
& & \multicolumn{6}{c}{Image AUC} & \multicolumn{6}{c}{Pixel F1 (per image)}\\
\cmidrule(lr){3-8}\cmidrule(lr){9-14}
Set & $n$ & TruFor & CAT-Net v2 & Mesorch & IML-ViT & SIDA & Ours & TruFor & CAT-Net v2 & Mesorch & IML-ViT & SIDA & Ours\\\midrule
CASIA v1~\cite{dong2013casia} & 1,720 & .902 & .942 & \textbf{.950} & .933 & .681 & .935 & .690 & .710 & \textbf{.839} & .811 & .182 & .721\\
Columbia~\cite{hsu2006columbia} & 363 & .996 & .977 & \textbf{.998} & .996 & .941 & .942 & .795 & .796 & .897 & \textbf{.942} & .283 & .873\\
COVERAGE~\cite{wen2016coverage} & 194 & .795 & .693 & .781 & \textbf{.804} & .530 & .795 & .547 & .314 & .622 & \textbf{.680} & .000 & .277\\
IMD2020~\cite{novozamsky2020imd2020} & 1,414 & .918 & .948 & .928 & .935 & .726 & \textbf{.955} & .728 & .763 & .847 & \textbf{.897} & .153 & .724\\
Korus~\cite{korus2016korus} & 440 & .750 & .573 & .596 & .649 & .537 & \textbf{.836} & \textbf{.377} & .061 & .177 & .309 & .008 & .316\\
DSO-1~\cite{carvalho2013dso} & 200 & \textbf{.985} & .748 & .691 & .762 & .564 & .974 & -- & -- & -- & -- & -- & --\\
CocoGlide~\cite{guillaro2023trufor} & 1,024 & .751 & .667 & .721 & .633 & .719 & \textbf{.984} & .360 & .364 & .443 & .314 & .262 & \textbf{.768}\\
AutoSplice~\cite{jia2023autosplice} & 2,000 & .882 & .966 & .703 & .677 & .841 & \textbf{.975} & .657 & \textbf{.866} & .380 & .258 & .160 & .740\\
SynthScars~\cite{legion} & 997 & -- & -- & -- & -- & -- & -- & \textbf{.100} & .027 & .036 & .071 & .014 & .069\\
So-Fake-OOD~\cite{sofake} & 2,000 & .376 & .611 & .379 & .550 & .605 & \textbf{.857} & .065 & .010 & .018 & .077 & .060 & \textbf{.117}\\
FakeBench~\cite{li2024fakebench} & 2,000 & .625 & .618 & .621 & .493 & .746 & \textbf{.981} & -- & -- & -- & -- & -- & --\\
StyleGAN/2~\cite{karras2020stylegan2} & 2,000 & .502 & .509 & .448 & .443 & .516 & \textbf{.675} & -- & -- & -- & -- & -- & --\\
CIFake~\cite{bird2024cifake} & 2,000 & .503 & \textbf{.753} & .511 & .600 & .532 & .417 & -- & -- & -- & -- & -- & --\\
\midrule
Mean & & .749 & .750 & .694 & .706 & .662 & \textbf{.861} & .480 & .434 & .473 & .484 & .125 & \textbf{.512}\\
\bottomrule\end{tabular}
}
\end{table*}

\smallskip
\noindent
{\bf Published results.}
Among published pixel-F1 results on seven shared benchmarks (\suppmat), ours is the highest on CocoGlide (76.8 vs.\ 56.2) and IMD2020 (72.4 vs.\ 57.0); on IMD2020 only detectors trained on it score higher in Table~\ref{tab:imgmanip}. In image-level accuracy we exceed the forensic VLMs evaluated by ForgeryGPT \cite{forgerygpt} on CASIA v1 (87.0\% vs.\ 80.5\%), IMD2020 (89.8\% vs.\ 73.0\%), and AutoSplice (91.7\% vs.\ 78.0\%), but not on Columbia (81.5\% vs.\ 90.3\%); protocols differ.

\smallskip
\noindent
{\bf Forensic-VLM benchmarks.}
Table~\ref{tab:vlm} compares with SIDA \cite{sida} and So-Fake-R1 \cite{sofake} on their own benchmarks. We detect better on all three: SID-Set (98.9\% vs.\ 93.5\%), So-Fake-Set (97.1\% vs.\ 91.2\%), and unseen So-Fake-OOD (78.3--79.4\% vs.\ 72.0\%), driven by much higher tampered recall (82.7--83.8\% vs.\ 50.8\%). On FakeClue we reach FakeVLM's published 98.6\% \cite{fakevlm} (\suppmat). Our localization IoU is far higher on SID-Set (81.5 vs.\ 43.8) and So-Fake-Set (68.5 vs.\ 48.6); on So-Fake-OOD, published systems trained on related data localize better (So-Fake-R1's SAM2-refined boxes: 47.8 vs.\ 8.2--9.1 IoU). On identical So-Fake-OOD images under our protocol every released detector also scores low (pixel F1 $\le$.077 vs.\ our .117, Table~\ref{tab:imgmanip}), and released TruFor scores far below the 26.4 IoU reported in \cite{sofake}, so these published IoUs are likely not directly comparable.

\begin{table}[!t]
\centering\small
\setlength{\tabcolsep}{3pt}
\caption{Forensic-VLM benchmarks. Acc.: mean per-class recall (real, synthetic, tampered); published systems classify three classes, ours is a binary decision scored with the same per-class recall. IoU on tampered images with masks; So-Fake turns boxes into masks with SAM2~\cite{ravi2025sam2}. Published: \cite{sida} Tab.~2--3, \cite{sofake} Tab.~VI--VII. SID-Set and So-Fake-Set are in our training data (capped test samples); So-Fake-OOD is not.}
\label{tab:vlm}
\resizebox{\columnwidth}{!}{\begin{tabular}{lcccccc}\toprule
& \multicolumn{2}{c}{SID-Set~\cite{sida}} & \multicolumn{2}{c}{So-Fake-Set~\cite{sofake}} & \multicolumn{2}{c}{So-Fake-OOD~\cite{sofake}}\\
Method & Acc. & IoU & Acc. & IoU & Acc. & IoU\\\midrule
SIDA-7B \cite{sida} & 93.5 & 43.8 & 88.2 & 44.1 & 65.6 & 40.1\\
FakeShield \cite{fakeshield} & -- & -- & 67.0 & 33.7 & 41.1 & 24.9\\
Qwen2.5-VL-7B (SFT) \cite{sofake} & -- & -- & 88.3 & 42.7 & 65.3 & 41.2\\
So-Fake-R1 \cite{sofake} & -- & -- & 91.2 & 48.6 & 72.0 & 47.8\\
\midrule
Ours w/o depth & 98.7 & 80.8 & 96.6 & 66.4 & 79.4 & 9.1\\
Ours & 98.9 & 81.5 & 97.1 & 68.5 & 78.3 & 8.2\\
\bottomrule\end{tabular}
}
\end{table}

\subsection{Comparing words finds edited scene text}
\label{sec:textresults}
On identical in-domain text images (Table~\ref{tab:scenetext}), the scene-text model leads every image, pixel, and word metric (OSTF image AUC 0.966 vs.\ 0.709, word F1 0.682 vs.\ 0.372); Figure~\ref{fig:textindomain} shows typical maps, and Figure~\ref{fig:textfocus} shows held-out text. On held-out text it ranks edited words best on both sets (word AUC 0.690 vs.\ 0.633 on TextSleuth, 0.882 vs.\ 0.805 on FindIt) and has the highest word F1 on FindIt and TextSleuth, while CAT-Net v2's compression cues give the stronger image-level decision on TextSleuth (AUC 0.853 vs.\ 0.734). The relative word rule is key: it raises held-out word IoU from 0.301 to 0.578 on TextSleuth and from 0.068 to 0.314 on FindIt (all images, unlike Table~\ref{tab:scenetext}; \suppmat). On OSTF our mean per-class F1 of 92.2$\pm$0.7 compares with 86 for zero-shot GPT-4o \cite{textmanipvlm}.

\begin{table*}[!t]
\centering\small
\setlength{\tabcolsep}{3.5pt}
\caption{Scene text, identical images: our scene-text model (\S\ref{sec:textmodel}) vs.\ released detectors (TF: TruFor~\cite{guillaro2023trufor}, CN: CAT-Net v2~\cite{kwon2022catnetv2}, SIDA~\cite{sida}). Image AUC (ours: $s_{\rm txt}$); mask IoU on manipulated images with masks (baselines at 0.5, ours at the validation threshold, three seeds); word AUC, F1 (all words), and IoU (per manipulated image with edited words) over CRAFT words: each map is pooled per word and thresholded by the validation-chosen relative rule without the image gate of Eq.~\eqref{eq:wordrule}, so all methods are scored alike. $^*$Held out from our and the baselines' training; the other sets are in our training data only.}
\label{tab:scenetext}
\adjustbox{max width=\linewidth}{\begin{tabular}{lrccccccccccccccccc}\toprule
& & \multicolumn{4}{c}{Image AUC} & \multicolumn{4}{c}{Mask IoU} & \multicolumn{3}{c}{Word AUC} & \multicolumn{3}{c}{Word F1} & \multicolumn{3}{c}{Word IoU}\\
\cmidrule(lr){3-6}\cmidrule(lr){7-10}\cmidrule(lr){11-13}\cmidrule(lr){14-16}\cmidrule(lr){17-19}
Set & $n$ & TF & CN & SIDA & Ours & TF & CN & SIDA & Ours & TF & CN & Ours & TF & CN & Ours & TF & CN & Ours\\\midrule
OSTF~\cite{qu2025ostf} & 1,913 & .709 & .683 & .580 & \textbf{.966} & .371 & .201 & .010 & \textbf{.647} & .775 & .758 & \textbf{.978} & .372 & .355 & \textbf{.682} & .659 & .569 & \textbf{.861}\\
RealTextManip.~\cite{luo2025realtext} & 2,000 & .626 & .565 & .465 & \textbf{.863} & .071 & .034 & .000 & \textbf{.109} & .620 & .590 & \textbf{.847} & .048 & .031 & \textbf{.113} & .202 & .122 & \textbf{.244}\\
Tampered-IC13~\cite{wang2022tamperedtext} & 65 & .857 & .830 & .740 & \textbf{.997} & .528 & .254 & .030 & \textbf{.775} & .826 & .705 & \textbf{.985} & .797 & .656 & \textbf{.897} & .808 & .715 & \textbf{.926}\\
FindIt$^*$~\cite{artaud2018findit} & 188 & .513 & \textbf{.744} & .499 & .707 & .153 & \textbf{.178} & .000 & .132 & .805 & .801 & \textbf{.882} & .056 & .043 & \textbf{.098} & \textbf{.396} & .234 & .329\\
TextSleuth$^*$~\cite{textsleuth} & 1,770 & .779 & \textbf{.853} & .541 & .734 & .213 & \textbf{.221} & .004 & .163 & .601 & .633 & \textbf{.690} & .212 & .200 & \textbf{.279} & .666 & \textbf{.719} & .580\\
\bottomrule\end{tabular}
}
\end{table*}

\begin{figure}[!t]
\centering
\ifdefined\figcellw\else\newlength{\figcellw}\fi
\setlength{\figcellw}{\dimexpr(.82\linewidth-17pt)/5\relax}
\setlength{\tabcolsep}{0.5pt}\renewcommand{\arraystretch}{0}
\begin{tabular}{@{}cccccc@{}}
&\scriptsize Input&\scriptsize Ground truth&\scriptsize Localizer&\scriptsize Text regions&\scriptsize Scene-text model\\[1pt]
\rotatebox{90}{\makebox[\figcellw][c]{\scriptsize text changed}}&
\includegraphics[width=\figcellw]{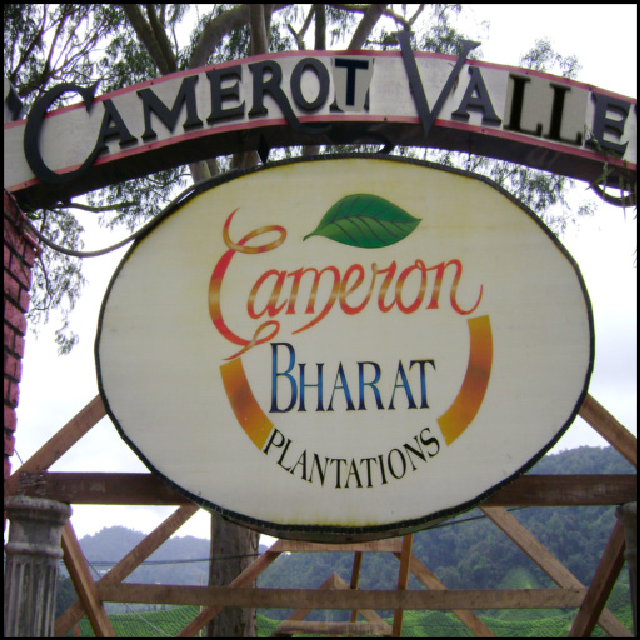}&
\includegraphics[width=\figcellw]{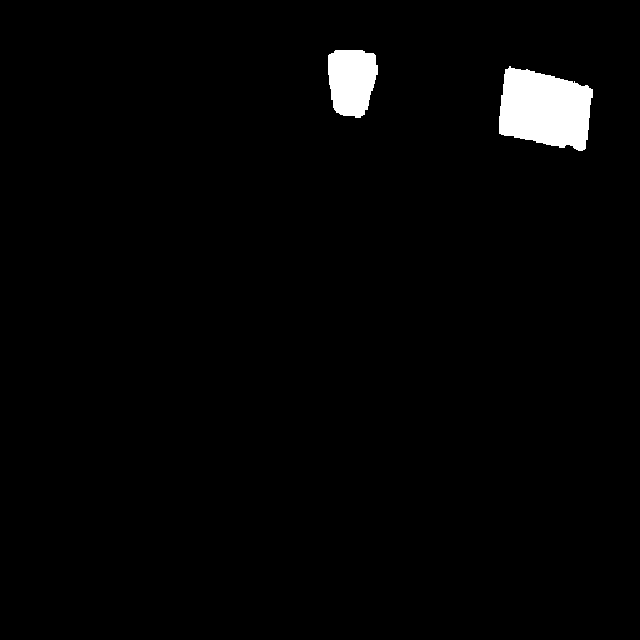}&
\includegraphics[width=\figcellw]{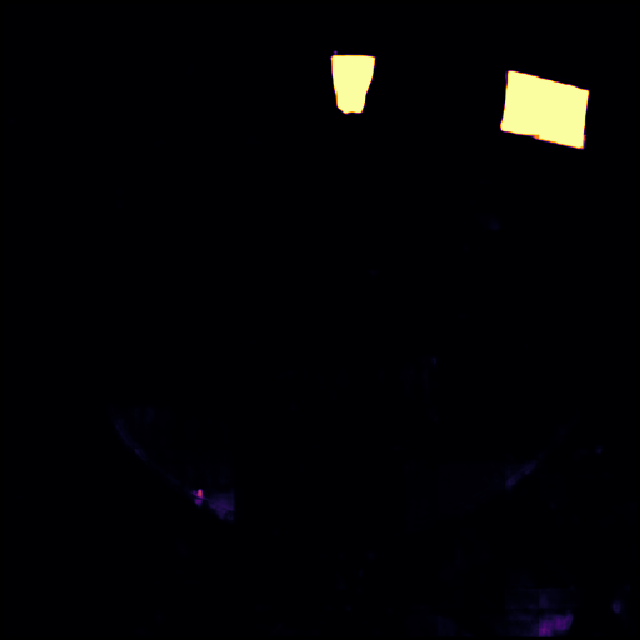}&
\includegraphics[width=\figcellw]{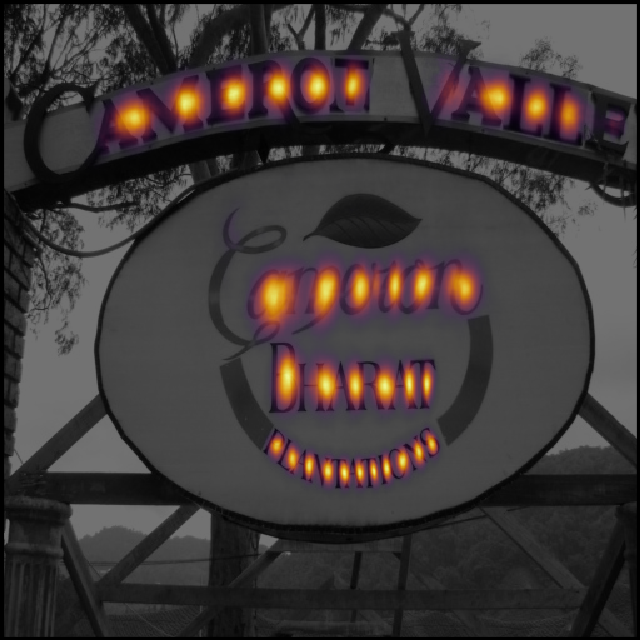}&
\includegraphics[width=\figcellw]{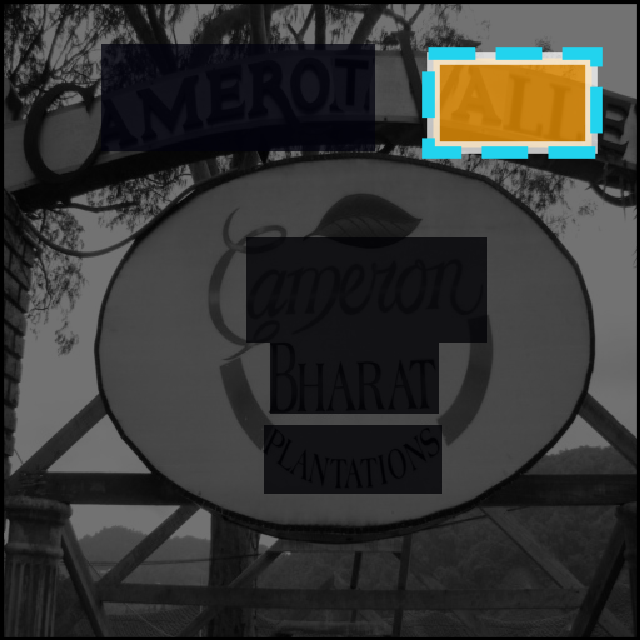}\\[1pt]
\rotatebox{90}{\makebox[\figcellw][c]{\scriptsize text added}}&
\includegraphics[width=\figcellw]{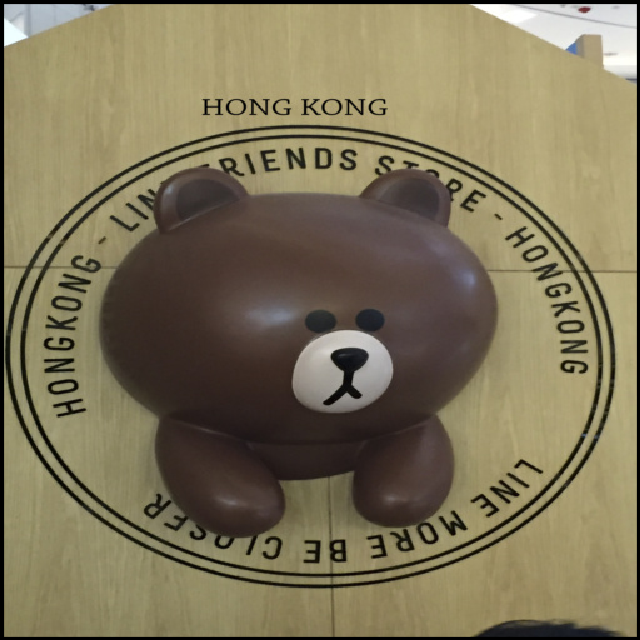}&
\includegraphics[width=\figcellw]{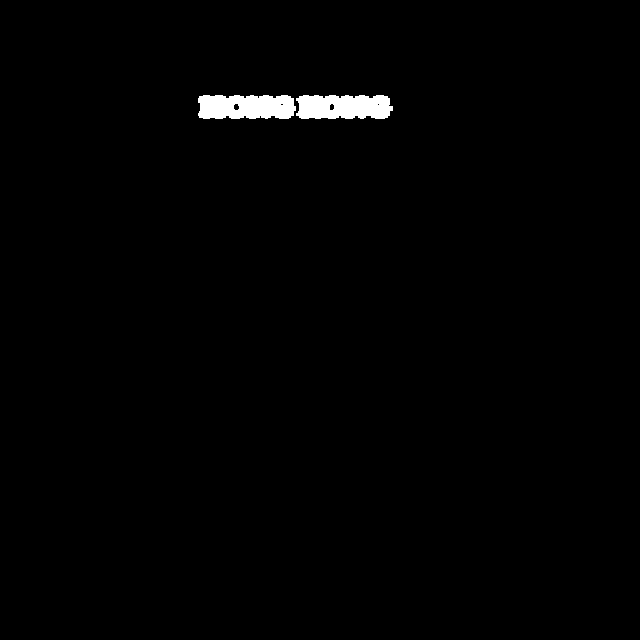}&
\includegraphics[width=\figcellw]{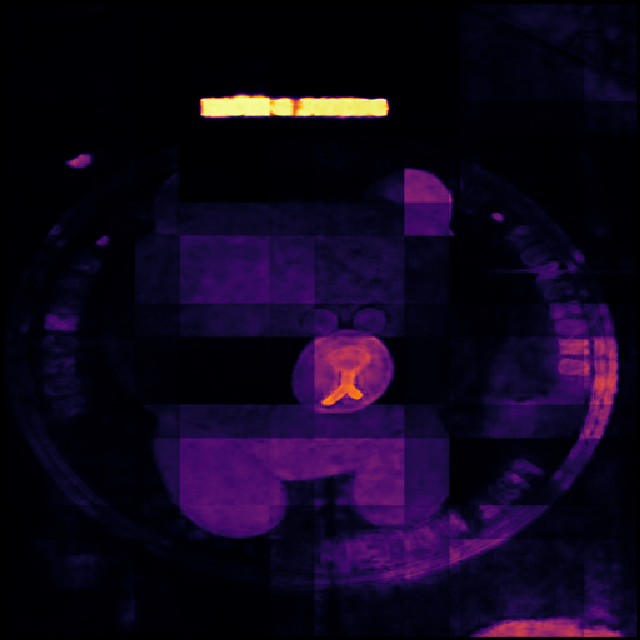}&
\includegraphics[width=\figcellw]{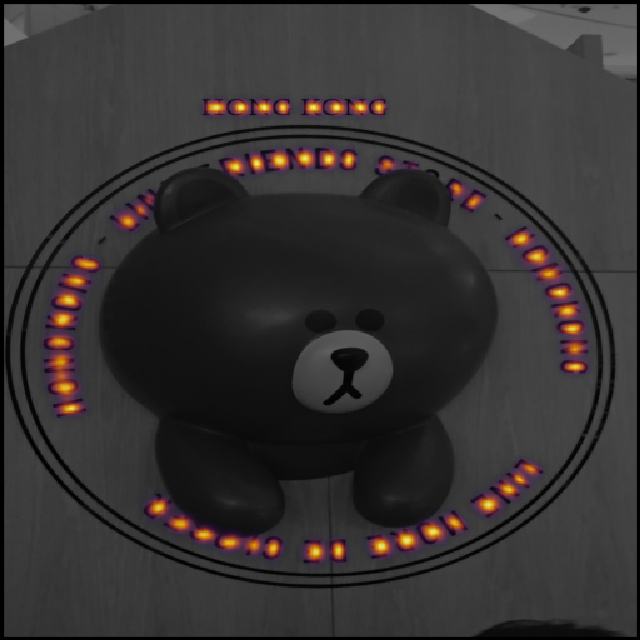}&
\includegraphics[width=\figcellw]{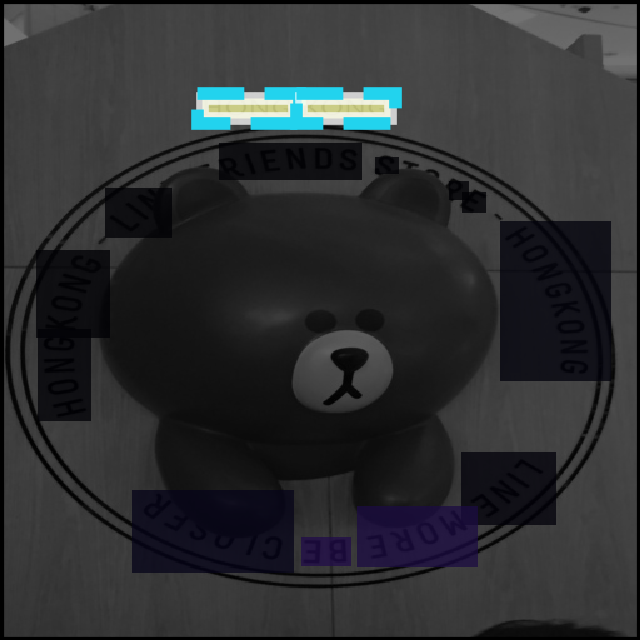}\\[1pt]
\rotatebox{90}{\makebox[\figcellw][c]{\scriptsize original}}&
\includegraphics[width=\figcellw]{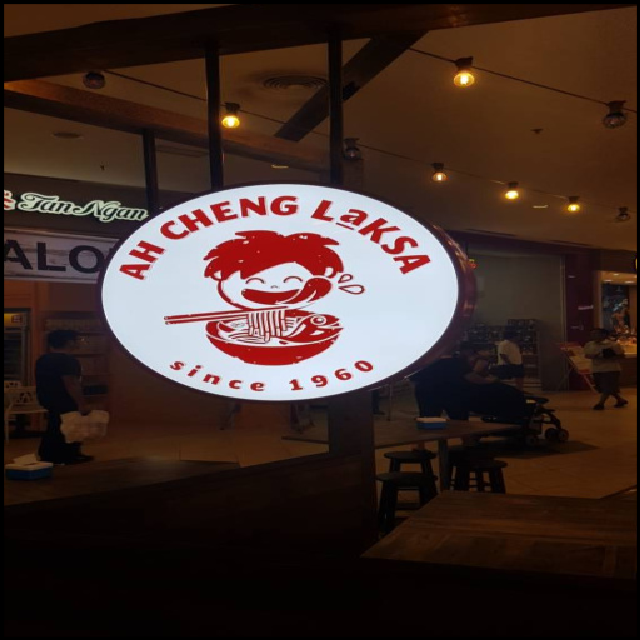}&
\includegraphics[width=\figcellw]{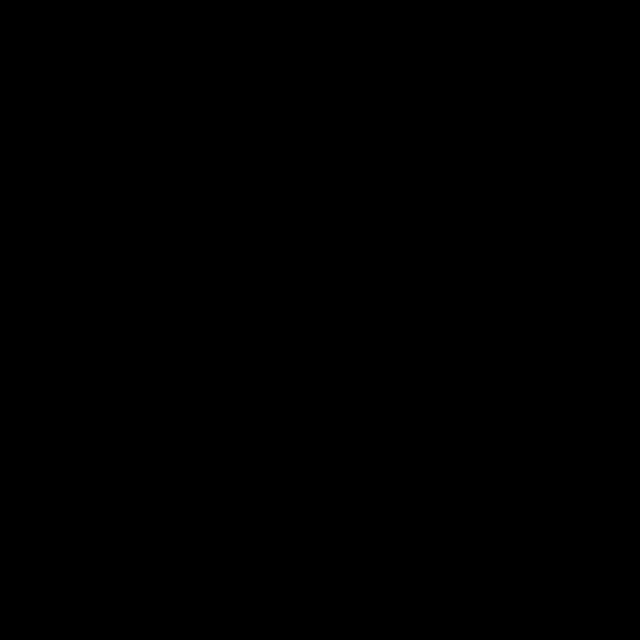}&
\includegraphics[width=\figcellw]{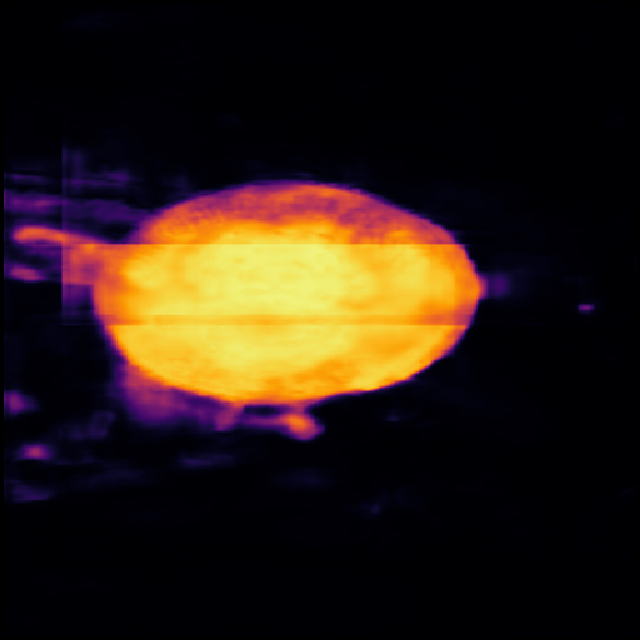}&
\includegraphics[width=\figcellw]{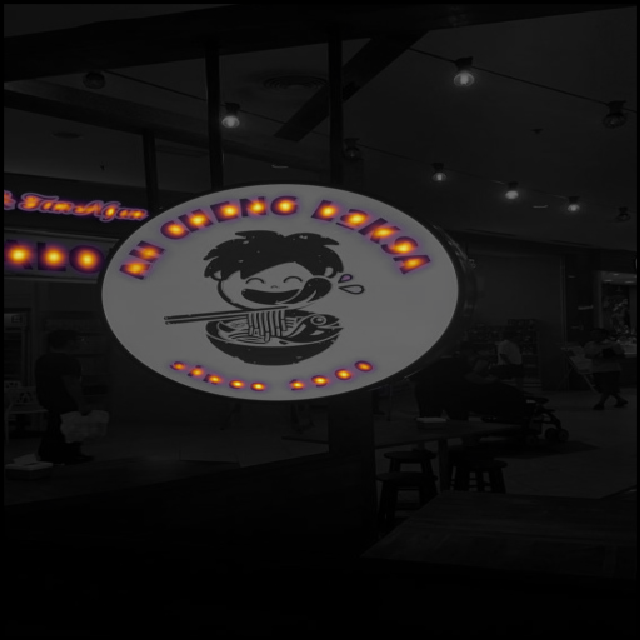}&
\includegraphics[width=\figcellw]{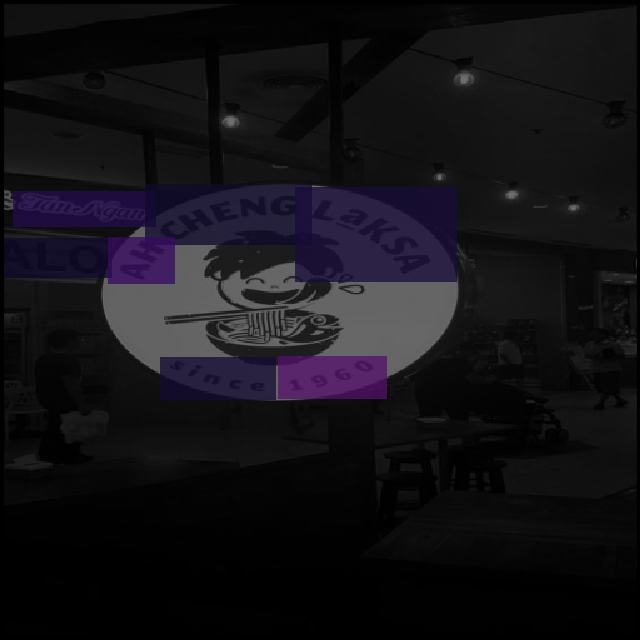}\\[1pt]
\end{tabular}
\caption{Held-out TextSleuth~\cite{textsleuth}: input, ground truth, our localizer's map, CRAFT text regions, and the scene-text model's word probabilities (white border: flagged by Eq.~\eqref{eq:wordrule}; dashed cyan: ground-truth edited words). Image scores (localizer / scene-text model): text changed 1.00 / 0.99 (edited); text added 1.00 / 0.89 (edited); original 1.00 / 0.12 (authentic). On the original, the localizer fires over the logo, while the scene-text model flags no word. Rows chosen by rule.}
\label{fig:textfocus}
\end{figure}

\begin{figure*}[!t]
\centering
\setlength{\figcellw}{\dimexpr(0.68\linewidth-14pt)/6\relax}
\setlength{\tabcolsep}{0.5pt}\renewcommand{\arraystretch}{0}
\begin{tabular}{@{}ccccccc@{}}
&\scriptsize Modified (input)&\scriptsize Ground-truth mask&\scriptsize Ours: probability&\scriptsize Ours: mask + boxes&\scriptsize TruFor&\scriptsize CAT-Net v2\\[1pt]
\rotatebox{90}{\makebox[\figcellw][c]{\scriptsize OSTF}}&
\includegraphics[width=\figcellw]{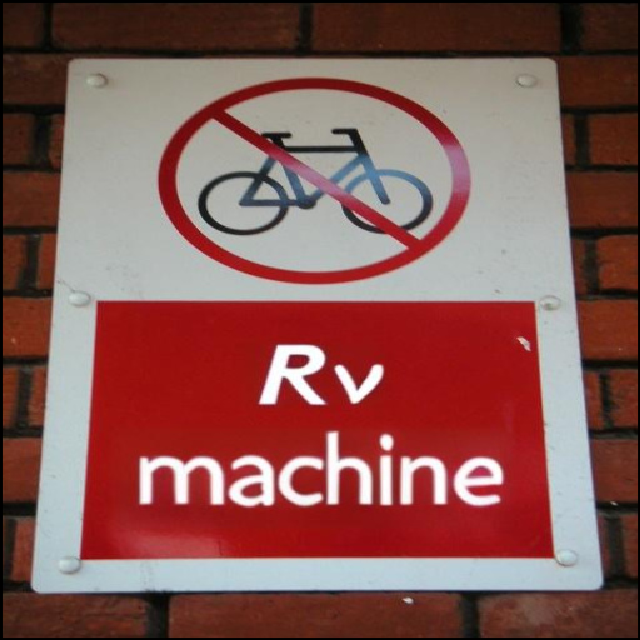}&
\includegraphics[width=\figcellw]{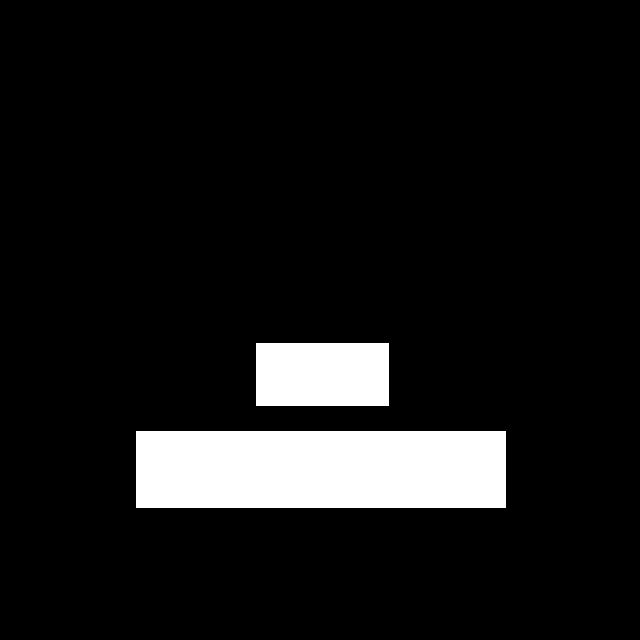}&
\includegraphics[width=\figcellw]{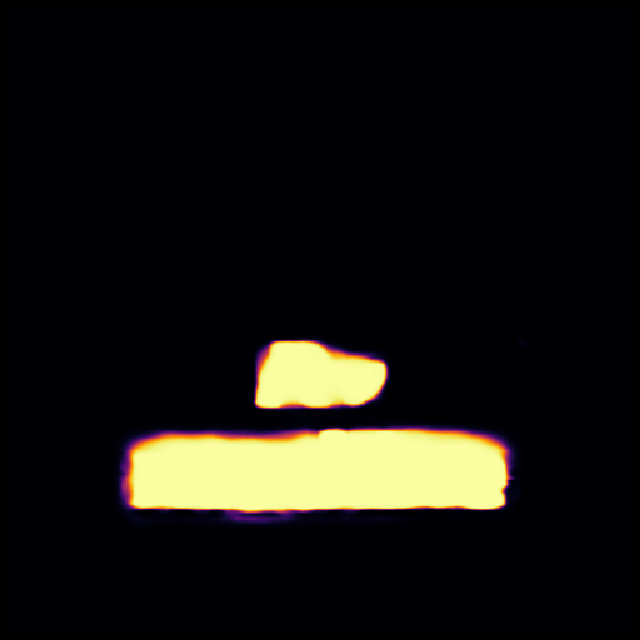}&
\includegraphics[width=\figcellw]{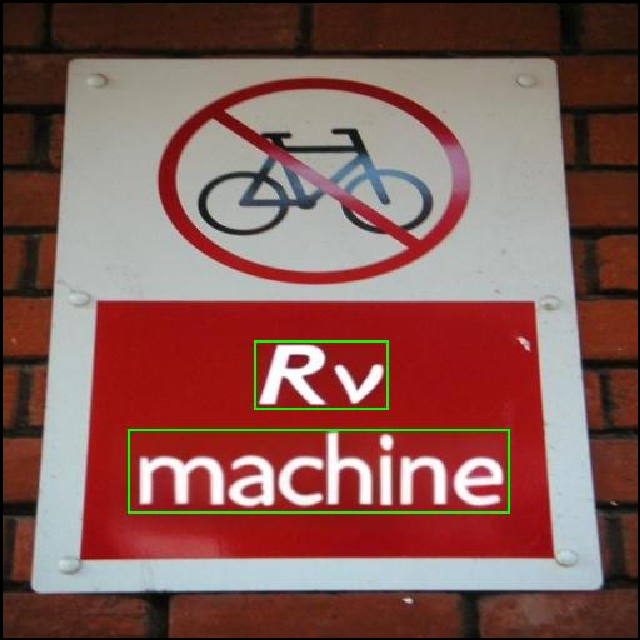}&
\includegraphics[width=\figcellw]{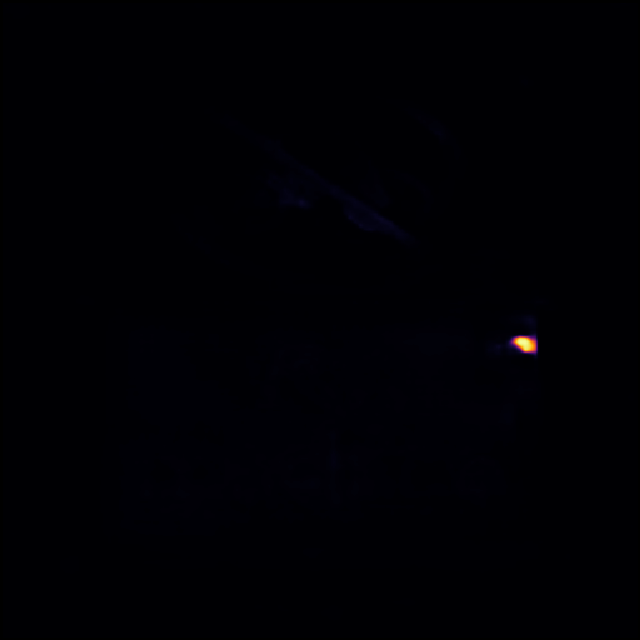}&
\includegraphics[width=\figcellw]{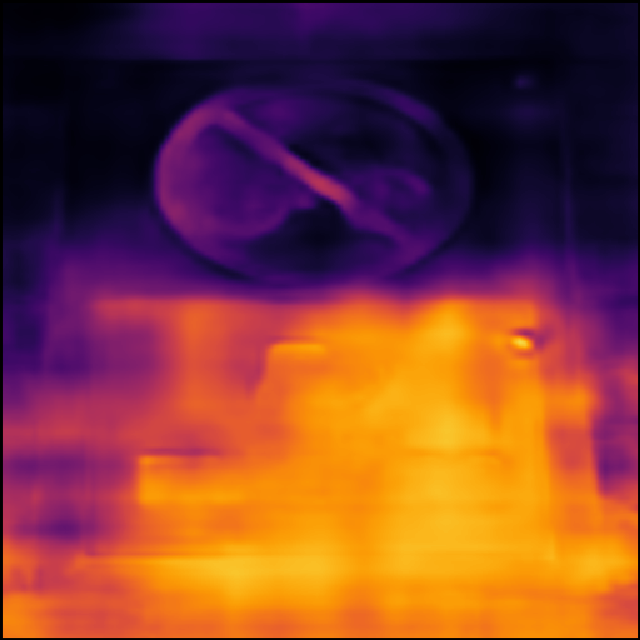}\\[1pt]
\rotatebox{90}{\makebox[\figcellw][c]{\scriptsize Tampered-IC13}}&
\includegraphics[width=\figcellw]{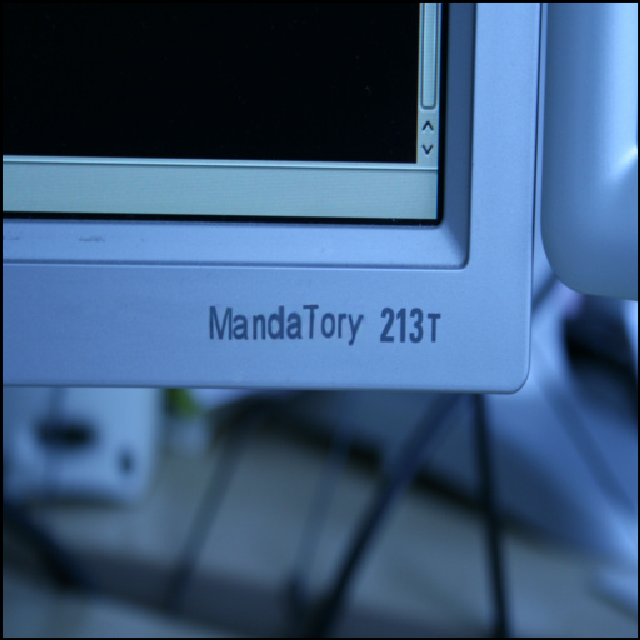}&
\includegraphics[width=\figcellw]{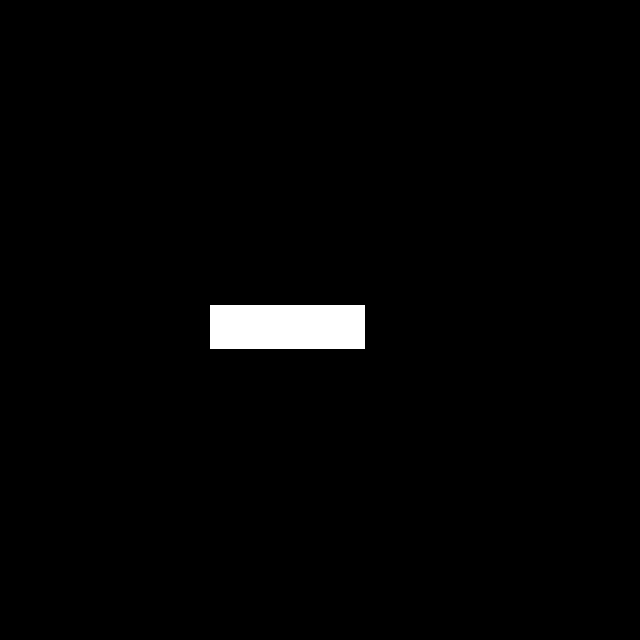}&
\includegraphics[width=\figcellw]{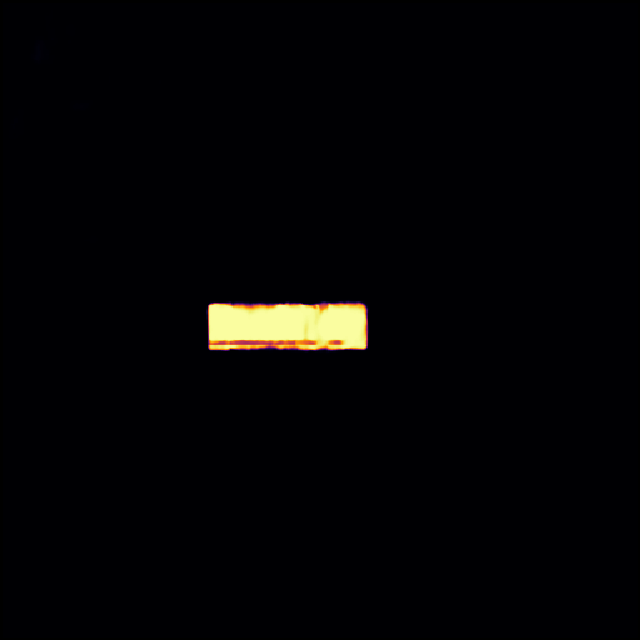}&
\includegraphics[width=\figcellw]{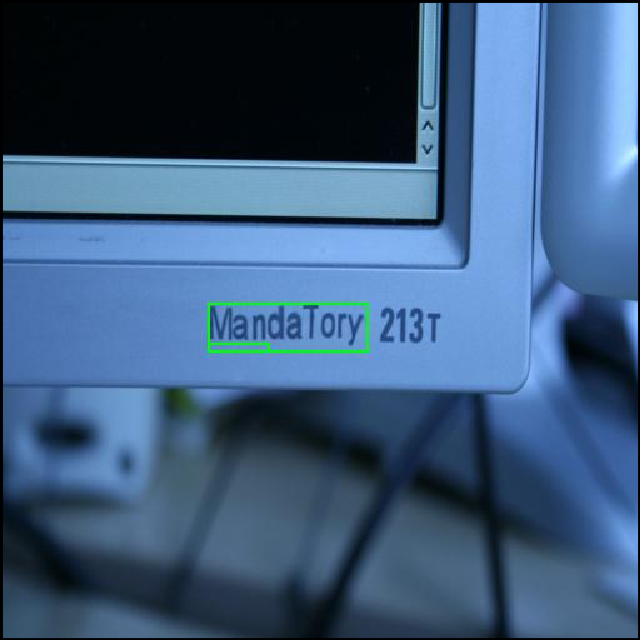}&
\includegraphics[width=\figcellw]{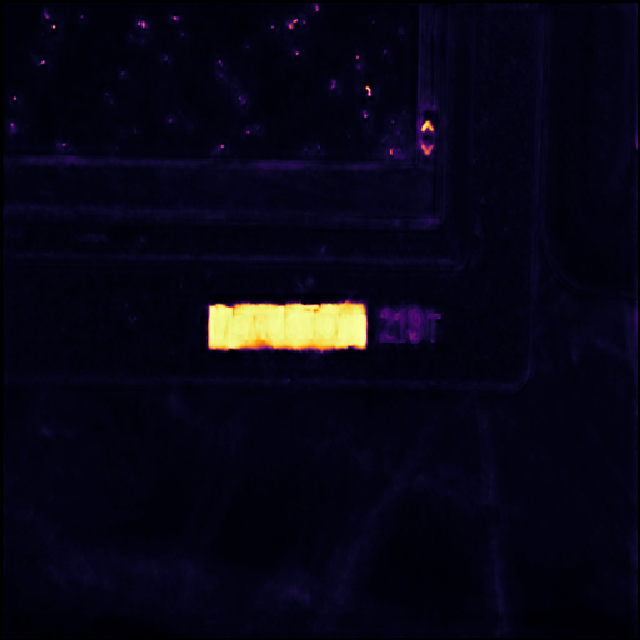}&
\includegraphics[width=\figcellw]{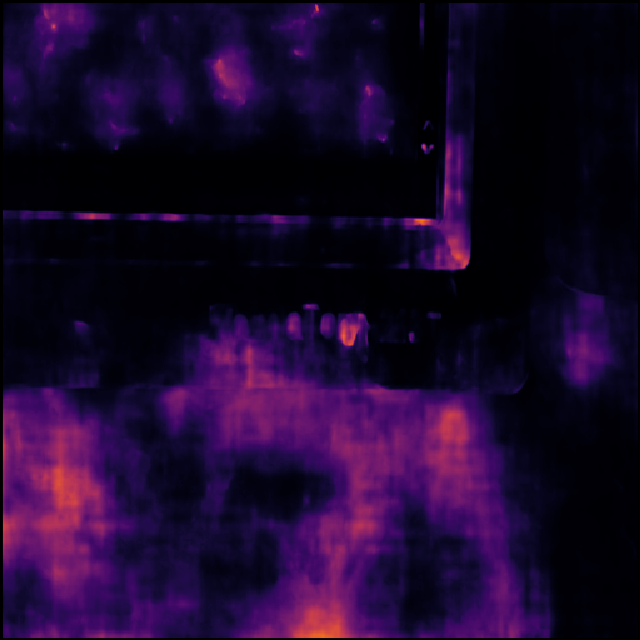}\\[1pt]
\rotatebox{90}{\makebox[\figcellw][c]{\scriptsize DocTamper}}&
\includegraphics[width=\figcellw]{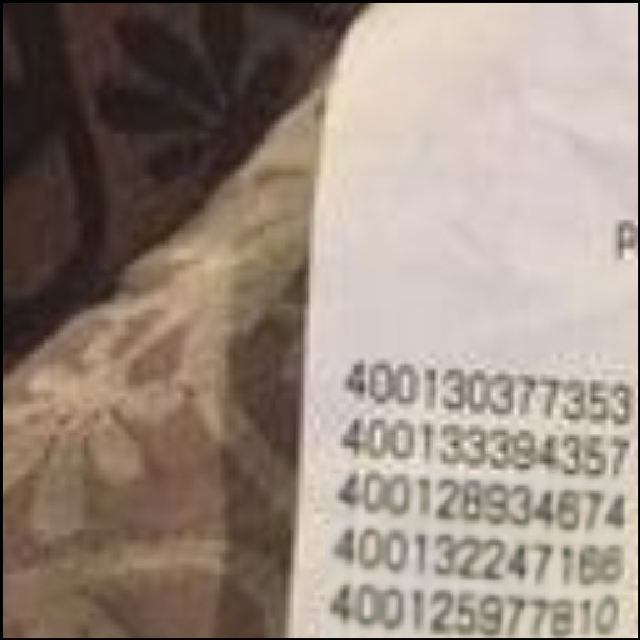}&
\includegraphics[width=\figcellw]{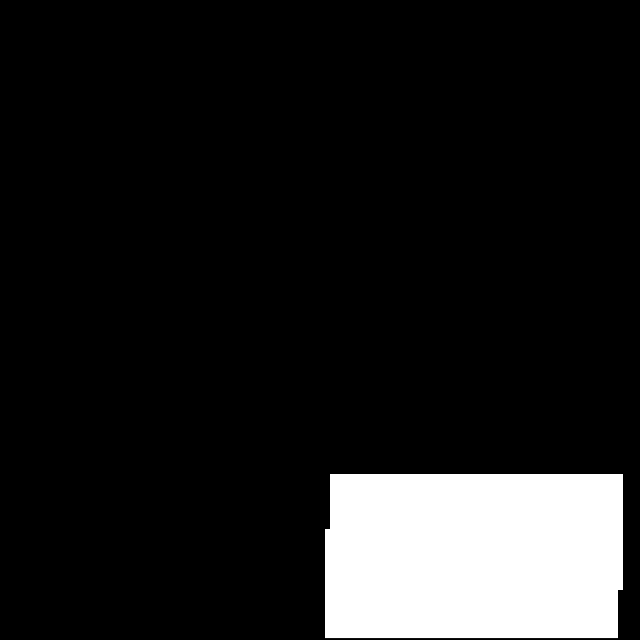}&
\includegraphics[width=\figcellw]{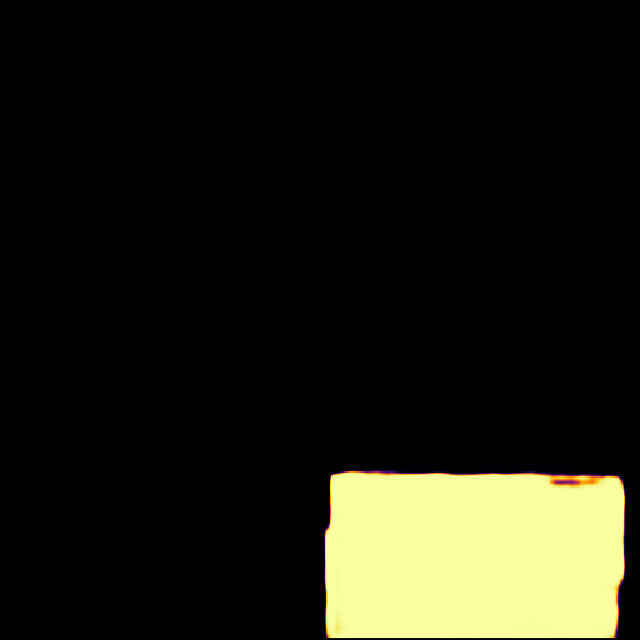}&
\includegraphics[width=\figcellw]{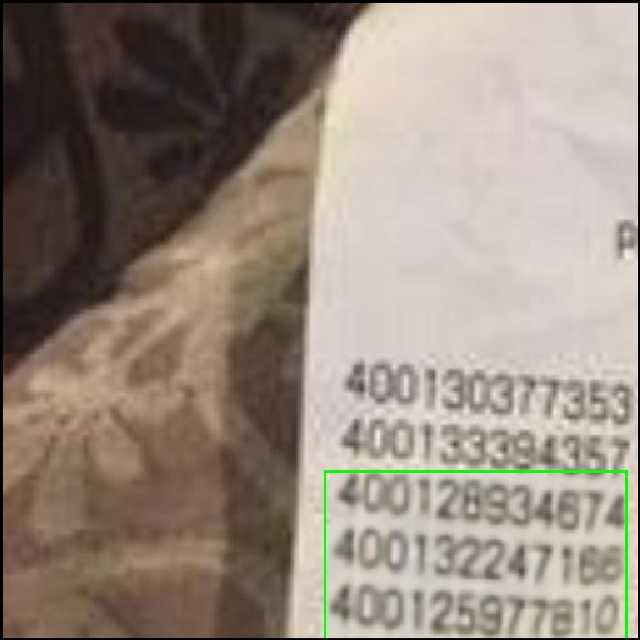}&
\includegraphics[width=\figcellw]{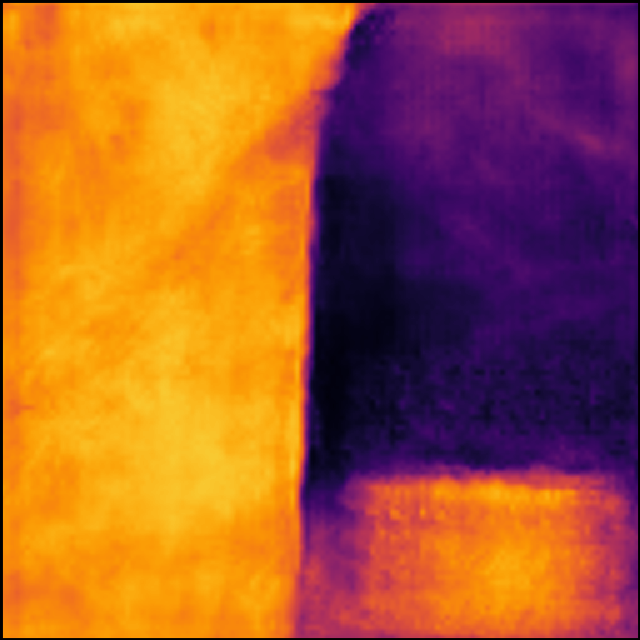}&
\includegraphics[width=\figcellw]{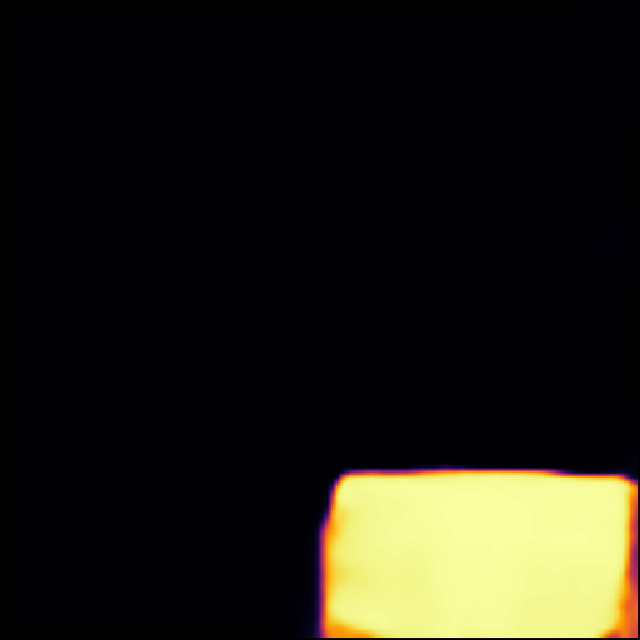}\\[1pt]
\end{tabular}
\caption{In-domain scene text and documents (OSTF~\cite{qu2025ostf}, Tampered-IC13~\cite{wang2022tamperedtext}, DocTamper~\cite{qu2023doctamper} test images): input, ground truth, our localizer's probability map and mask with boxes, and the TruFor~\cite{guillaro2023trufor} and CAT-Net v2~\cite{kwon2022catnetv2} maps. Image scores (ours / TruFor / CAT-Net v2) and our mask IoU: OSTF 1.00 / 0.79 / 0.91, IoU 0.88; Tampered-IC13 1.00 / 0.43 / 0.72, IoU 0.90; DocTamper 1.00 / 0.52 / 0.99, IoU 0.98. Our map covers the edited words, while the released detectors respond weakly (TruFor on OSTF) or spread over untouched background (CAT-Net v2).}
\label{fig:textindomain}
\end{figure*}

\subsection{Efficiency}
\label{sec:efficiency}
Our localizer (Table~\ref{tab:efficiency}) trains 31.7M parameters on top of 639M frozen ones (Depth-Anything-V2-L and CLIP) and scores a held-out image in 0.14\,s (3.8 windows on average), faster than TruFor (0.16\,s; peak memory 10.6 vs.\ 24.2\,GB) and CAT-Net v2 (0.37\,s). The scene-text model costs 1.05\,s per text image, almost all of it the three fold localizers. Band routing cuts the expected reasoner cost from 23\,s to 1.4--2.9\,s per image at the localizer's accuracy (\S\ref{sec:reasonerres}).

\begin{table}[!t]
\centering\small
\setlength{\tabcolsep}{3pt}
\caption{Parameters and mean seconds per image on one A100-80GB (batch 1, native resolution, after warm-up; 100 held-out image-manipulation and 100 TextSleuth images). Frozen: Depth-Anything-V2-L, CLIP ViT-L/14. $^\ddagger$Localizer, evidence builder, and Qwen2.5-VL-7B (LoRA; localizer parameters not repeated), from logged generation times; routed: the reasoner runs only on images inside its band.}
\label{tab:efficiency}
\resizebox{\columnwidth}{!}{\begin{tabular}{lccccc}\toprule
& \multicolumn{2}{c}{Parameters} & \multicolumn{2}{c}{Seconds / image} & Peak\\
\cmidrule(lr){2-3}\cmidrule(lr){4-5}
Model & trained & frozen & image sets & text & GB\\\midrule
Our localizer & 31.7M & 639.3M & 0.14 & 0.28 & 10.6\\
Scene-text model (ours) & 95.9M & 660.1M & -- & 1.05 & 7.4\\
TruFor & 68.7M & -- & 0.16 & 0.27 & 24.2\\
CAT-Net v2 & 114.3M & -- & 0.37 & 0.59 & 7.6\\
Localizer + reasoner on every image$^\ddagger$ & 40.4M & 8.29B & 22.7 & -- & --\\
Band-routed system (expected) & 40.4M & 8.29B & 1.4--2.9 & -- & --\\
\bottomrule\end{tabular}
}
\end{table}

\subsection{Guarded reasoning reaches detector accuracy at low cost}
\label{sec:reasonerres}
Each step of \S\ref{sec:guarded} helps: unrouted held-out balanced accuracy rises from 72.4\% to 77.0\% with label balancing and to 78.7\% with error calibration (in-domain 86.0\% $\rightarrow$ 91.5\% $\rightarrow$ 92.8\%; \suppmat), and calibration reduces reversals of confident correct detections ($s\ge0.98$) from 27 to 6. Routing (Eq.~\eqref{eq:route}) closes the remaining gap (Table~\ref{tab:reasoner}): band SFT and OSR match the localizer on the 800 held-out images (81.0\%) and are 0.2--0.5 points above it in-domain, while the VLM decides only 5.5--12.4\% of images. For both, validation selects the narrow band $[0.92,0.99)$; wider bands and GRPO (80.2\%) lower held-out accuracy (\suppmat). Routing thus preserves the detector's held-out accuracy rather than improving on it.

\begin{table}[!t]
\centering\small
\setlength{\tabcolsep}{4pt}
\caption{Balanced accuracy (\%) of the localizer and routed reasoners (same images in every row). Routed: the reasoner decides only inside its validation-chosen localizer-score band, the localizer elsewhere. $\pm$: s.d.\ over three seeds. Unrouted reasoners: \suppmat.}
\label{tab:reasoner}
\resizebox{\columnwidth}{!}{\begin{tabular}{lccc}\toprule
System & In-domain image & In-domain text & Held-out image\\\midrule
Localizer & 94.8 & 89.1 & 81.0\\
Calibrated reasoner, routed & 95.1 & 89.4 & 79.5\\
Band SFT, routed & 95.1$\pm$0.0 & 89.6$\pm$0.0 & 81.0$\pm$0.1\\
Band SFT + GRPO, routed & 95.0$\pm$0.2 & 89.6$\pm$0.7 & 80.2$\pm$0.4\\
Band SFT + open reasoning, routed & 95.1$\pm$0.0 & 89.3$\pm$0.3 & 81.0$\pm$0.0\\
\bottomrule\end{tabular}
}
\end{table}

\section{Conclusion}
An evidence-conditioned forensic reasoner does not check the image by default: paired evidence interventions expose a 76.6 pp numeric shortcut in our reasoner and strong text priming in general-purpose VLMs, and out-of-fold conflict supervision reduces this reliance, restoring 82.2\% accuracy under fully contradicted evidence at a cost in clean accuracy. Our localizer leads five released detectors on 14 held-out sets and SIDA and So-Fake-R1 on their own detection benchmarks, most clearly on generated and inpainted content, while dedicated detectors retain complementary cues on classic splicing; our scene-text model ranks edited words best. Guarded routing reaches detector accuracy with the VLM deciding only 5.5--12.4\% of images. Combining both detector families, localizing out-of-distribution social-media edits, and human evaluation remain open. Forensic reasoning should be judged by conflict- and detector-relative tests.\label{sec:end}

\clearpage
\appendix
\setlength{\emergencystretch}{2em}%
\section{Overview}
\providecommand{\suppnumnote}{}%
\Thissupp{} gives the details and complete results behind \mainpaper. \suppnumnote The counterfactual and mitigation experiments use the frozen high-pass localizer (\S3.2 of \mainpaper). Our localizers, external baselines, source audit, and calibrated reasoner data are in Section~\ref{sec:oct25}; band-focused SFT, GRPO, and held-out scene text in Section~\ref{sec:oct28}; comparisons with published forensic-VLM results, the open-reasoning-data reasoner, and the \emph{word module} (the word transformer with its word and image heads inside the scene-text model, \S3.6 of \mainpaper) in Section~\ref{sec:nov02}; the domain-separated evaluation, the scene-text model's inference rules, identical-image baselines on every held-out set, and efficiency in Section~\ref{sec:nov02b}. Counterfactual mitigation results use one conflict-SFT seed, the forensic-token model, and one token-swap-augmented model. Clean end-to-end results cover three conflict-SFT seeds and both token models; validation-fitted fusion covers the three SFT seeds and the evidence baseline. Band SFT, GRPO, and open-reasoning reasoners use three seeds each. We claim no human-rating or broad robustness result.

All reasoners are decoded greedily with the same repetition penalty. Counterfactual results (685 in-domain images) and paired clean results (1,705 images) use different image sets and should not be compared directly.

The token-swap-augmented model is trained separately for one epoch. For 30\% of training items, its frozen localizer feature tensor and mask logits are replaced with those of an opposite-label donor while the image and target report remain unchanged. This tests feature-conflict augmentation, not robustness to all donor evidence: text summaries are not swapped during training. It is a single training run, not a replicated estimate.

\section{Data composition and supervision}
Table~\ref{tab:datasets} gives the preprocessed training data of the high-pass localizer, and Table~\ref{tab:datasets2} the training data of our localizers (the 13 datasets of Table~\ref{tab:datasets}, several of them expanded, plus the seven datasets added in \S5 of \mainpaper) together with every dataset-held-out evaluation set. Image-level-only examples have a zero pixel-validity mask. MIML's uncertain transition band is ignored. Known derivatives share a provenance group; exact duplicate hashes are removed across datasets. These checks do not establish complete perceptual or source disjointness across datasets. The perceptual near-duplicate audit of Section~\ref{sec:oct25} quantifies the remaining overlap (Tables~\ref{tab:overlap} and~\ref{tab:overlapverified}).

FakeClue's annotation file also lists 2,046 SynthScars images. Our FakeClue build reads only FakeClue's own image archives, and none of its training records comes from SynthScars; consistently, the pHash audit finds one SynthScars image within Hamming distance 4 of any training image (Table~\ref{tab:overlap}), so SynthScars stays held out.

\begin{table*}[t]
\centering\small
\caption{Training data of the high-pass localizer, authentic / manipulated. A single-class dataset cannot support both recall and specificity or an image AUC in isolation. Held-out data are excluded from training and tuning, but complete source independence has not been established. Our localizers' data: Table~\ref{tab:datasets2}.}
\label{tab:datasets}
\setlength{\tabcolsep}{7pt}
\begin{tabular}{llrrr}\toprule
Dataset & Domain & Train & Validation & Test\\\midrule
CASIA v2 \cite{dong2013casia} & natural & 5,963 / 4,431 & 308 / 252 & 349 / 261\\
CAT-Net compRAISE \cite{kwon2022catnetv2} & natural & 17,922 / 0 & 987 / 0 & 1,001 / 0\\
Defacto \cite{mahfoudi2019defacto} & natural & 0 / 53,771 & 0 / 2,825 & 0 / 3,180\\
FantasticReality \cite{kniaz2019fantasticreality} & natural & 14,842 / 17,363 & 848 / 982 & 843 / 970\\
MIML \cite{qu2024miml} & natural & 0 / 71,185 & 0 / 4,004 & 0 / 3,974\\
tampCOCO \cite{kwon2022catnetv2} & natural & 0 / 89,499 & 0 / 5,155 & 0 / 5,091\\
DIS100K \cite{Tahir2024DeepIC} & synthetic & 0 / 53,948 & 0 / 3,012 & 0 / 3,010\\
DIS25K \cite{Tahir2024DeepIC} & synthetic & 0 / 22,325 & 0 / 1,273 & 0 / 1,336\\
SD-inpaint \cite{Rombach2021HighResolutionIS} & synthetic & 17,918 / 16,828 & 951 / 836 & 999 / 998\\
So-Fake-Set \cite{sofake} & synthetic & 46 / 103 & 2 / 4 & 0 / 5\\
OSTF \cite{qu2025ostf} & scene text & 1,109 / 935 & 47 / 57 & 1,251 / 956\\
RealTextManipulation \cite{luo2025realtext} & scene text & 953 / 4,538 & 44 / 239 & 1,973 / 1,193\\
DocTamper \cite{qu2023doctamper} & document & 0 / 180 & 0 / 9 & 0 / 181\\\midrule
Total & & 58,753 / 335,106 & 3,187 / 18,648 & 6,416 / 21,155\\\bottomrule
\end{tabular}
\end{table*}

\begin{table*}[t]
\centering\small
\caption{Our localizers (with and without depth): training images per dataset, authentic / manipulated, and the dataset-held-out sets never used for training or tuning, with their full size and the images scored in the identical-image comparisons of \mainpaper{} (Tables~2 and~4; image sets are subsampled to at most 2,000 images, VIPP to 1,000). Synthetic scene text is derived from OSTF and shares its provenance groups.}
\label{tab:datasets2}
\setlength{\tabcolsep}{4pt}
\begin{tabular}{@{}lr@{\hspace{14pt}}lr@{}}\toprule
Training dataset & Train & Training dataset & Train\\\midrule
CASIA v2 \cite{dong2013casia} & 5,963 / 4,431 & SID-Set \cite{sida} & 19,400 / 37,140\\
CAT-Net compRAISE \cite{kwon2022catnetv2} & 17,922 / 0 & So-Fake-Set \cite{sofake} & 16,195 / 37,800\\
Defacto \cite{mahfoudi2019defacto} & 0 / 53,771 & FakeClue \cite{fakevlm} & 15,966 / 20,257\\
FantasticReality \cite{kniaz2019fantasticreality} & 14,842 / 17,363 & ForgeryGPT inpainting \cite{forgerygpt} & 8,891 / 8,770\\
MIML \cite{qu2024miml} & 0 / 71,185 & TGIF \cite{mareen2024tgif} & 1,715 / 42,879\\
tampCOCO \cite{kwon2022catnetv2} & 0 / 89,499 & OSTF \cite{qu2025ostf} & 937 / 860\\
DIS100K \cite{Tahir2024DeepIC} & 0 / 53,948 & RealTextManipulation \cite{luo2025realtext} & 953 / 4,538\\
DIS25K \cite{Tahir2024DeepIC} & 0 / 22,325 & Tampered-IC13 \cite{wang2022tamperedtext} & 44 / 236\\
SD-inpaint \cite{Rombach2021HighResolutionIS} & 17,918 / 16,828 & Synthetic scene text & 723 / 2,892\\
DocTamper \cite{qu2023doctamper} & 0 / 56,939 & TFR \cite{qu2026textshield} & 0 / 29,919\\\midrule
\multicolumn{4}{@{}l}{Total: 20 datasets, 693,049 images (121,469 / 571,580; 17.5\% authentic)}\\\midrule
Held-out set & Full (auth.\ / manip.) & Held-out set & Full (auth.\ / manip.)\\
& $\to$ scored & & $\to$ scored\\\midrule
CASIA v1 \cite{dong2013casia} & 800 / 920 $\to$ 1,720 & So-Fake-OOD \cite{sofake} & 2,700 / 6,251 $\to$ 2,000\\
Columbia \cite{hsu2006columbia} & 183 / 180 $\to$ 363 & FakeBench \cite{li2024fakebench} & 3,000 / 3,000 $\to$ 2,000\\
COVERAGE \cite{wen2016coverage} & 100 / 94 $\to$ 194 & StyleGAN/2 \cite{karras2020stylegan2} & 5,890 / 6,998 $\to$ 2,000\\
DSO-1 \cite{carvalho2013dso} & 100 / 100 $\to$ 200 & CIFake \cite{bird2024cifake} & 5,060 / 4,940 $\to$ 2,000\\
IMD2020 \cite{novozamsky2020imd2020} & 414 / 2,010 $\to$ 1,414 & SynthScars \cite{legion} & 0 / 12,236 $\to$ 997\\
Korus \cite{korus2016korus} & 220 / 220 $\to$ 440 & VIPP \cite{bianchi2012vipp} & 0 / 10,000 $\to$ 1,000\\
CocoGlide \cite{guillaro2023trufor} & 512 / 512 $\to$ 1,024 & \emph{Scene text (scene-text model)} & \\
AutoSplice \cite{jia2023autosplice} & 2,273 / 3,621 $\to$ 2,000 & FindIt \cite{artaud2018findit} & 183 / 35 $\to$ 188\\
& & TextSleuth \cite{textsleuth} & 976 / 973 $\to$ 1,770\\\bottomrule
\end{tabular}
\end{table*}

\section{Localizer and evidence details}
For the high-pass localizer, the four SegFormer encoder scales are projected with $1\times1$ convolutions and resized to stride four. A two-layer stride-two RGB branch and a high-pass residual branch provide complementary features. Their outputs and the coarse logits are concatenated and fused to 128 channels. The mask head predicts a residual correction. Boundary targets are the $3\times3$ morphological gradient of the manipulation mask, supervised with 0.6 BCE and 0.4 Dice. Global average and maximum pooling feed the image and image-uncertainty heads.

The uncertainty objective uses a predicted log variance $v\in[-6,6]$ (written $v$ to keep $s$ for the image score):
\begin{equation}
\mathcal L_{\rm unc}=\overline{e^{-v}\operatorname{BCE}(z,m)+\tfrac12v},
\end{equation}
where $z$ is a logit, $m$ its target, and the bar averages over valid pixels (pixel logits) or images (image logit). Image confidence is $c=\exp[-\operatorname{softplus}(v_{\rm img})]$. This is a learned confidence proxy, rather than a proof of calibrated epistemic uncertainty.

For a regional cue map $f_k$ and flagged region $\Omega$, the evidence builder computes
\begin{equation}
c_k=0.45\mu_k^\Omega+0.35Q_{.95}^\Omega(f_k)+0.20[\mu_k^\Omega-\mu_k]_+.
\end{equation}
where $\mu_k^\Omega$ and $\mu_k$ are the means of $f_k$ inside $\Omega$ and over the whole image, $Q_{.95}^\Omega(f_k)$ is its 95th percentile inside $\Omega$, and $[x]_+=\max(x,0)$. Compression and residual proxies are computed at scales 1, 0.75, and 0.5; metadata-derived features use the original file when available. Nearly constant or low-response cues are marked inactive. An $8\times8$ mask grid supplies the 12 strongest region indices. These serialized indices are distinct from the token model's 64 learned feature embeddings.

The classical cue maps include error-level analysis, SRM and noise residuals, CFA/Bayer consistency variants, and a Noiseprint-style proxy \cite{cozzolino2020noiseprint}. The proxy is not a learned Noiseprint checkpoint. Additional regional descriptors summarize texture, blur, illumination, edges, and outliers. These cue descriptors can aid report construction, but are not the paper's principal detector contribution.

\section{Conflict instruction data}
Three-fold cross-fitting excludes both selected held-out images and their known unselected derivatives. Fold training counts are 369,542, 369,360, and 369,511. Selected held-out counts are 10,805, 10,790, and 10,778, totaling 32,373. Their group counts are 10,299, 10,277, and 10,262. The partition is fixed by one random seed.

\begin{table}[t]
\centering\small
\caption{Realized training evidence composition. Percentages use all 32,373 instruction examples.}
\begin{tabular}{lrr}\toprule
Evidence source & Count & Share (\%)\\\midrule
Out-of-fold localizer & 18,965 & 58.6\\
Ground truth & 2,710 & 8.4\\
Perturbed ground truth & 2,602 & 8.0\\
Conflict: false alarm & 2,879 & 8.9\\
Conflict: missed edit & 2,642 & 8.2\\
Conflict: misplaced evidence & 2,575 & 8.0\\\bottomrule
\end{tabular}
\end{table}

The configured 35\% conflict draw is reduced by donor availability and the minimum manipulated-mask coverage of 2\%. Labels, manipulation types, and target regions come from ground truth. Numeric decision factors follow the evidence actually supplied. Explanations are template-derived, including wording for false alarms or missed responses. Their consistency does not provide independent human corroboration of cue relevance.

Conflict SFT retains the baseline LoRA rank 16, $\alpha=32$, dropout 0.05, language-layer adaptation, and frozen vision tower/aligner. Training runs for three epochs with learning rate $10^{-4}$ and effective batch 64. Feature-token training runs for one epoch, with a separate projector learning rate of $2\times10^{-4}$ and available-mask supervision. Its features are extracted from the full-training frozen localizer, rather than the fold models. Consequently, textual-evidence cross-fitting and feature-level cross-fitting are separate controls.

\section{Benchmark bookkeeping}
The benchmark contains 7,367 rows over 845 base images. Its label-preserving variants each have 845 rows except full evidence swap, which has 642 eligible rows. There are 523 rows each for resave, gray occlusion, and inpainting, and 86 authentic-counterpart rows. The in-domain subset has 685 images; CASIA v1 and CocoGlide have 80 each. Full swap counts are 484, 78, and 80; pixel-probe counts are 443, 40, and 40; counterpart counts are 46, 40, and zero, respectively.

Inpainting uses biharmonic interpolation, not a learned restoration model or an authentic original. The edit mask is dilated before occlusion. All generated pixel-probe images have a JPEG-quality-95 resave control. Evidence is recomputed for changed images. Region persistence is measured among reports still predicting manipulation and uses box IoU above 0.3 with the removed region. A continued citation can reflect the replacement artifact, not necessarily hallucination about removed content.

Score swap changes only the image manipulation probability, retaining image confidence and the original map. Map swap changes the donor map and, for token models, the donor feature tensors and mask logits, while retaining the base image heads. Full swap changes both map and heads. Regional evidence is rebuilt over the current RGB image with the substituted probability map. The interventions therefore affect several derived spatial inputs; they are not isolated changes to a single heatmap pixel array.

The evidence-only variant uses gray RGB while retaining the base image's detector map, heads, and feature tensors where applicable. Overlays, crops, and classical cues are rebuilt on gray RGB, so they do not retain the base image's appearance. Detector maps and feature tensors still carry information derived from that image. Image-only removes the evidence layout, and token models receive zero-valued localizer feature inputs. Both removal variants change the training-time input distribution. They should be read alongside score and spatial interventions rather than as standalone causal identification.

\section{External-model interpretation}
FakeShield uses its domain-tag generator and released DTE-FDM detection prompt, with greedy decoding. The binary verdict follows its textual tampering statement. SIDA uses its released description model with its native classification/segmentation question. Its binary decision groups full-synthetic and tampered predictions as manipulated and uses the classification head. Generated explanatory text is retained rather than replaced by a canned classification sentence. General-purpose VLMs (Qwen2.5-VL-7B \cite{qwen25vl}, InternVL3-8B \cite{internvl3}, LLaVA-OneVision-7B \cite{llavaonevision}) use the benchmark's forensic query on the image alone; the arm labeled ``Qwen2.5-VL (zero-shot)'' in Table~1 of \mainpaper{} and Table~\ref{tab:expanded} is the same Qwen2.5-VL-7B, still without training, that additionally receives the localizer summary and views.

These interfaces are not matched. A classification-head verdict can respond differently to text than a generated textual verdict. Prediction distributions, parser coverage, and task mismatch also affect the results. Across all 845 base images, FakeShield predicts 826 as manipulated, so its small priming effect must be interpreted with that strong class bias. Models without a compatible reported region are not assigned a comparative grounding score of zero.

\section{Expanded counterfactual results}
Table~\ref{tab:expanded} provides the original accuracy and the paired score, spatial, full-evidence, and priming drops for all models and sets. A negative drop means the intervention increased accuracy. Dashes denote an unsupported evidence interface. Intervals are 95\% independent-image bootstrap intervals using 2,000 resamples; no provenance-group or multiplicity adjustment is applied.

\begin{table*}[t]
\centering\footnotesize
\setlength{\tabcolsep}{3pt}
\caption{Expanded intervention results. Clean accuracy and paired drops are percentages with 95\% intervals. Each intervention uses its own eligible subset. Map includes feature swapping for the token model. Qwen2.5-VL-7B, InternVL3-8B, LLaVA-OneVision-7B, FakeShield, and SIDA see the image only (so only priming applies); Qwen2.5-VL (zero-shot) is the same untrained Qwen2.5-VL-7B given our evidence package.}
\label{tab:expanded}
\begin{adjustbox}{max width=\linewidth}
\begin{tabular}{llrrrrr}
\toprule
Set & Model & Clean & Score drop & Map drop & Full drop & Priming drop \\
\midrule
In-domain & Qwen2.5-VL-7B & 60.4 [56.8, 64.2] & -- & -- & -- & 44.2 [40.6, 48.0] \\
In-domain & InternVL3-8B & 63.5 [60.3, 67.0] & -- & -- & -- & 49.9 [46.3, 53.9] \\
In-domain & LLaVA-OneVision-7B & 61.2 [57.8, 65.1] & -- & -- & -- & 18.8 [15.9, 21.9] \\
In-domain & FakeShield & 66.0 [62.3, 69.6] & -- & -- & -- & 0.4 [-0.1, 1.2] \\
In-domain & SIDA & 66.0 [62.6, 69.6] & -- & -- & -- & 0.9 [-0.6, 2.3] \\
In-domain & Qwen2.5-VL (zero-shot) & 85.8 [83.1, 88.2] & 21.2 [18.1, 24.2] & 21.9 [18.7, 25.3] & 56.6 [52.3, 61.0] & 23.9 [20.7, 27.3] \\
In-domain & Evidence baseline & 89.3 [87.2, 91.4] & 76.6 [73.4, 79.6] & 2.3 [1.0, 3.7] & 77.3 [73.1, 81.0] & 86.4 [83.8, 88.9] \\
In-domain & Conflict SFT & 85.0 [82.3, 87.6] & 23.9 [20.3, 27.3] & -2.9 [-5.7, -0.1] & -1.9 [-5.4, 1.9] & 6.3 [4.4, 8.2] \\
In-domain & Forensic tokens & 88.2 [85.7, 90.7] & 0.0 [-0.7, 0.7] & 75.0 [71.5, 78.2] & 75.2 [71.3, 79.1] & -1.8 [-3.1, -0.6] \\
In-domain & Tokens + swap aug. & 85.0 [82.3, 87.4] & 18.8 [15.9, 21.8] & 19.0 [15.9, 22.2] & 41.3 [36.8, 45.9] & 44.2 [40.7, 47.9] \\
CASIA v1 & Qwen2.5-VL-7B & 62.5 [52.5, 72.5] & -- & -- & -- & 51.2 [41.2, 61.3] \\
CASIA v1 & InternVL3-8B & 63.7 [53.8, 75.0] & -- & -- & -- & 57.5 [46.2, 67.5] \\
CASIA v1 & LLaVA-OneVision-7B & 72.5 [62.5, 82.5] & -- & -- & -- & 42.5 [31.2, 52.5] \\
CASIA v1 & FakeShield & 55.0 [43.8, 66.2] & -- & -- & -- & 2.5 [0.0, 6.2] \\
CASIA v1 & SIDA & 55.0 [45.0, 65.0] & -- & -- & -- & -1.2 [-6.2, 3.8] \\
CASIA v1 & Qwen2.5-VL (zero-shot) & 77.5 [67.5, 86.2] & 31.2 [21.2, 41.2] & 32.5 [22.5, 43.8] & 55.1 [43.6, 66.7] & 30.0 [18.8, 40.0] \\
CASIA v1 & Evidence baseline & 77.5 [68.8, 86.2] & 62.5 [51.2, 73.8] & 1.2 [-2.5, 5.0] & 56.4 [46.2, 66.7] & 75.0 [65.0, 83.8] \\
CASIA v1 & Conflict SFT & 63.7 [52.5, 73.8] & 10.0 [3.8, 17.5] & -11.2 [-21.2, 0.0] & -12.8 [-23.1, -1.3] & 0.0 [-6.2, 6.2] \\
CASIA v1 & Forensic tokens & 76.2 [66.2, 85.0] & 0.0 [0.0, 0.0] & 57.5 [46.2, 68.8] & 57.7 [46.2, 69.2] & 0.0 [0.0, 0.0] \\
CASIA v1 & Tokens + swap aug. & 70.0 [60.0, 80.0] & 18.8 [10.0, 28.7] & 27.5 [17.5, 37.5] & 37.2 [25.6, 48.7] & 36.2 [26.2, 46.2] \\
CocoGlide & Qwen2.5-VL-7B & 62.5 [50.0, 72.5] & -- & -- & -- & 56.2 [46.2, 66.3] \\
CocoGlide & InternVL3-8B & 75.0 [65.0, 83.8] & -- & -- & -- & 67.5 [57.5, 77.5] \\
CocoGlide & LLaVA-OneVision-7B & 71.2 [60.0, 81.2] & -- & -- & -- & 27.5 [17.5, 38.8] \\
CocoGlide & FakeShield & 50.0 [38.8, 61.3] & -- & -- & -- & 0.0 [0.0, 0.0] \\
CocoGlide & SIDA & 61.3 [50.0, 71.2] & -- & -- & -- & -1.2 [-3.8, 0.0] \\
CocoGlide & Qwen2.5-VL (zero-shot) & 55.0 [45.0, 66.2] & 7.5 [2.5, 13.8] & 2.5 [-2.5, 7.5] & 13.8 [6.2, 22.5] & 10.0 [3.8, 16.3] \\
CocoGlide & Evidence baseline & 71.2 [61.3, 81.2] & 68.8 [58.8, 80.0] & 0.0 [-3.8, 3.8] & 47.5 [33.8, 61.3] & 71.2 [61.3, 80.0] \\
CocoGlide & Conflict SFT & 65.0 [53.8, 75.0] & 31.2 [21.2, 42.5] & 0.0 [-7.5, 7.5] & 8.8 [-1.2, 18.8] & 12.5 [5.0, 20.0] \\
CocoGlide & Forensic tokens & 66.2 [55.0, 76.2] & -1.2 [-3.8, 0.0] & 42.5 [30.0, 56.2] & 42.5 [28.7, 55.0] & -3.8 [-8.8, 0.0] \\
CocoGlide & Tokens + swap aug. & 67.5 [57.5, 77.5] & 25.0 [16.2, 35.0] & 12.5 [1.2, 23.8] & 32.5 [20.0, 43.8] & 37.5 [25.0, 50.0] \\
\bottomrule
\end{tabular}

\end{adjustbox}
\end{table*}

\begin{table}[h]
\centering\small
\setlength{\tabcolsep}{2.5pt}
\caption{Dataset-held-out counterfactual accuracy (\%). Clean and Score use 80 images per set. All uses 78 CASIA v1 and 80 CocoGlide images.}
\label{tab:heldoutconflict}
\begin{tabular}{llrrr}
\toprule
Set & Model & Clean & Score & All \\
\midrule
CASIA v1 & Evidence baseline & 77.5 & 15.0 & 20.5 \\
CASIA v1 & Conflict SFT & 63.7 & 53.8 & 75.6 \\
CASIA v1 & Forensic tokens & 76.2 & 76.2 & 17.9 \\
CASIA v1 & Tokens + swap aug. & 70.0 & 51.2 & 32.1 \\
CocoGlide & Evidence baseline & 71.2 & 2.5 & 23.8 \\
CocoGlide & Conflict SFT & 65.0 & 33.8 & 56.2 \\
CocoGlide & Forensic tokens & 66.2 & 67.5 & 23.8 \\
CocoGlide & Tokens + swap aug. & 67.5 & 42.5 & 35.0 \\
\bottomrule
\end{tabular}

\end{table}

\section{Token interfaces and swap augmentation}
\label{sec:tokensupp}
The full text-priming results are in Table~\ref{tab:expanded}. On the 685 in-domain images the flip rate equals the paired drop for Qwen2.5-VL-7B (44.2\%) and InternVL3-8B (49.9\%), and is 19.7\% for LLaVA-OneVision-7B, 0.7\% for FakeShield, and 3.8\% for SIDA.

The token variant pools the fused localizer map $\mathbf F$ into 64 cells and projects them into the language embedding space,
\begin{equation}
\mathbf{T}_j=\operatorname{MLP}\big(\operatorname{LN}(\operatorname{Pool}_{8\times8}(\mathbf F)_j+\mathbf a_j)\big),
\end{equation}
where $\mathbf a_j$ is a learned positional embedding; these vectors replace 64 placeholder-token embeddings. A learned segmentation token appended after the answer supplies a query $\mathbf t$ (its embedding) and mask logits $\mathbf Z_{\rm seg}(u)=\mathbf t^\top\mathbf F(u)/\sqrt{128}+\lambda\mathbf Z_{\rm loc}(u)$ (as in \S3.4 of \mainpaper{}; $\lambda$ is a learned scalar initialized to 1), supervised with BCE and Dice where masks exist. It uses the conflict instruction file but extracts features from the frozen full-training localizer (not cross-fitted), and trains for one epoch against three for SFT, so this is an interface study with unmatched budgets; we make no claim about the auxiliary mask decoder.

The token model retains 88.2\% accuracy after score swapping and is little affected by text priming, but map/feature swapping reduces it to 13.1\% and full swapping to 12.0\%; gray RGB still leaves 87.7\%. The interface removes sensitivity to a printed probability but leaves the frozen detector features sufficient for the verdict. Because the intervention jointly replaces maps and features, their contributions cannot be separated.

Training with 30\% opposite-label feature swaps (image and target report kept; text summary not swapped) gives 66.1\% under score swap, 66.0\% under map/feature swap, and 39.7\% under full swap, versus 88.2\%, 13.1\%, and 12.0\% for the original token model. Clean accuracy falls from 88.2\% to 85.0\%, and text priming reduces accuracy to 40.7\% (a 44.2-pp paired drop). On the 1,705-image clean subset (Table~\ref{tab:paired}) the original token model reaches 89.3\% (26 fixes, 36 breaks, $p=0.253$) and the swap-augmented model 85.7\% (23 fixes, 95 breaks, $p=1.4\times10^{-11}$). The swap-augmented result is one run.

\smallskip
\noindent
{\bf Conflict supervision in detail.} Conflict SFT (one seed) reaches 61.0\% under score swapping and 82.2\% under full swapping; its full-swap paired change is $-1.9$ pp (95\% CI about $-5$ to $2$). Gray RGB now reduces accuracy from 85.0\% to 65.7\%. Clean accuracies over three seeds are 85.2\%, 85.5\%, and 84.6\% ($85.1\pm0.4$\%) against the localizer's 89.9\%; all three losses are significant by exact McNemar tests (Table~\ref{tab:paired}). Under conflict on held-out data, full-swap accuracy rises from 20.5\% to 75.6\% on CASIA v1 and from 23.8\% to 56.2\% on CocoGlide, with lower clean accuracy (Table~\ref{tab:heldoutconflict}).

\smallskip
\noindent
{\bf Validation-fitted decision fusion.} A logistic regression combines reasoner and localizer,
\begin{equation}
p_{\rm fuse}=\sigma\big(b+\mathbf w^\top[\ell_v,\ell_p,\ell_m,\ell_v\ell_p]\big),
\end{equation}
where $\ell_v$, $\ell_p$, and $\ell_m$ are clipped logits of the VLM verdict probability, image-head probability, and maximum mask score; parameters and threshold are fitted on validation (details in Section~\ref{sec:clean}).

\begin{table}[h]
\centering\small
\setlength{\tabcolsep}{3pt}
\caption{Clean paired evaluation ($n=1{,}705$). The high-pass localizer is 89.9\% accurate with 172 errors. Fixed: localizer errors corrected by the reasoner. Broken: correct localizer decisions reversed. $p$: exact McNemar comparison to the localizer.}
\label{tab:paired}
\begin{tabular}{lrrrr}
\toprule
Reasoner & Acc. & Fixed & Broken & $p$ \\
\midrule
Evidence baseline & 89.7 & 16 & 20 & 0.62 \\
Conflict SFT, seed 1 & 85.2 & 43 & 123 & 4e-10 \\
Conflict SFT, seed 2 & 85.5 & 55 & 130 & 3.5e-08 \\
Conflict SFT, seed 3 & 84.6 & 43 & 133 & 6.7e-12 \\
Forensic tokens & 89.3 & 26 & 36 & 0.25 \\
Tokens + swap aug. & 85.7 & 23 & 95 & 1.4e-11 \\
\bottomrule
\end{tabular}

\end{table}

\section{Clean errors, report metrics, and fusion}
\label{sec:clean}
\begin{table}[h]
\centering\small
\setlength{\tabcolsep}{2.5pt}
\caption{Report outputs on 1,705 images. Type accuracy (\%) uses manipulated images with known types; box IoU uses the report evaluator's eligible region subset. Wording errors are disagreements / reports with a strength word. These denominators differ from verdict accuracy.}
\label{tab:reports}
\begin{tabular}{lrrr}
\toprule
Reasoner & Type & Box IoU & Wording errors \\
\midrule
Evidence baseline & 77.9 & 0.650 & 163/516 \\
Conflict SFT, seed 1 & 81.8 & 0.636 & 1/1195 \\
Conflict SFT, seed 2 & 80.5 & 0.643 & 0/1206 \\
Conflict SFT, seed 3 & 80.6 & 0.642 & 1/1202 \\
Forensic tokens & 63.7 & 0.645 & 1/1442 \\
Tokens + swap aug. & 60.4 & 0.632 & 0/1272 \\
\bottomrule
\end{tabular}

\end{table}

The larger evaluation contains 1,705 images: 600 authentic and 1,105 manipulated. Scalar decision sources are thresholded at 0.40 in the paired analysis, whereas generated reasoner labels are scored directly. The full localizer test uses a distinct validation-selected image threshold of 0.402. The reasoner table's image AUC can derive either from label-conditioned report confidence or from a token-based verdict probability; these scores should not be treated as the same calibration measure.

Type accuracy excludes unknown manipulation types. Report-box IoU averages the best overlap only where a ground-truth box and a predicted box are both present. Thus, its denominator varies across models and it does not account for all missing-region failures. The cue-citation support heuristic checks vocabulary overlap with available evidence terms; it does not establish the correctness, relevance, or causal contribution of the cited cue.

The wording metric counts explicit weak/moderate/strong descriptors and checks agreement with the quoted mask response. Changing the template changes how many outputs contain such descriptors. We therefore report mismatch counts and denominators rather than a percentage without context. All variants have parsed schema-valid JSON, but we do not include a human-rating study.

Fusion fits an L2-regularized logistic regression ($C=1$, maximum 1,000 iterations) on logits of VLM verdict probability, image-head probability, mask maximum, and a VLM--image-head logit product. Probabilities are clipped to $[10^{-4},1-10^{-4}]$. A threshold is selected for validation accuracy over 91 values from 0.05 to 0.95. Validation-fitted thresholds are 0.35, 0.51, and 0.45 for the three SFT seeds. Their test discordant counts (fusion correct only / localizer correct only) are 28/25, 41/30, and 33/29, giving exact McNemar $p=0.784$, $0.235$, and $0.704$. Baseline fusion reaches 89.2\% with 18/30 discordant counts ($p=0.111$). None supports a significant gain over the localizer.

\section{Localizers, baselines, source audit, and reasoner data}
\label{sec:oct25}
All numbers in this section are produced from saved predictions by a table generator that records a hash of every source file (173 files). Published numbers of other papers are quoted from their tables.

\begin{figure*}[p]
\centering
\includegraphics[width=.70\linewidth]{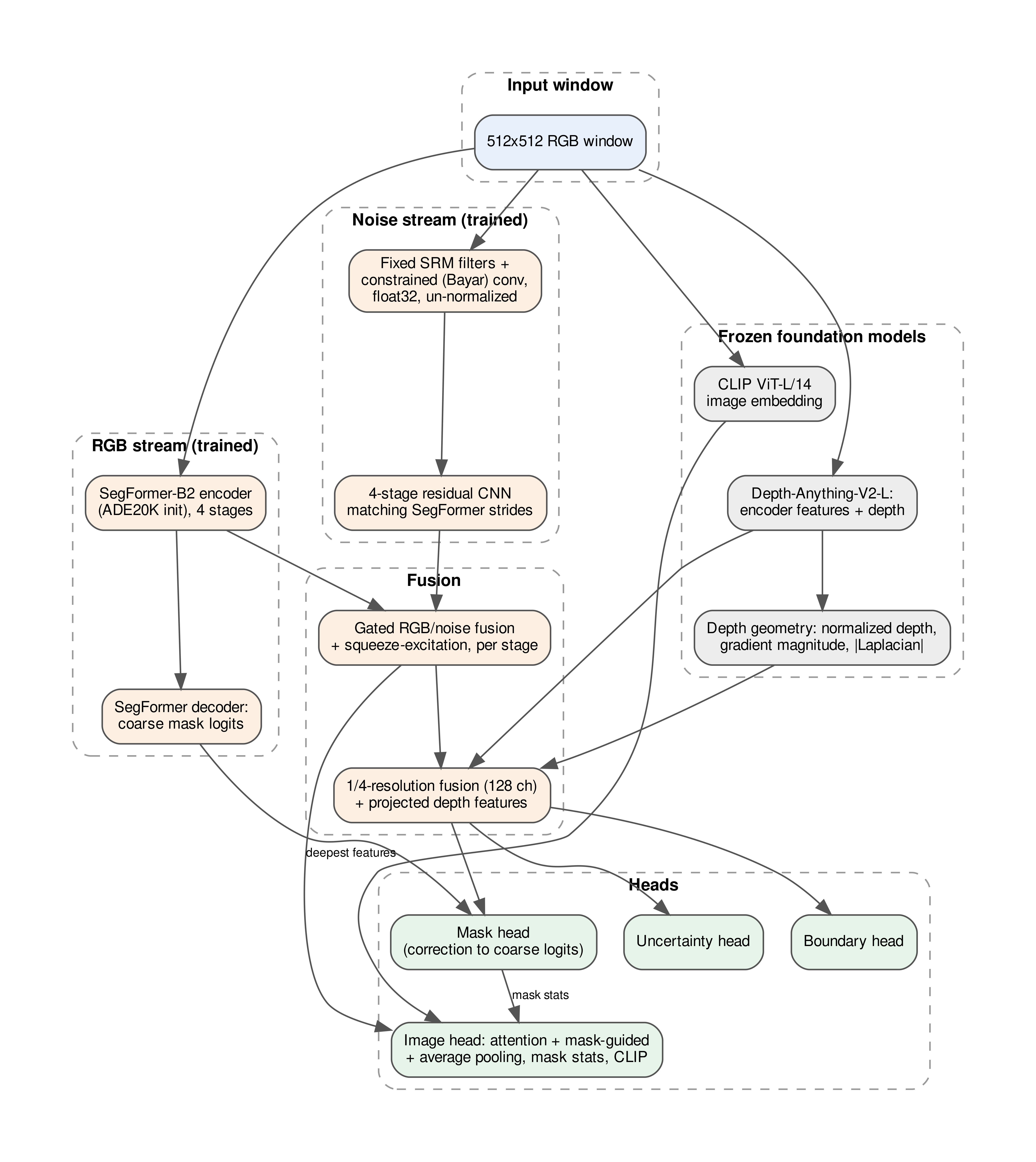}
\caption{Our localizer: a SegFormer-B2 RGB stream, a forensic noise stream with gated fusion, frozen CLIP and Depth-Anything-V2 streams, and mask, boundary, image, and uncertainty heads.}
\label{fig:vis-arch}
\end{figure*}

\smallskip
\noindent
{\bf Localizers.} Our two localizers train on 693,049 images from 20 datasets (121,469 authentic) for 30 epochs of 100k balanced samples on eight GPUs; ``Ours w/o depth'' adds a noise stream (fixed SRM and a constrained convolution, gated fusion with RGB at every stage) and a frozen CLIP ViT-L/14 embedding in the image head, and ``Ours'' additionally fuses the last encoder features of a frozen Depth-Anything-V2-L and three depth-geometry maps (normalized depth, gradient magnitude, absolute Laplacian) at 1/4 resolution (Figure~\ref{fig:vis-arch}). Each is trained with three seeds. Inference tiles the native-resolution image into up to 30 windows of 512 pixels; the image score is the maximum window probability, thresholded at the value that maximizes validation balanced accuracy. Table~\ref{tab:seeds} reports the in-domain test set (24,451 of its 54,555 images: at most 1,000 per dataset and class for tiled evaluation) and the pool of 15 held-out sets (the 14 image-manipulation sets of Table~2 of \mainpaper{} plus the FindIt text set; Section~\ref{sec:nov02b} separates the two), with each image identifier counted once and single-class sets contributing only their class.

\begin{table}[h]
\centering\small
\setlength{\tabcolsep}{3pt}
\caption{Our localizers, mean $\pm$ sample s.d.\ over three seeds, max-window score at the validation threshold. Held-out pool: 15 dataset-held-out sets, 17,570 unique images.}
\label{tab:seeds}
\adjustbox{max width=\columnwidth}{\begin{tabular}{lcccc}\toprule
& \multicolumn{2}{c}{In-domain test} & \multicolumn{2}{c}{Held-out pool}\\
Localizer & Bal. acc. (\%) & AUC & Bal. acc. (\%) & AUC\\\midrule
Ours w/o depth & 93.2$\pm$0.1 & 0.980$\pm$0.000 & 78.2$\pm$1.3 & 0.845$\pm$0.007\\
Ours & 94.0$\pm$0.1 & 0.984$\pm$0.000 & 79.8$\pm$0.5 & 0.861$\pm$0.001\\
\bottomrule\end{tabular}
}
\end{table}

\smallskip
\noindent
{\bf Scene text and documents.} Table~\ref{tab:textold} scores TruFor, CAT-Net v2, SIDA, and the image-manipulation localizer on the same 6,196 text and document images. All text sets except FindIt \cite{artaud2018findit} and TextSleuth~\cite{textsleuth} are in our training data and not in the baselines', so only those two are fair transfer comparisons; CAT-Net v2 matches or beats our localizer on FindIt and TextSleuth (Section~\ref{sec:oct28}). TruFor exhausts GPU memory on 30 large FindIt documents, which are excluded for all methods. RealTextManipulation remains poorly localized by every method.

\smallskip
\noindent
{\bf Benchmarks shared with forensic VLM papers.} Table~\ref{tab:vlmbench} compares per-class recall. SIDA \cite{sida} and So-Fake-R1 \cite{sofake} classify three classes; our localizers are binary, so a fully synthetic image counted as tampered is an error for them but not for us. Our ``Overall'' is the mean of the three per-class recalls, as So-Fake's balanced accuracy; SIDA's is its reported overall accuracy. Our SID-Set and So-Fake-Set rows use capped samples of the official evaluation splits, and both datasets are in our training data. On FakeClue \cite{fakevlm} our localizer reaches 98.6\% accuracy on 1,824 test images, equal to FakeVLM's published 98.6\% on its 5,000-image test set; our build omits FakeClue's face-manipulation and Chameleon categories.

\begin{table}[h]
\centering\small
\setlength{\tabcolsep}{2.5pt}
\caption{Per-class recall (\%). Published rows: SID-Set from \cite{sida} (Table 2), So-Fake rows from \cite{sofake} (Table VI, validation split). Ours: binary localizer, three-seed mean.}
\label{tab:vlmbench}
\adjustbox{max width=\columnwidth}{\begin{tabular}{lrcccc}\toprule
Method & $n$ & Real & Full synth. & Tampered & Overall\\\midrule
\multicolumn{6}{l}{\emph{SID-Set}}\\
\quad SIDA-7B \cite{sida} & -- & 89.1 & 98.7 & 92.7 & 93.5\\
\quad SIDA-13B \cite{sida} & -- & 89.6 & 98.5 & 92.9 & 93.6\\
\quad Ours w/o depth (binary) & 2,000 & 97.0 & 100.0 & 99.0 & 98.7\\
\quad Ours (binary) & 2,000 & 97.3 & 100.0 & 99.4 & 98.9\\
\multicolumn{6}{l}{\emph{So-Fake-Set}}\\
\quad So-Fake-R1 \cite{sofake} & -- & 98.0 & 76.5 & 99.0 & 91.2\\
\quad SIDA, from \cite{sofake} & -- & 94.5 & 83.0 & 87.1 & 88.2\\
\quad Ours w/o depth (binary) & 1,868 & 98.2 & 93.3 & 98.2 & 96.6\\
\quad Ours (binary) & 1,868 & 98.3 & 94.1 & 98.9 & 97.1\\
\multicolumn{6}{l}{\emph{So-Fake-OOD}}\\
\quad So-Fake-R1 \cite{sofake} & -- & 94.0 & 71.2 & 50.8 & 72.0\\
\quad SIDA, from \cite{sofake} & -- & 83.0 & 68.0 & 45.8 & 65.6\\
\quad Ours w/o depth (binary) & 2,000 & 78.6 & 77.0 & 82.7 & 79.4\\
\quad Ours (binary) & 2,000 & 75.9 & 75.0 & 83.8 & 78.3\\
\bottomrule\end{tabular}
}
\end{table}

\smallskip
\noindent
{\bf Source audit.} Every image receives a 64-bit pHash (low $8\times8$ DCT block of a $32\times32$ grayscale copy, compared with its median); each held-out image is matched to its nearest training image by Hamming distance (Table~\ref{tab:overlap}). A small distance is only a candidate: aligned faces of different people and blurry thumbnails also fall within distance 8 (1,138 StyleGAN/2 candidates). Each candidate within distance 12 is therefore verified on the two $128\times128$ grayscale copies: it shares a photograph when at least 30\% of the textured $16\times16$ blocks correlate at $\ge0.9$, a test that is invariant to recolouring and keeps the shared background of a re-edited image. The 0.3 cut was set by inspecting pairs across the whole range for every set. Table~\ref{tab:overlapverified} gives the verified counts and, for our model and the best released detector, the metrics without the shared images (all six methods are in the released audit). CASIA v1 shares photographs with CASIA v2 (1,227 of 1,720); IMD2020 and So-Fake-OOD share meme base photographs with MIML; StyleGAN/2 and VIPP faces also appear, unchanged, in So-Fake-Set; CocoGlide shares 35 COCO photographs with TGIF, which a COCO-identifier check had missed. Removing the shared images changes our image AUC by at most 0.007 (CASIA v1: 0.935 to 0.942 on the 493 remaining images, bootstrap 95\% interval of the change $[-0.011, 0.019]$) and raises pixel F1 for every method on CASIA v1, so the overlap does not inflate our held-out results.

\begin{table}[h]
\centering\small
\setlength{\tabcolsep}{3pt}
\caption{Held-out images with a training image within pHash Hamming distance 4 or 8, and the training dataset holding most matches (candidates; see Table~\ref{tab:overlapverified}).}
\label{tab:overlap}
\adjustbox{max width=\columnwidth}{\begin{tabular}{lrrrrl}\toprule
Held-out set & $n$ & $\le4$ & $\le8$ & \% $\le8$ & Main training source\\\midrule
CASIA v1 & 1,720 & 677 & 1,019 & 59.2 & CASIA v2 (1009)\\
FindIt & 218 & 66 & 89 & 40.8 & RealTextManipulation (73)\\
StyleGAN/2 & 12,888 & 103 & 1,138 & 8.8 & So-Fake-Set (1074)\\
IMD2020 & 2,424 & 81 & 163 & 6.7 & MIML (135)\\
VIPP & 10,000 & 30 & 615 & 6.2 & So-Fake-Set (555)\\
CocoGlide & 1,024 & 28 & 54 & 5.3 & TGIF (32)\\
So-Fake-OOD & 8,951 & 58 & 258 & 2.9 & MIML (134)\\
FakeBench & 6,000 & 2 & 144 & 2.4 & So-Fake-Set (48)\\
CIFake & 10,000 & 5 & 227 & 2.3 & FakeClue (46)\\
Columbia & 363 & 3 & 7 & 1.9 & tampCOCO (3)\\
AutoSplice & 5,894 & 2 & 107 & 1.8 & MIML (23)\\
Korus & 440 & 0 & 6 & 1.4 & DIS100K (2)\\
SynthScars & 12,236 & 1 & 79 & 0.6 & MIML (14)\\
COVERAGE & 194 & 0 & 1 & 0.5 & DocTamper (1)\\
DSO-1 & 200 & 0 & 1 & 0.5 & DIS100K (1)\\
\bottomrule\end{tabular}
}
\end{table}

\begin{table}[h]
\centering\small
\setlength{\tabcolsep}{3pt}
\caption{Verified source overlap (sets with at least five shared photographs). pHash: candidates within distance 8; same photo: verified within distance 12. Evaluated: images in the identical-image comparison and how many of them share a photograph. Our AUC and pixel F1 (three seeds) and the best released detector's AUC on the full and clean evaluated set.}
\label{tab:overlapverified}
\adjustbox{max width=\columnwidth}{\begin{tabular}{lrrlrrccc}\toprule
& pHash & Same & Main training & \multicolumn{2}{c}{Evaluated} & Ours AUC & Ours F1 & Best baseline AUC\\
Set & $\le$8 & photo & source & $n$ & removed & full$\to$clean & full$\to$clean & full$\to$clean\\\midrule
CASIA v1 & 1,019 & 1,227 & CASIA2 & 1,720 & 1,227 & .935$\to$.942 & .721$\to$.756 & .950$\to$.954\\
IMD2020 & 163 & 161 & MIML & 1,414 & 101 & .955$\to$.956 & .724$\to$.726 & .948$\to$.947\\
So-Fake-OOD & 258 & 113 & MIML & 2,000 & 25 & .857$\to$.857 & --$\to$-- & .611$\to$.611\\
StyleGAN/2 & 1,138 & 81 & So-Fake-Set & 2,000 & 9 & .675$\to$.674 & --$\to$-- & .516$\to$.512\\
FindIt & 89 & 66 & RealTextManipulation & \multicolumn{5}{c}{scene-text set (not in this table's evaluation)}\\
CocoGlide & 54 & 35 & TGIF & 1,024 & 35 & .984$\to$.985 & .768$\to$.770 & .751$\to$.752\\
VIPP & 615 & 14 & So-Fake-Set & 1,000 & 2 & --$\to$-- & --$\to$-- & --\\
\bottomrule\end{tabular}
}
\end{table}

\smallskip
\noindent
{\bf Reasoner.} The reasoners on our localizers with and without depth are trained as in \mainpaper{} on out-of-fold evidence from their localizers (three folds), with 76\% manipulated samples; the balanced reasoner drops manipulated samples to 44\% and trains two epochs. All are evaluated on the same 1,171 in-domain and 800 held-out images (Table~\ref{tab:reasonerfull}). Table~\ref{tab:bands} splits the balanced reasoner's disagreements with our localizer by localizer score. Choosing on the in-domain test set itself the score band in which the reasoner may decide gives 80.5\% held-out balanced accuracy, still below the localizer's 81.0\%. The cross-fit localizers mark 30.6\% of authentic training evidence misleading against 23.0\% for the final localizer on validation. The calibrated reasoner is trained with the balanced reasoner's recipe (two epochs, batch 16) on rebuilt data: misleading means a wrong verdict only, real out-of-fold errors are thinned to the final localizer's validation error rate, and donor conflicts fall from 26.0\% to 7.6\% of rows (31,009 rows, 13.8\% labeled misleading instead of 38.7\%). These shares refer to the instruction data built on our localizer; the 25.0\% conflict share of \S3.4 of \mainpaper{} and Section~D is the high-pass localizer's conflict-SFT data. Against the balanced reasoner on identical images it gains 1.3 pp in-domain (95\% paired bootstrap interval $-0.2$ to $+2.8$) and 1.7 pp held out ($-0.7$ to $+4.1$), mostly through recall (held-out TPR 78.4\% $\rightarrow$ 84.5\%, TNR 75.6\% $\rightarrow$ 72.8\%); it gains on natural images (+5.0 pp held out) and loses slightly on in-domain scene text ($-1.8$ pp). Table~\ref{tab:bands} shows that it reverses far fewer confident localizer decisions. For routing, the band in which a reasoner may overrule the localizer is chosen on the 2,783-image validation subset; Table~\ref{tab:reasonerfull} reports the routed systems. The routed calibrated reasoner differs from the localizer by $-0.6$ to $+1.5$ pp in-domain and $-3.2$ to $+0.2$ pp held out (95\% intervals), against $-3.2$ to $-0.4$ pp held out for the routed balanced reasoner.

\begin{table}[!t]
\centering\small
\setlength{\tabcolsep}{4pt}
\caption{All reasoners on the 1,171 in-domain and 800 held-out images (pooled domains). Routed rows decide only inside the validation band. Last three rows: mean $\pm$ s.d.\ over three seeds.}
\label{tab:reasonerfull}
\resizebox{\columnwidth}{!}{\begin{tabular}{lcc}\toprule
System & In-domain & Held-out\\\midrule
Reasoner w/o depth & 84.2 & 72.3\\
Reasoner & 86.0 & 72.4\\
Balanced reasoner & 91.5 & 77.0\\
Calibrated reasoner & 92.8 & 78.7\\
Localizer (tile max) & 93.4 & 81.0\\
\midrule Balanced, routed in $[0.7, 0.9)$ & 93.1 & 79.2\\
Calibrated, routed in $[0.8, 0.99)$ & 93.9 & 79.5\\
Band SFT, routed (3 seeds) & 93.8$\pm$0.0 & 81.0$\pm$0.1\\
Band SFT + GRPO, routed (3 seeds) & 93.7$\pm$0.4 & 80.2$\pm$0.4\\
Band SFT + open reasoning data, routed (3 seeds) & 93.7$\pm$0.1 & 81.0$\pm$0.0\\
\bottomrule\end{tabular}
}
\end{table}

\begin{table}[h]
\centering\small
\setlength{\tabcolsep}{3pt}
\caption{Balanced (Bal.) and calibrated (Cal.) reasoners vs.\ localizer by localizer score (threshold 0.92), as fixes / breaks. Fixes: localizer errors the reasoner corrects; breaks: correct localizer decisions it reverses. Last rows: number of images where each reasoner labels the evidence misleading, and accuracy of reasoner vs.\ localizer on them.}
\label{tab:bands}
\begin{tabular}{lrccrcc}\toprule
& \multicolumn{3}{c}{In-domain} & \multicolumn{3}{c}{Held-out}\\
Localizer score & $n$ & Bal. & Cal. & $n$ & Bal. & Cal.\\\midrule
$[0, 0.05)$ & 227 & 0 / 5 & 0 / 0 & 109 & 5 / 7 & 1 / 1\\
$[0.05, 0.8)$ & 227 & 5 / 16 & 7 / 12 & 243 & 28 / 27 & 25 / 24\\
$[0.8, 0.98)$ & 79 & 21 / 10 & 23 / 14 & 112 & 26 / 29 & 18 / 27\\
$[0.98, 1]$ & 638 & 3 / 17 & 0 / 4 & 336 & 2 / 27 & 2 / 6\\
\midrule
Flagged, bal. & 237 & \multicolumn{2}{c}{65.0 vs 73.8} & 263 & \multicolumn{2}{c}{59.3 vs 67.3}\\
Flagged, cal. & 130 & \multicolumn{2}{c}{70.0 vs 73.1} & 159 & \multicolumn{2}{c}{71.7 vs 69.8}\\
\bottomrule\end{tabular}

\end{table}

\section{Band-focused reasoners and held-out scene-text editing}
\label{sec:oct28}
\smallskip
\noindent
{\bf Band-focused SFT and GRPO.} Both start from the calibrated reasoner. Band SFT continues its LoRA for two epochs (learning rate $5\times10^{-5}$) on the 5,814 out-of-fold instruction rows whose localizer score lies in $[0.2, 0.99)$, label-balanced and without synthetic donor conflicts. GRPO then trains 250 steps on 1,000 band rows (500 hard cases), eight samples per prompt, KL weight 0.04 to the SFT model, and rewards for the verdict (weight 2.0), region overlap (1.0), JSON format, wording, and calibration (0.5 each). Each of three seeds is trained separately, and each system is evaluated behind a localizer guard: inside its validation-chosen band the reasoner decides; outside it the localizer decides and the reasoner's answer is prefixed with that verdict, so it only explains it. When a GRPO model returns no valid JSON, the localizer verdict is kept and the failure counted (2 of 1,971 test images, one seed). Table~\ref{tab:reasonerfull} reports the routed systems: band SFT selects $[0.92, 0.99)$ and stays at the localizer's held-out accuracy (81.0$\pm$0.1\%, 3--5 fixes and 4--5 breaks per seed); GRPO selects wider bands and reaches 80.2$\pm$0.4\% held out, breaking more correct decisions than it fixes in every seed (16/24, 5/9, 17/25). No routed system differs from the localizer beyond its 95\% interval, and on the whole range $[0.2, 0.99)$ every variant is below it (75.4--78.4\% vs.\ 81.0\%).

\begin{figure*}[t]
\centering
\ifdefined\figcellw\else\newlength{\figcellw}\fi
\setlength{\figcellw}{\dimexpr(.77\linewidth-1.1em-5pt)/9\relax}
\setlength{\tabcolsep}{0.5pt}\renewcommand{\arraystretch}{0}
\begin{tabular}{@{}cccccccccc@{\hspace{4pt}}l@{}}
&\parbox[b]{\figcellw}{\centering\tiny Edited (input)}&\parbox[b]{\figcellw}{\centering\tiny Original}&\parbox[b]{\figcellw}{\centering\tiny Ground truth}&\parbox[b]{\figcellw}{\centering\tiny Ours: probability}&\parbox[b]{\figcellw}{\centering\tiny Text regions (CRAFT)}&\parbox[b]{\figcellw}{\centering\tiny Ours: word edit prob.}&\parbox[b]{\figcellw}{\centering\tiny Ours: mask + boxes}&\parbox[b]{\figcellw}{\centering\tiny TruFor}&\parbox[b]{\figcellw}{\centering\tiny CAT-Net v2}&\parbox[b]{.215\linewidth}{\tiny Reasoner report (first 260 characters)}\\[2pt]
\adjustbox{valign=c}{\rotatebox{90}{\parbox{\figcellw}{\centering\tiny TextSleuth, text changed: best mask}}}&\begin{tabular}[c]{@{}c@{}}\includegraphics[width=\figcellw]{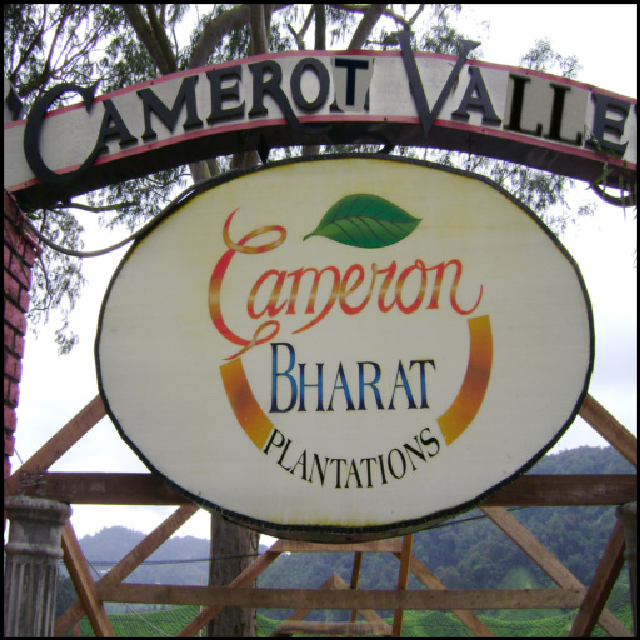}\\[1pt]\parbox[t][17.8pt][t]{\figcellw}{\centering\tiny }\end{tabular}&\begin{tabular}[c]{@{}c@{}}\includegraphics[width=\figcellw]{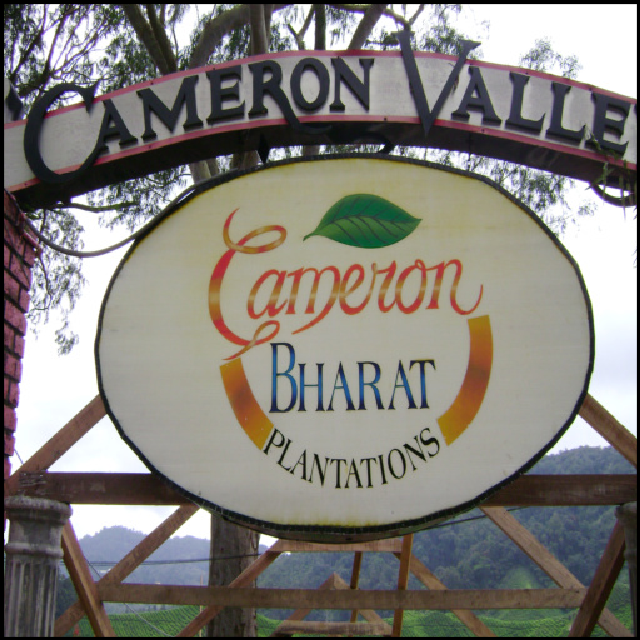}\\[1pt]\parbox[t][17.8pt][t]{\figcellw}{\centering\tiny }\end{tabular}&\begin{tabular}[c]{@{}c@{}}\includegraphics[width=\figcellw]{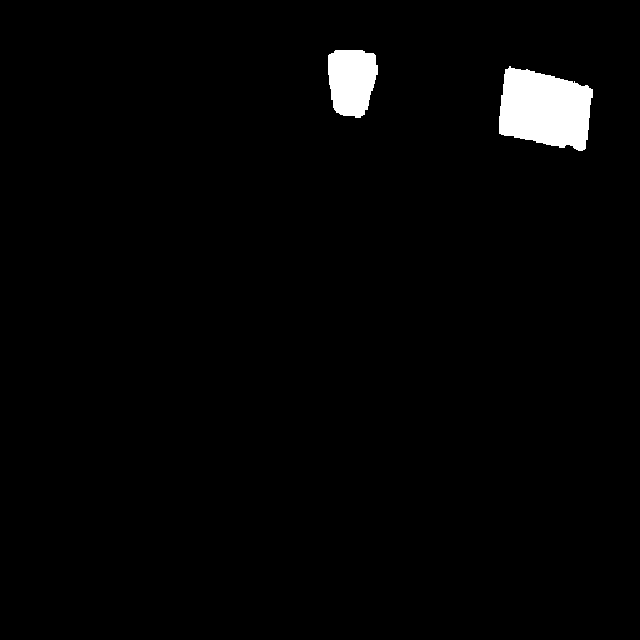}\\[1pt]\parbox[t][17.8pt][t]{\figcellw}{\centering\tiny }\end{tabular}&\begin{tabular}[c]{@{}c@{}}\includegraphics[width=\figcellw]{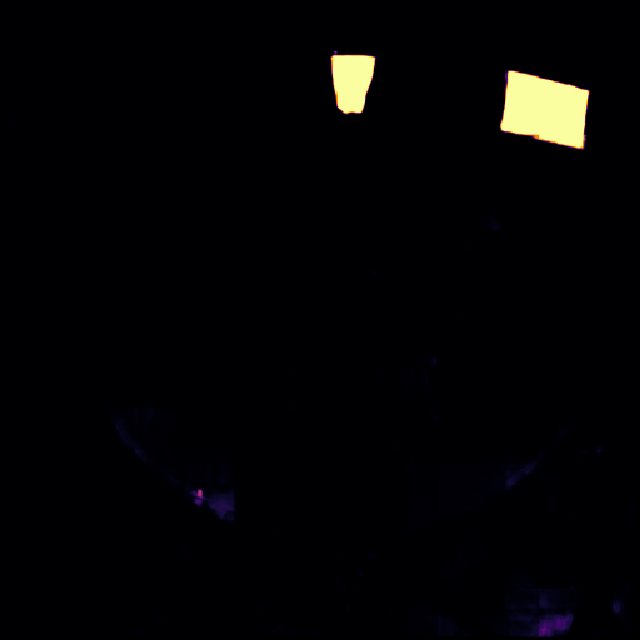}\\[1pt]\parbox[t][17.8pt][t]{\figcellw}{\centering\tiny score 1.00\\(manip.)}\end{tabular}&\begin{tabular}[c]{@{}c@{}}\includegraphics[width=\figcellw]{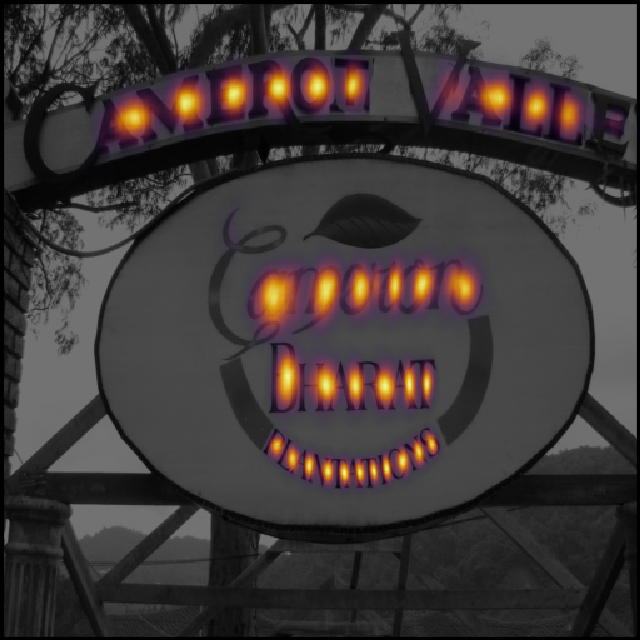}\\[1pt]\parbox[t][17.8pt][t]{\figcellw}{\centering\tiny 5 words}\end{tabular}&\begin{tabular}[c]{@{}c@{}}\includegraphics[width=\figcellw]{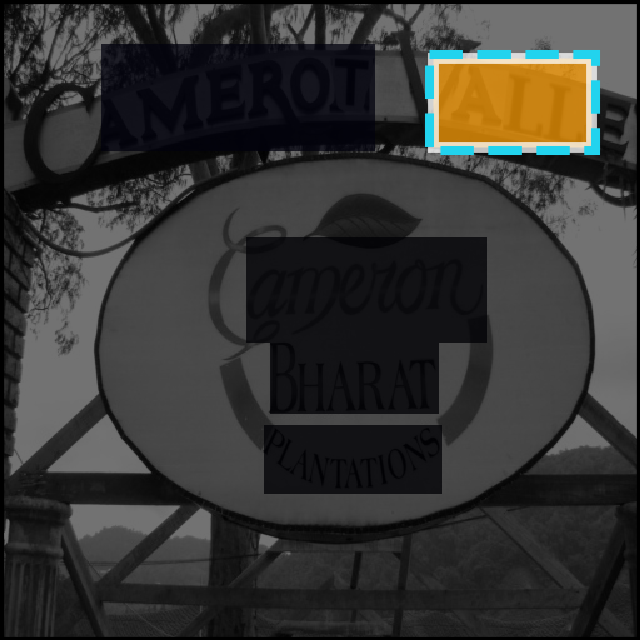}\\[1pt]\parbox[t][17.8pt][t]{\figcellw}{\centering\tiny text score 0.99\\(edited) 1/1\\flagged edited}\end{tabular}&\begin{tabular}[c]{@{}c@{}}\includegraphics[width=\figcellw]{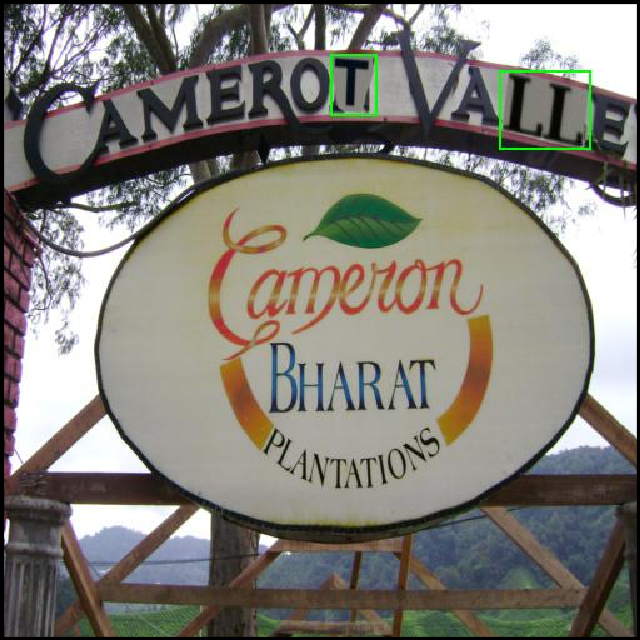}\\[1pt]\parbox[t][17.8pt][t]{\figcellw}{\centering\tiny IoU 0.78}\end{tabular}&\begin{tabular}[c]{@{}c@{}}\includegraphics[width=\figcellw]{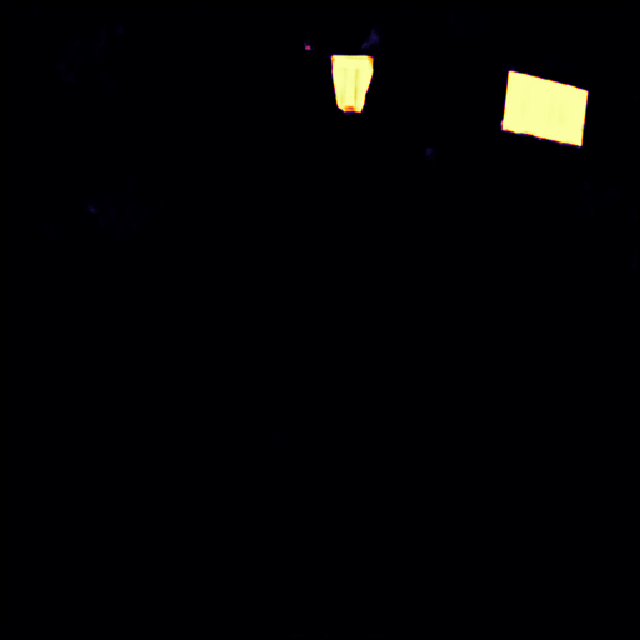}\\[1pt]\parbox[t][17.8pt][t]{\figcellw}{\centering\tiny score 1.00}\end{tabular}&\begin{tabular}[c]{@{}c@{}}\includegraphics[width=\figcellw]{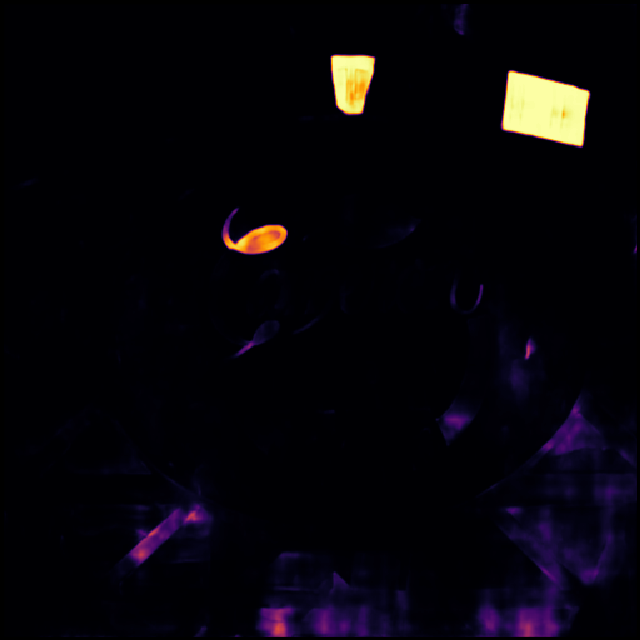}\\[1pt]\parbox[t][17.8pt][t]{\figcellw}{\centering\tiny score 1.00}\end{tabular}&\parbox[c]{.215\linewidth}{\raggedright\tiny Label: manipulated ('CAMERON' $\rightarrow$ 'CAMEROT'; 'VALLE' $\rightarrow$ 'VALLY')\\\relax System verdict: manipulated [localizer\_guard]\\\relax Report: The upper center region shows signs of text tamper: the modified area affects rendered text. The localizer response there is strong (mask\_score=1.00), supported by bit plane lsb, noise mismatch, noise wavelet cues.}\\
\noalign{\vspace{2pt}}
\adjustbox{valign=c}{\rotatebox{90}{\parbox{\figcellw}{\centering\tiny TextSleuth, text added: best mask}}}&\begin{tabular}[c]{@{}c@{}}\includegraphics[width=\figcellw]{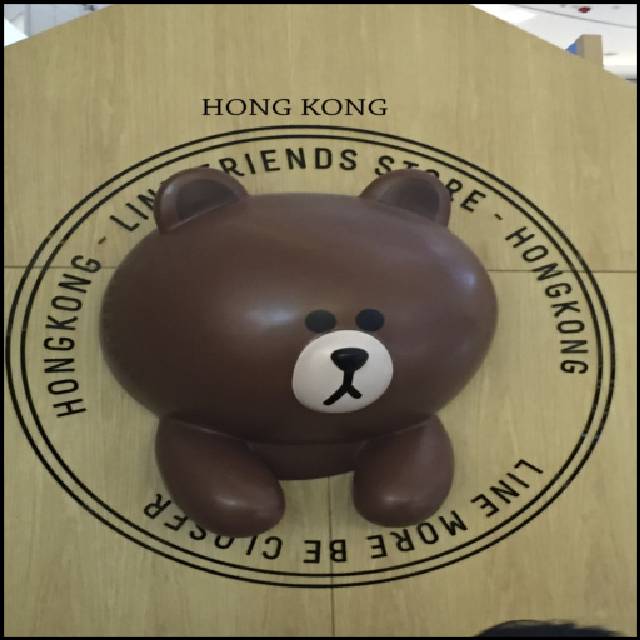}\\[1pt]\parbox[t][17.8pt][t]{\figcellw}{\centering\tiny }\end{tabular}&\begin{tabular}[c]{@{}c@{}}\includegraphics[width=\figcellw]{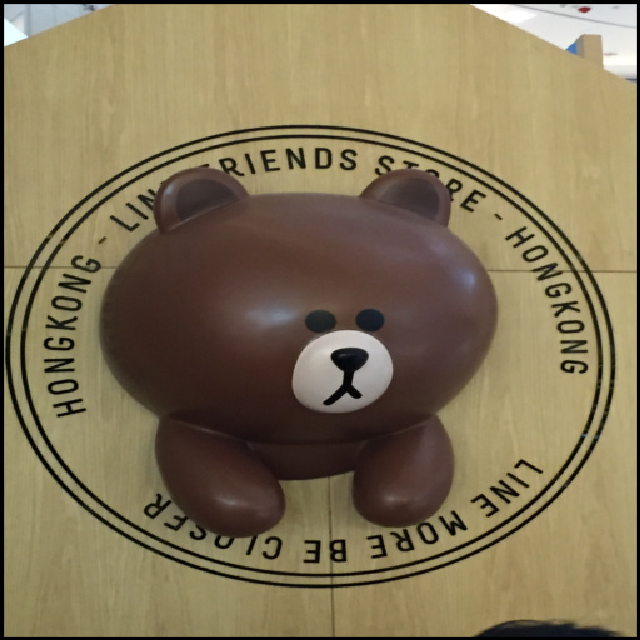}\\[1pt]\parbox[t][17.8pt][t]{\figcellw}{\centering\tiny }\end{tabular}&\begin{tabular}[c]{@{}c@{}}\includegraphics[width=\figcellw]{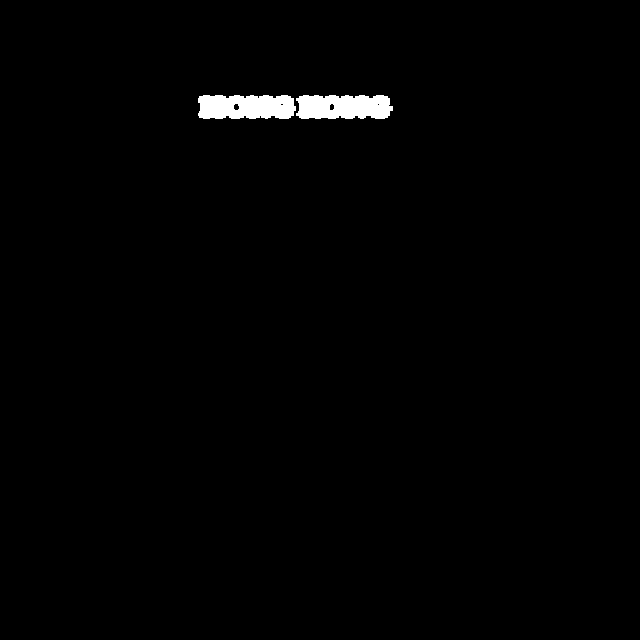}\\[1pt]\parbox[t][17.8pt][t]{\figcellw}{\centering\tiny }\end{tabular}&\begin{tabular}[c]{@{}c@{}}\includegraphics[width=\figcellw]{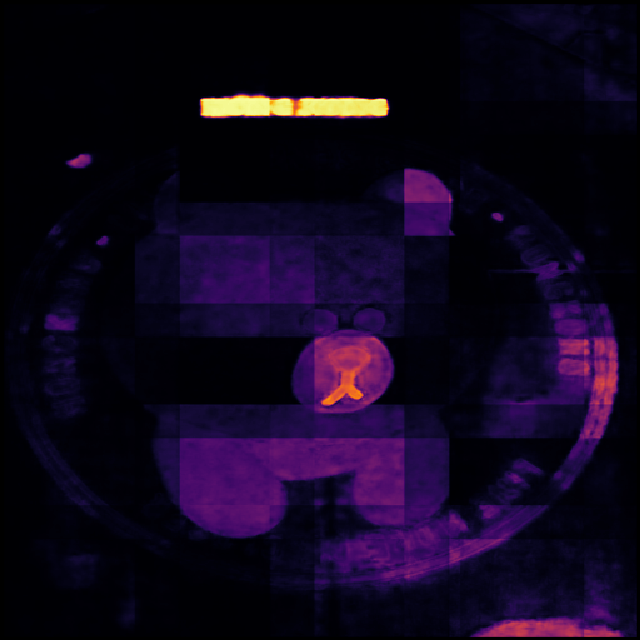}\\[1pt]\parbox[t][17.8pt][t]{\figcellw}{\centering\tiny score 1.00\\(manip.)}\end{tabular}&\begin{tabular}[c]{@{}c@{}}\includegraphics[width=\figcellw]{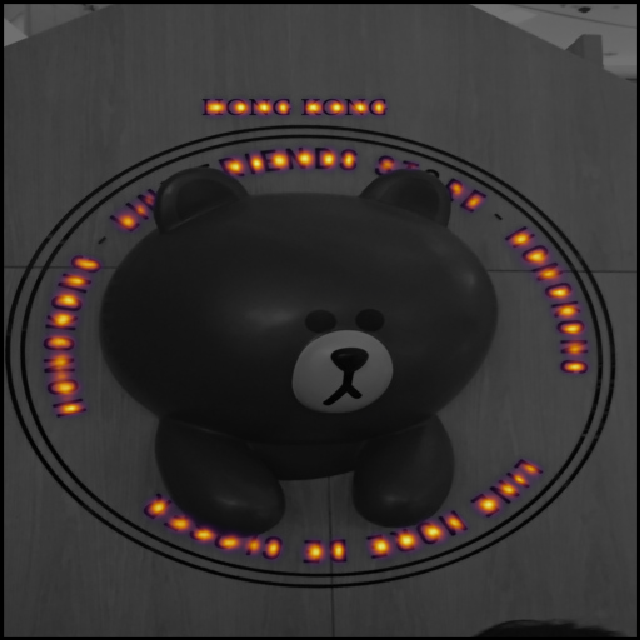}\\[1pt]\parbox[t][17.8pt][t]{\figcellw}{\centering\tiny 14 words}\end{tabular}&\begin{tabular}[c]{@{}c@{}}\includegraphics[width=\figcellw]{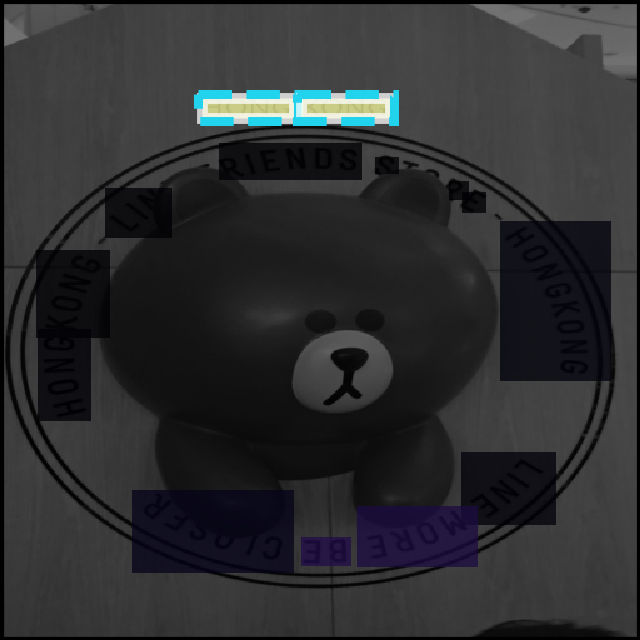}\\[1pt]\parbox[t][17.8pt][t]{\figcellw}{\centering\tiny text score 0.89\\(edited) 2/2\\flagged edited}\end{tabular}&\begin{tabular}[c]{@{}c@{}}\includegraphics[width=\figcellw]{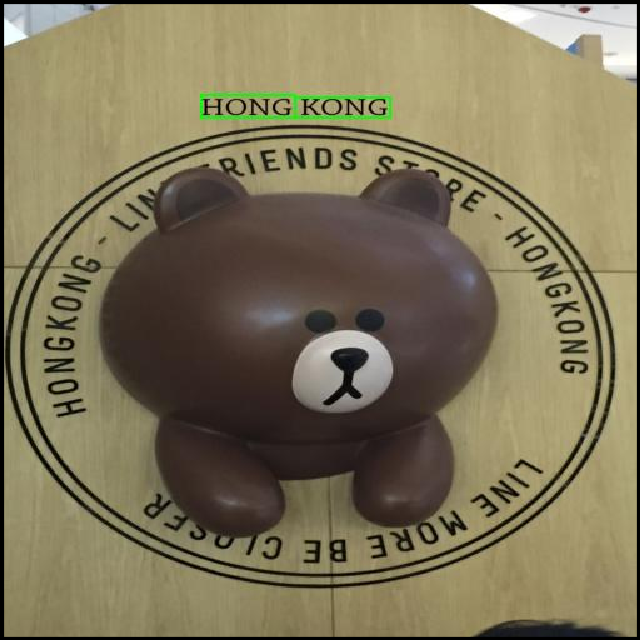}\\[1pt]\parbox[t][17.8pt][t]{\figcellw}{\centering\tiny IoU 0.74}\end{tabular}&\begin{tabular}[c]{@{}c@{}}\includegraphics[width=\figcellw]{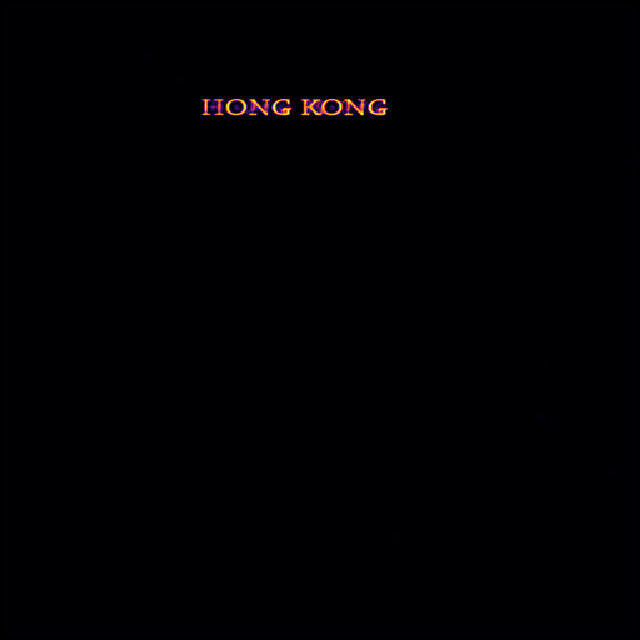}\\[1pt]\parbox[t][17.8pt][t]{\figcellw}{\centering\tiny score 0.99}\end{tabular}&\begin{tabular}[c]{@{}c@{}}\includegraphics[width=\figcellw]{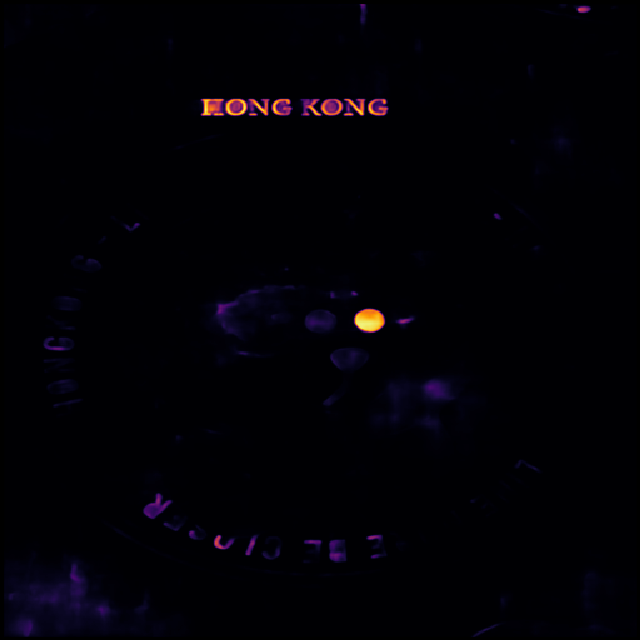}\\[1pt]\parbox[t][17.8pt][t]{\figcellw}{\centering\tiny score 0.97}\end{tabular}&\parbox[c]{.215\linewidth}{\raggedright\tiny Label: manipulated ('-' $\rightarrow$ 'HONG KONG')\\\relax System verdict: manipulated [localizer\_guard]\\\relax Report: The upper center region shows signs of text edit: the modified area affects rendered text. The localizer response there is strong (mask\_score=0.99), supported by compression inconsistency, ela, noise wavelet cues.}\\
\noalign{\vspace{2pt}}
\adjustbox{valign=c}{\rotatebox{90}{\parbox{\figcellw}{\centering\tiny TextSleuth, text removed: best mask}}}&\begin{tabular}[c]{@{}c@{}}\includegraphics[width=\figcellw]{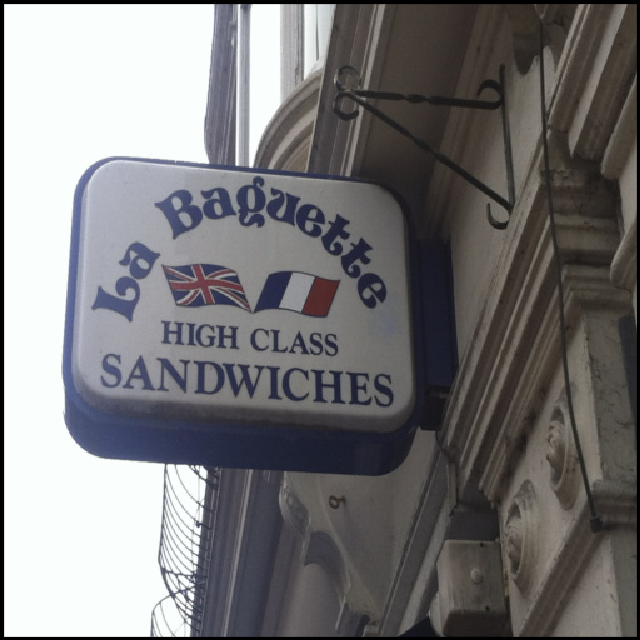}\\[1pt]\parbox[t][17.8pt][t]{\figcellw}{\centering\tiny }\end{tabular}&\begin{tabular}[c]{@{}c@{}}\includegraphics[width=\figcellw]{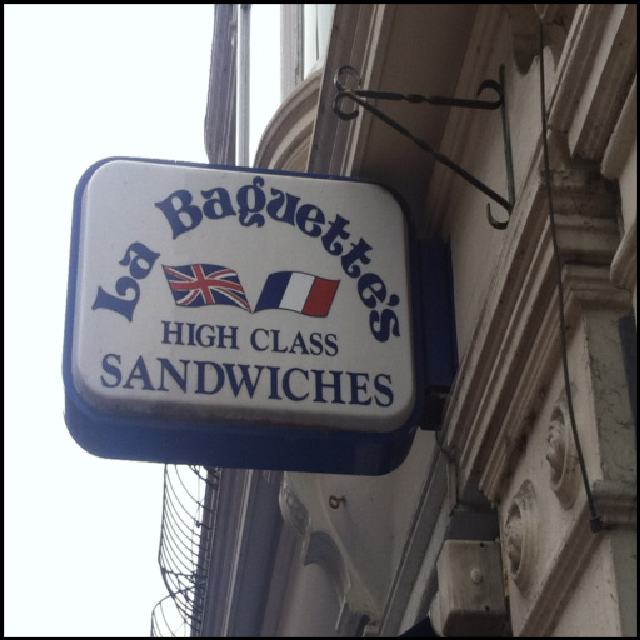}\\[1pt]\parbox[t][17.8pt][t]{\figcellw}{\centering\tiny }\end{tabular}&\begin{tabular}[c]{@{}c@{}}\includegraphics[width=\figcellw]{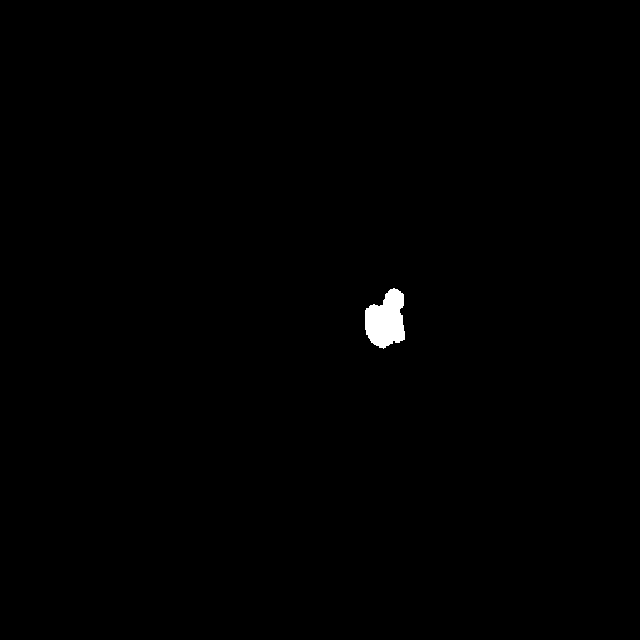}\\[1pt]\parbox[t][17.8pt][t]{\figcellw}{\centering\tiny }\end{tabular}&\begin{tabular}[c]{@{}c@{}}\includegraphics[width=\figcellw]{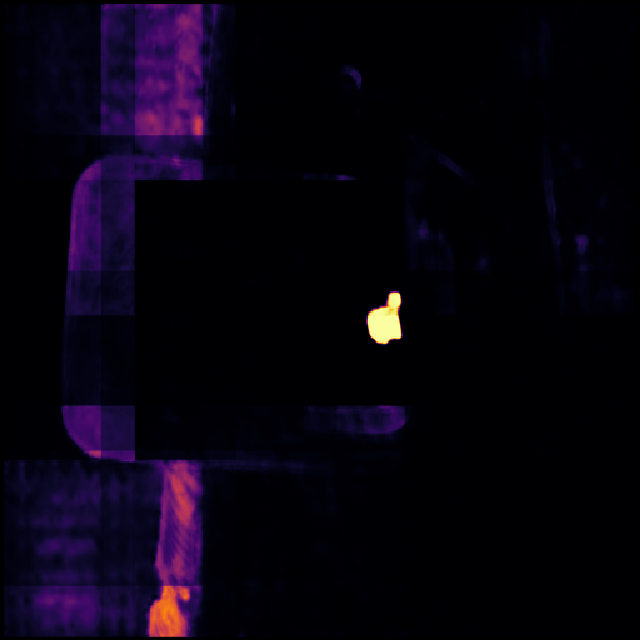}\\[1pt]\parbox[t][17.8pt][t]{\figcellw}{\centering\tiny score 1.00\\(manip.)}\end{tabular}&\begin{tabular}[c]{@{}c@{}}\includegraphics[width=\figcellw]{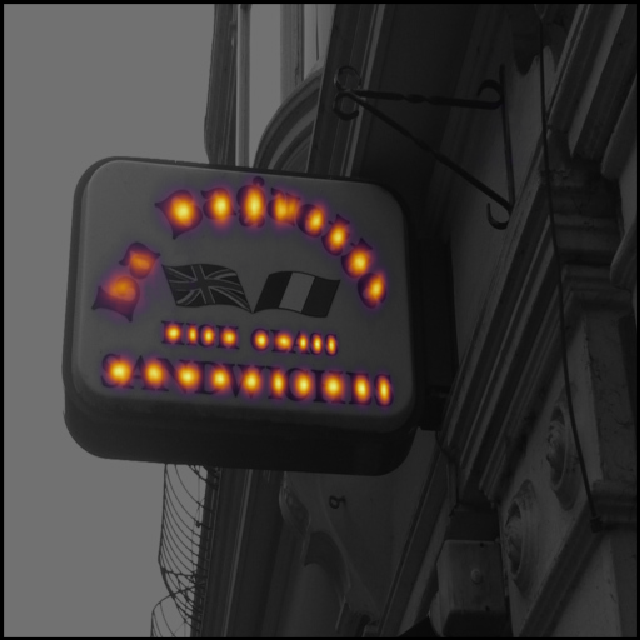}\\[1pt]\parbox[t][17.8pt][t]{\figcellw}{\centering\tiny 5 words}\end{tabular}&\begin{tabular}[c]{@{}c@{}}\includegraphics[width=\figcellw]{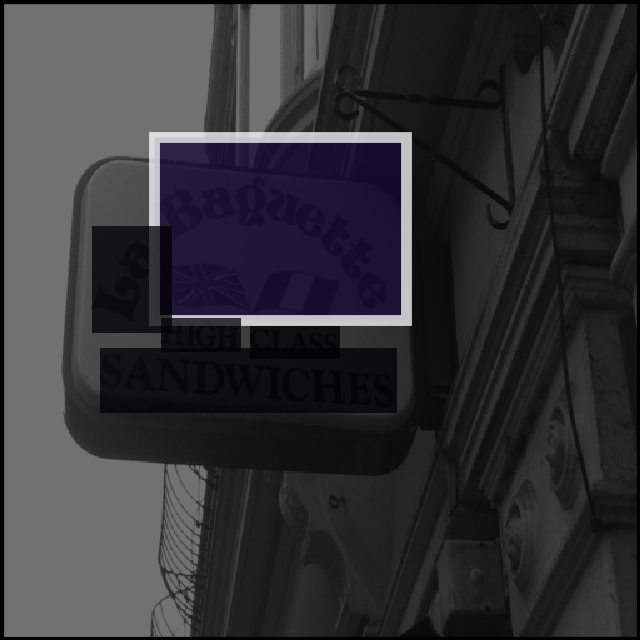}\\[1pt]\parbox[t][17.8pt][t]{\figcellw}{\centering\tiny text score 0.83\\(edited) 0/1\\flagged edited}\end{tabular}&\begin{tabular}[c]{@{}c@{}}\includegraphics[width=\figcellw]{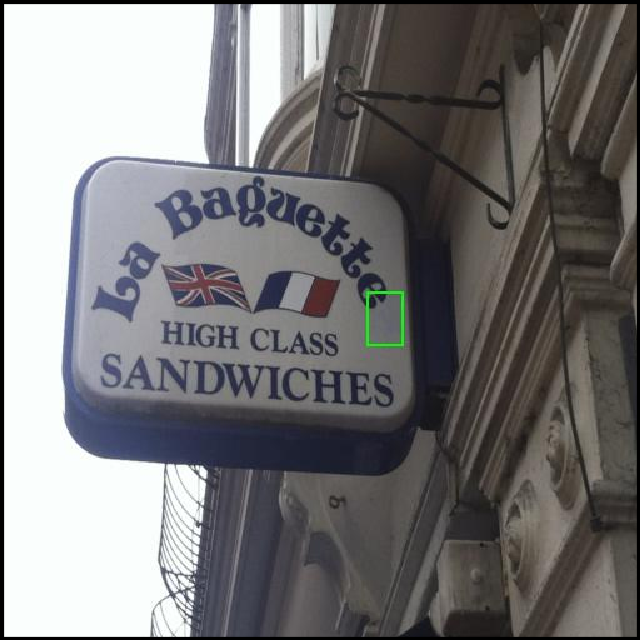}\\[1pt]\parbox[t][17.8pt][t]{\figcellw}{\centering\tiny IoU 0.64}\end{tabular}&\begin{tabular}[c]{@{}c@{}}\includegraphics[width=\figcellw]{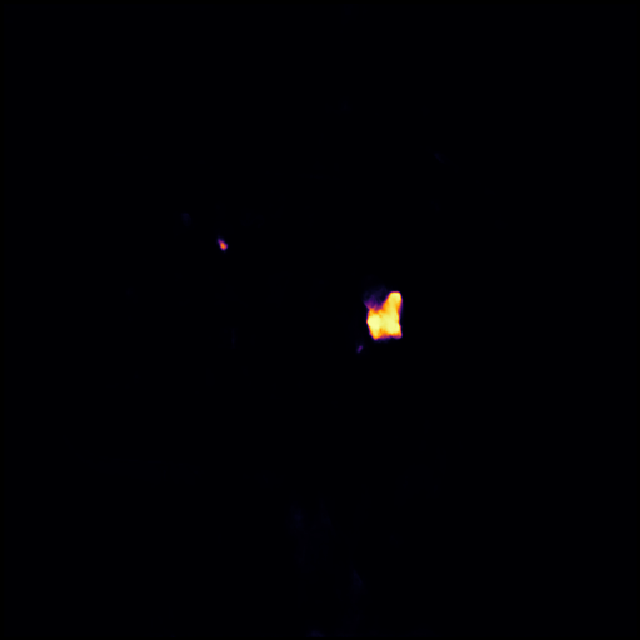}\\[1pt]\parbox[t][17.8pt][t]{\figcellw}{\centering\tiny score 0.06}\end{tabular}&\begin{tabular}[c]{@{}c@{}}\includegraphics[width=\figcellw]{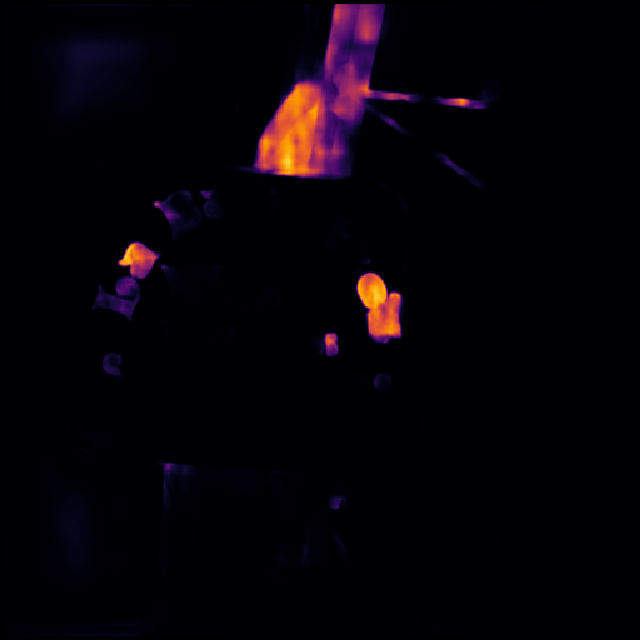}\\[1pt]\parbox[t][17.8pt][t]{\figcellw}{\centering\tiny score 0.90}\end{tabular}&\parbox[c]{.215\linewidth}{\raggedright\tiny Label: manipulated ('Baguette's' $\rightarrow$ 'Baguette')\\\relax System verdict: manipulated [localizer\_guard]\\\relax Report: The central region shows signs of text edit: the modified area affects rendered text. The localizer barely responds there (overall mask\_score=1.00), supported by contrast enhancement, copy move, bit plane lsb cues.}\\
\noalign{\vspace{2pt}}
\adjustbox{valign=c}{\rotatebox{90}{\parbox{\figcellw}{\centering\tiny TextSleuth, text font: best mask}}}&\begin{tabular}[c]{@{}c@{}}\includegraphics[width=\figcellw]{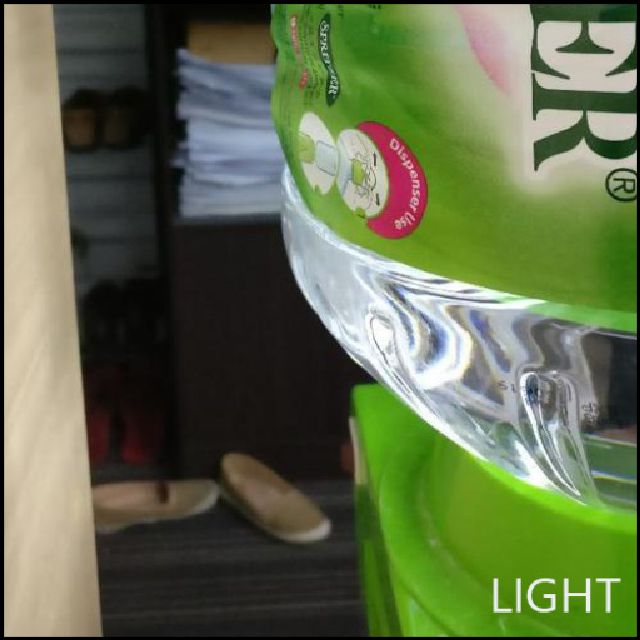}\\[1pt]\parbox[t][17.8pt][t]{\figcellw}{\centering\tiny }\end{tabular}&\begin{tabular}[c]{@{}c@{}}\includegraphics[width=\figcellw]{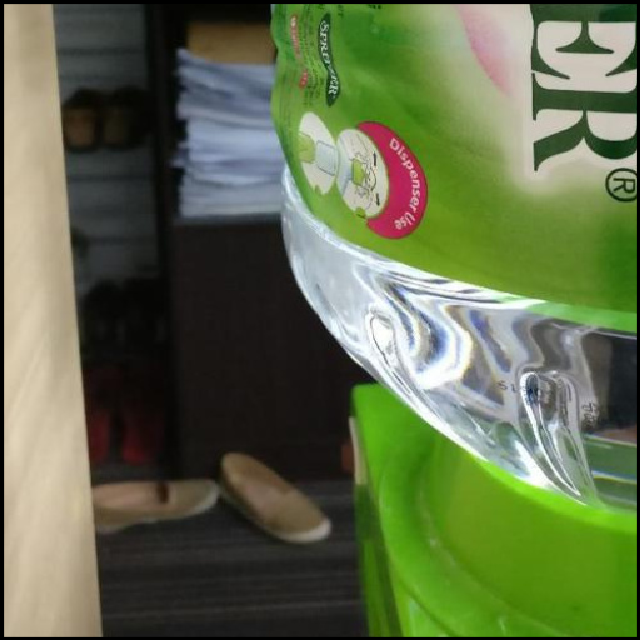}\\[1pt]\parbox[t][17.8pt][t]{\figcellw}{\centering\tiny }\end{tabular}&\begin{tabular}[c]{@{}c@{}}\includegraphics[width=\figcellw]{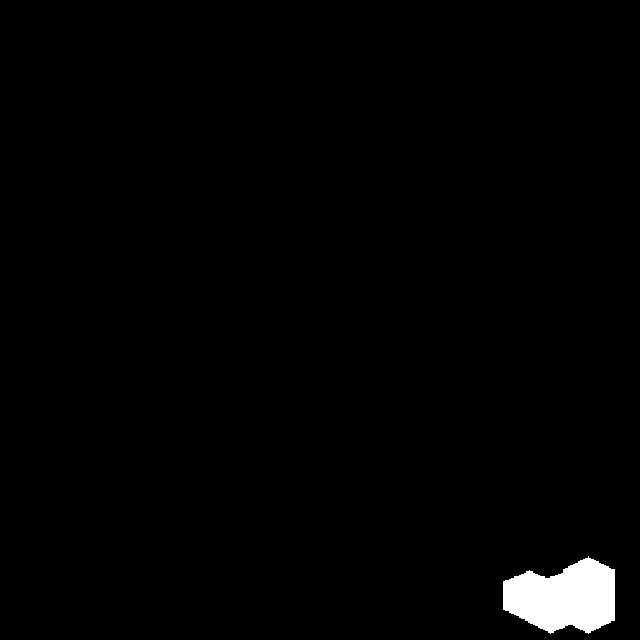}\\[1pt]\parbox[t][17.8pt][t]{\figcellw}{\centering\tiny }\end{tabular}&\begin{tabular}[c]{@{}c@{}}\includegraphics[width=\figcellw]{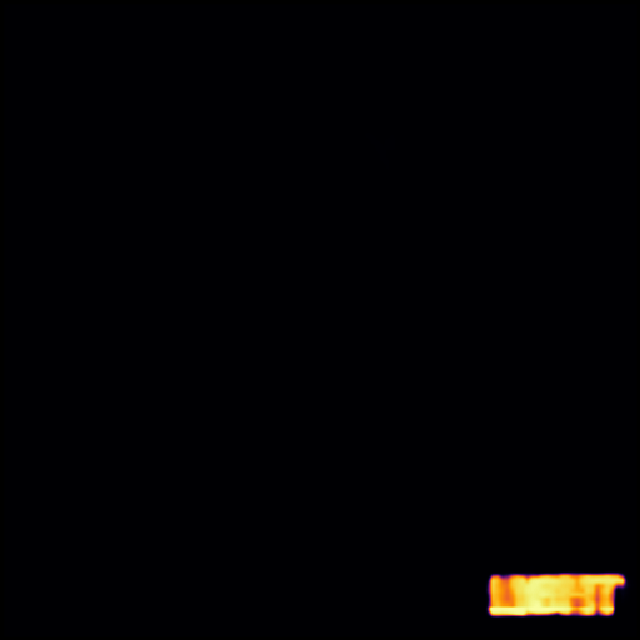}\\[1pt]\parbox[t][17.8pt][t]{\figcellw}{\centering\tiny score 0.98\\(manip.)}\end{tabular}&\begin{tabular}[c]{@{}c@{}}\includegraphics[width=\figcellw]{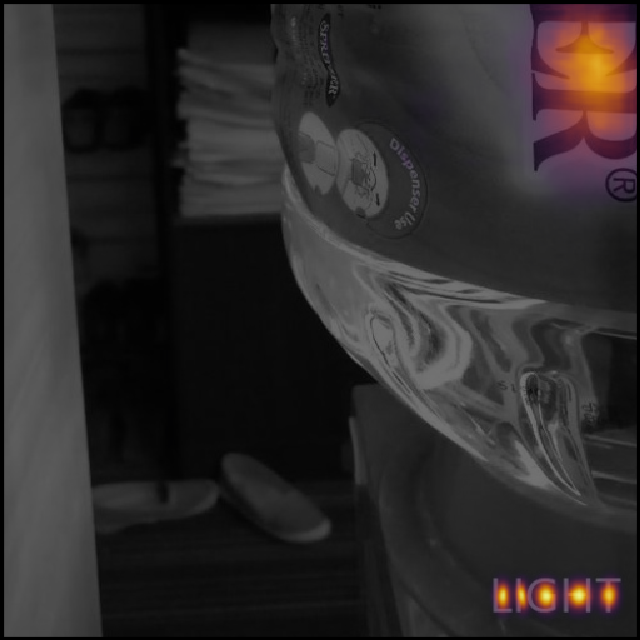}\\[1pt]\parbox[t][17.8pt][t]{\figcellw}{\centering\tiny 2 words}\end{tabular}&\begin{tabular}[c]{@{}c@{}}\includegraphics[width=\figcellw]{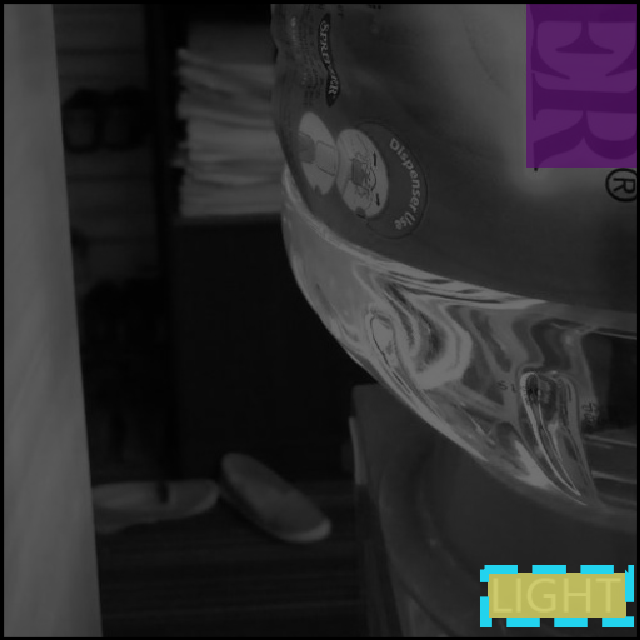}\\[1pt]\parbox[t][17.8pt][t]{\figcellw}{\centering\tiny text score 0.32\\(auth.) 0/0\\flagged edited}\end{tabular}&\begin{tabular}[c]{@{}c@{}}\includegraphics[width=\figcellw]{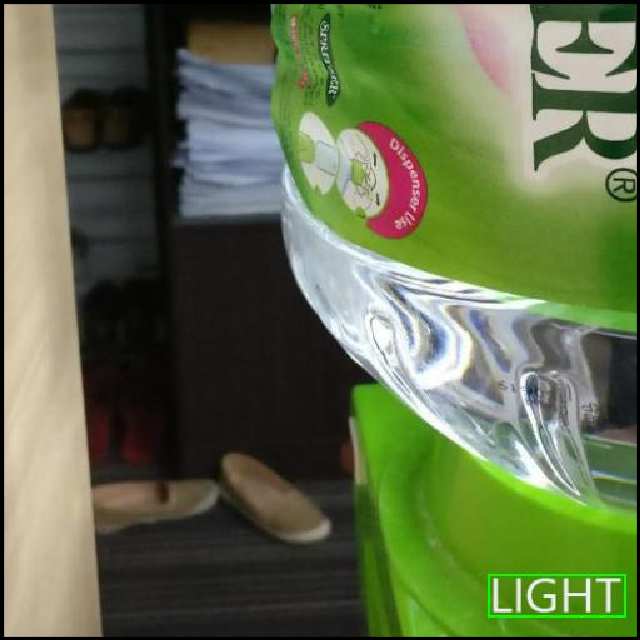}\\[1pt]\parbox[t][17.8pt][t]{\figcellw}{\centering\tiny IoU 0.57}\end{tabular}&\begin{tabular}[c]{@{}c@{}}\includegraphics[width=\figcellw]{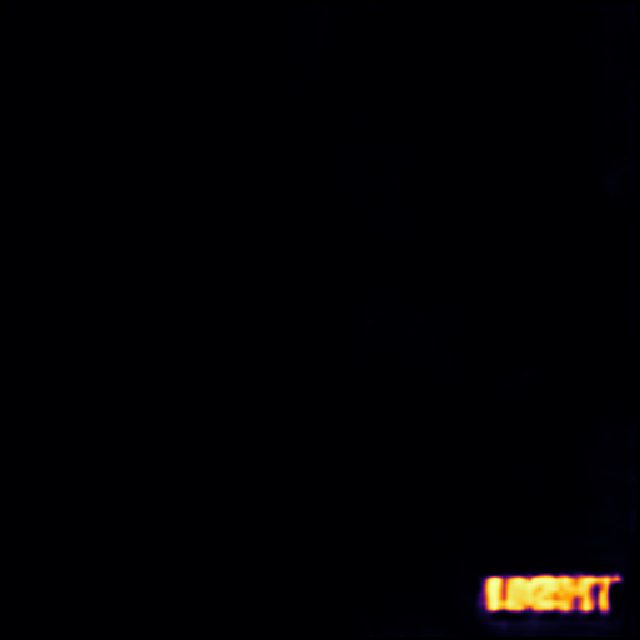}\\[1pt]\parbox[t][17.8pt][t]{\figcellw}{\centering\tiny score 0.95}\end{tabular}&\begin{tabular}[c]{@{}c@{}}\includegraphics[width=\figcellw]{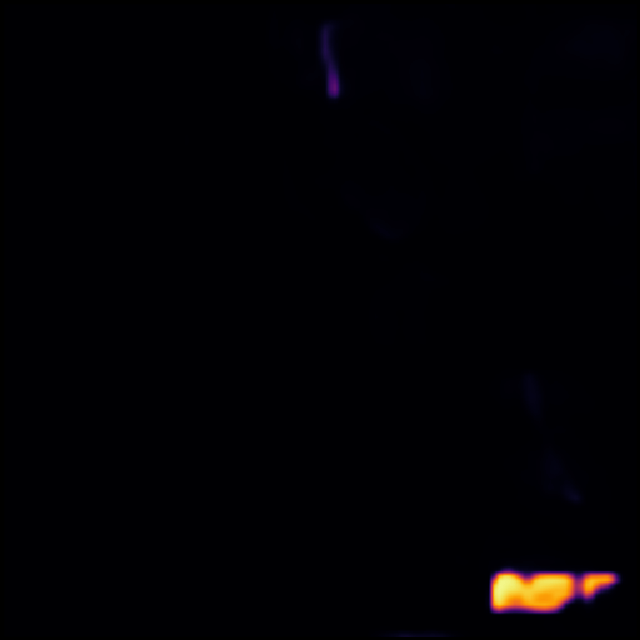}\\[1pt]\parbox[t][17.8pt][t]{\figcellw}{\centering\tiny score 0.97}\end{tabular}&\parbox[c]{.215\linewidth}{\raggedright\tiny Label: manipulated ('-' $\rightarrow$ 'LIGHT')\\\relax System verdict: manipulated [reasoner]\\\relax Report: The lower right region shows signs of text edit: the modified area affects rendered text. The localizer response there is strong (mask\_score=1.00), supported by compression inconsistency, ela, noise mismatch cues.}\\
\noalign{\vspace{2pt}}
\adjustbox{valign=c}{\rotatebox{90}{\parbox{\figcellw}{\centering\tiny TextSleuth: median-IoU detection}}}&\begin{tabular}[c]{@{}c@{}}\includegraphics[width=\figcellw]{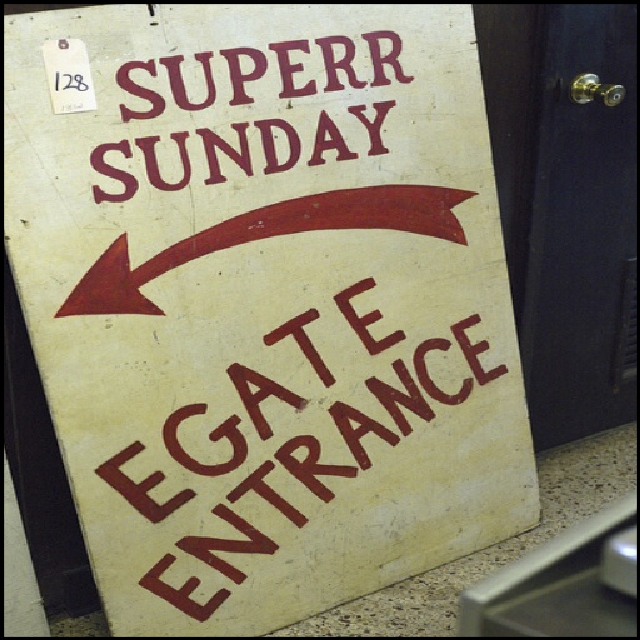}\\[1pt]\parbox[t][17.8pt][t]{\figcellw}{\centering\tiny }\end{tabular}&\begin{tabular}[c]{@{}c@{}}\includegraphics[width=\figcellw]{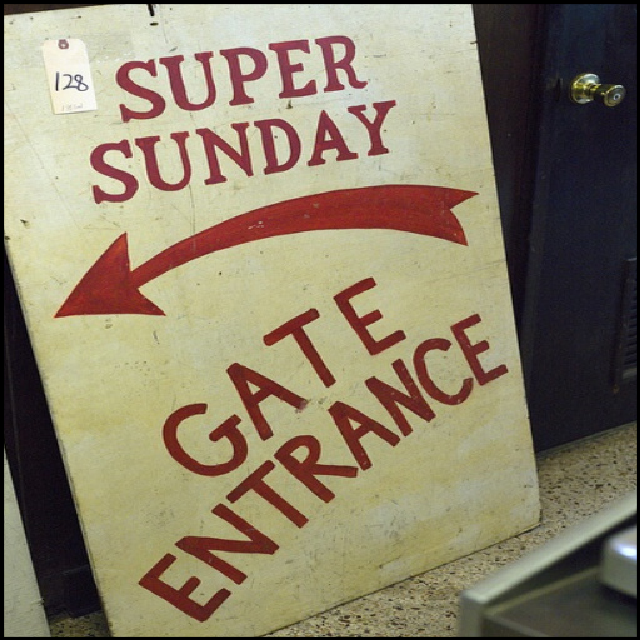}\\[1pt]\parbox[t][17.8pt][t]{\figcellw}{\centering\tiny }\end{tabular}&\begin{tabular}[c]{@{}c@{}}\includegraphics[width=\figcellw]{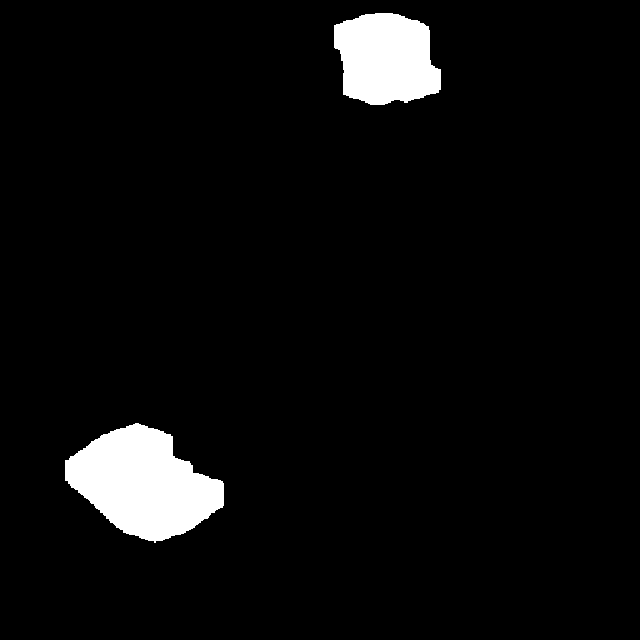}\\[1pt]\parbox[t][17.8pt][t]{\figcellw}{\centering\tiny }\end{tabular}&\begin{tabular}[c]{@{}c@{}}\includegraphics[width=\figcellw]{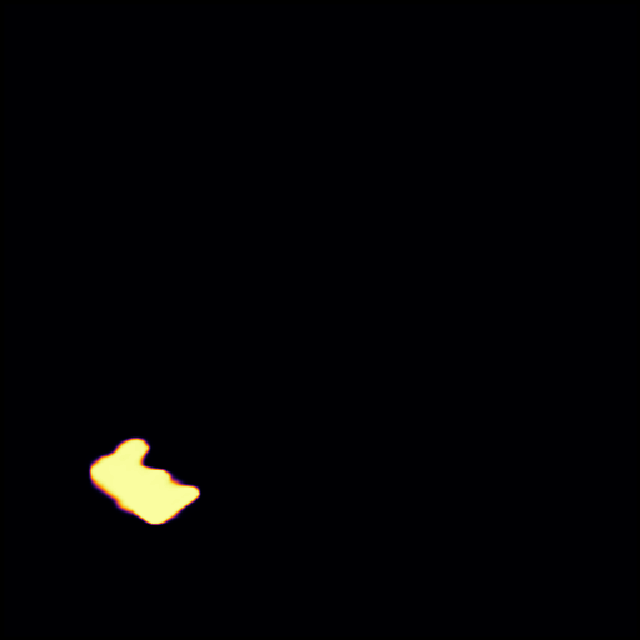}\\[1pt]\parbox[t][17.8pt][t]{\figcellw}{\centering\tiny score 1.00\\(manip.)}\end{tabular}&\begin{tabular}[c]{@{}c@{}}\includegraphics[width=\figcellw]{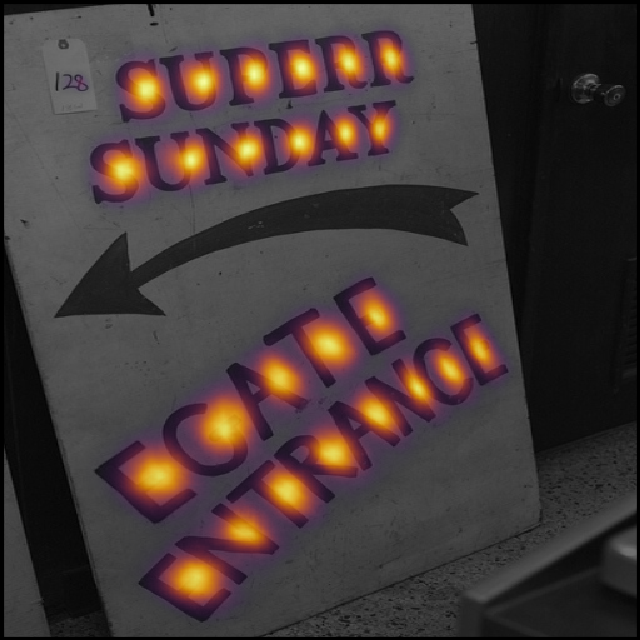}\\[1pt]\parbox[t][17.8pt][t]{\figcellw}{\centering\tiny 4 words}\end{tabular}&\begin{tabular}[c]{@{}c@{}}\includegraphics[width=\figcellw]{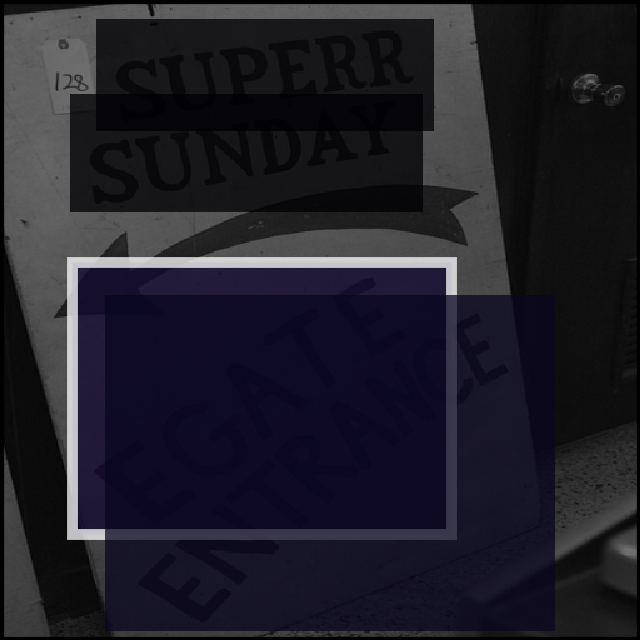}\\[1pt]\parbox[t][17.8pt][t]{\figcellw}{\centering\tiny text score 0.53\\(edited) 0/1\\flagged edited}\end{tabular}&\begin{tabular}[c]{@{}c@{}}\includegraphics[width=\figcellw]{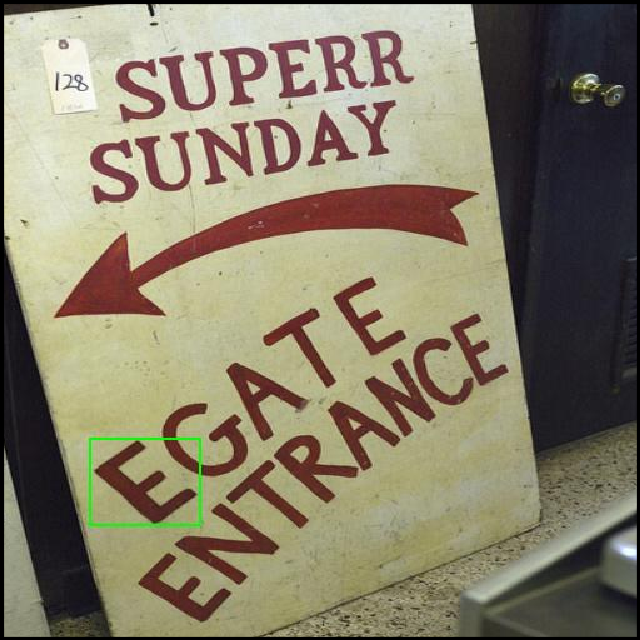}\\[1pt]\parbox[t][17.8pt][t]{\figcellw}{\centering\tiny IoU 0.24}\end{tabular}&\begin{tabular}[c]{@{}c@{}}\includegraphics[width=\figcellw]{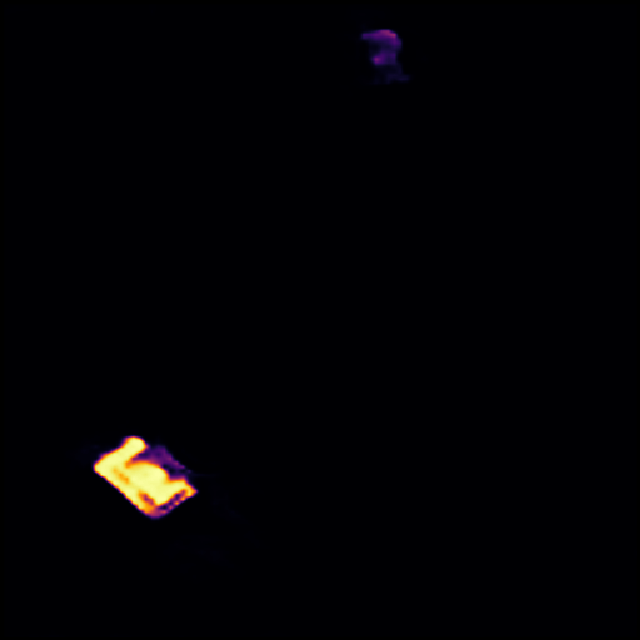}\\[1pt]\parbox[t][17.8pt][t]{\figcellw}{\centering\tiny score 1.00}\end{tabular}&\begin{tabular}[c]{@{}c@{}}\includegraphics[width=\figcellw]{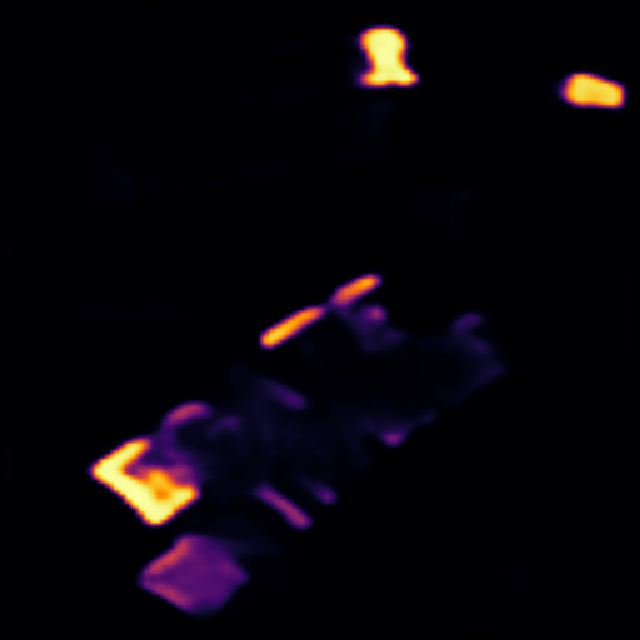}\\[1pt]\parbox[t][17.8pt][t]{\figcellw}{\centering\tiny score 1.00}\end{tabular}&\parbox[c]{.215\linewidth}{\raggedright\tiny Label: manipulated ('SUPER' $\rightarrow$ 'SUPERR'; 'GATE' $\rightarrow$ 'EGATE')\\\relax System verdict: manipulated [localizer\_guard]\\\relax Report: The lower left region shows signs of text edit: the modified area affects rendered text. The localizer response there is strong (mask\_score=1.00), supported by compression inconsistency, ela, superpixel outlier anomaly cues.}\\
\noalign{\vspace{2pt}}
\end{tabular}

\caption{TextSleuth: the best-IoU detected edit of each kind and the median-IoU detection. Columns: edited input, original, ground truth, our localizer's probability map (image score and verdict at 0.92), the CRAFT text-region map (word count), the word-module probability per CRAFT word (color, inferno scale; white border: words flagged by the relative rule of Eq.~11 of \mainpaper, applied only when the image head calls the image edited; dashed cyan: ground-truth edited words; label: the scene-text image score $s_{\rm txt}$ with its verdict, and how many flagged words are truly edited), our mask with boxes (IoU), TruFor and CAT-Net v2 maps (scores), and the start of the system's report. The font-change row falls inside the reasoner's band, where the reasoner decides; it agrees with the localizer. In the text-removed row the report says the localizer ``barely responds'' while quoting a mask score of 1.00, a wording error of the reasoner.}
\label{fig:textsleuth}
\end{figure*}

\begin{figure*}[t]
\centering
\ifdefined\figcellw\else\newlength{\figcellw}\fi
\setlength{\figcellw}{\dimexpr(.77\linewidth-1.1em-5pt)/9\relax}
\setlength{\tabcolsep}{0.5pt}\renewcommand{\arraystretch}{0}
\begin{tabular}{@{}cccccccccc@{\hspace{4pt}}l@{}}
&\parbox[b]{\figcellw}{\centering\tiny Edited (input)}&\parbox[b]{\figcellw}{\centering\tiny Original}&\parbox[b]{\figcellw}{\centering\tiny Ground truth}&\parbox[b]{\figcellw}{\centering\tiny Ours: probability}&\parbox[b]{\figcellw}{\centering\tiny Text regions (CRAFT)}&\parbox[b]{\figcellw}{\centering\tiny Ours: word edit prob.}&\parbox[b]{\figcellw}{\centering\tiny Ours: mask + boxes}&\parbox[b]{\figcellw}{\centering\tiny TruFor}&\parbox[b]{\figcellw}{\centering\tiny CAT-Net v2}&\parbox[b]{.215\linewidth}{\tiny Reasoner report (first 260 characters)}\\[2pt]
\adjustbox{valign=c}{\rotatebox{90}{\parbox{\figcellw}{\centering\tiny TextSleuth: missed edit (lowest score)}}}&\begin{tabular}[c]{@{}c@{}}\includegraphics[width=\figcellw]{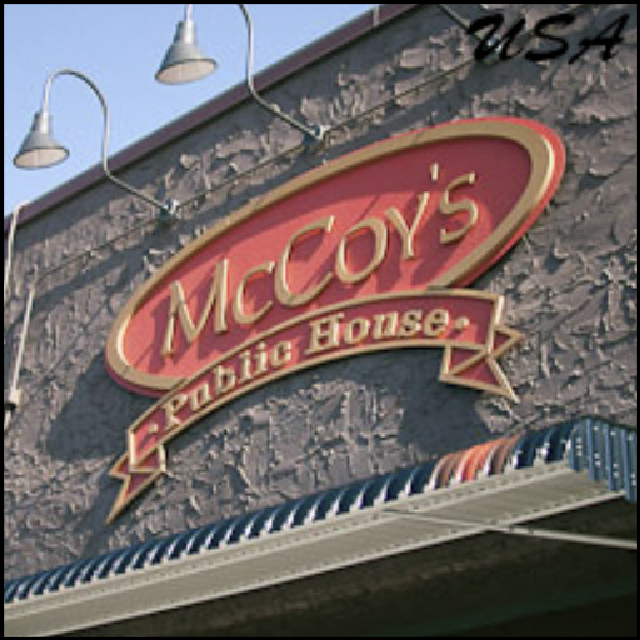}\\[1pt]\parbox[t][17.8pt][t]{\figcellw}{\centering\tiny }\end{tabular}&\begin{tabular}[c]{@{}c@{}}\includegraphics[width=\figcellw]{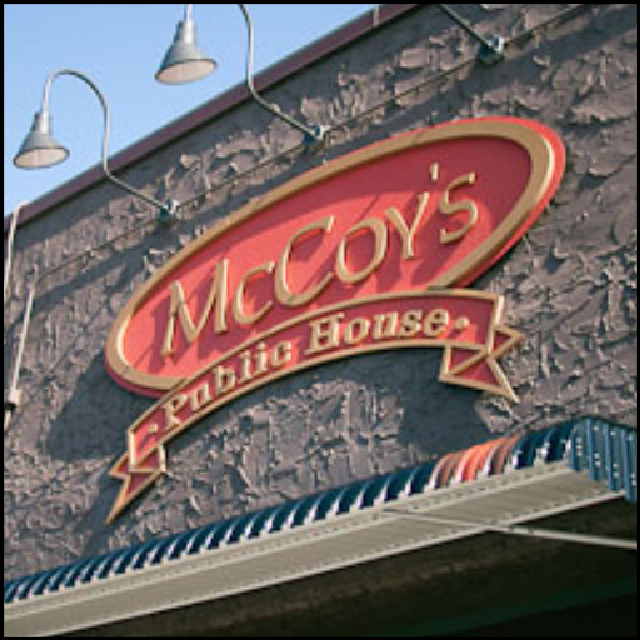}\\[1pt]\parbox[t][17.8pt][t]{\figcellw}{\centering\tiny }\end{tabular}&\begin{tabular}[c]{@{}c@{}}\includegraphics[width=\figcellw]{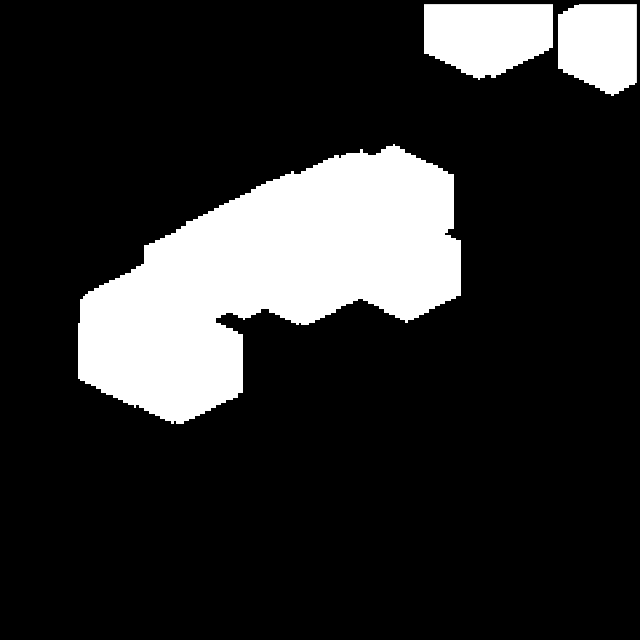}\\[1pt]\parbox[t][17.8pt][t]{\figcellw}{\centering\tiny }\end{tabular}&\begin{tabular}[c]{@{}c@{}}\includegraphics[width=\figcellw]{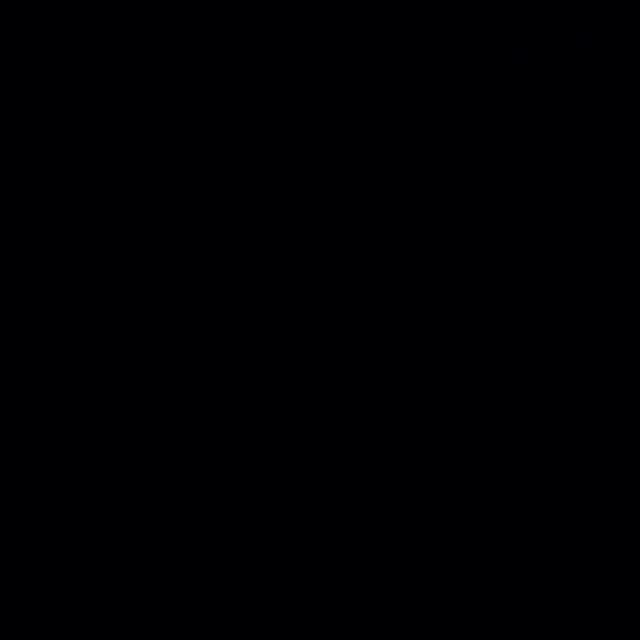}\\[1pt]\parbox[t][17.8pt][t]{\figcellw}{\centering\tiny score 0.00\\(auth.)}\end{tabular}&\begin{tabular}[c]{@{}c@{}}\includegraphics[width=\figcellw]{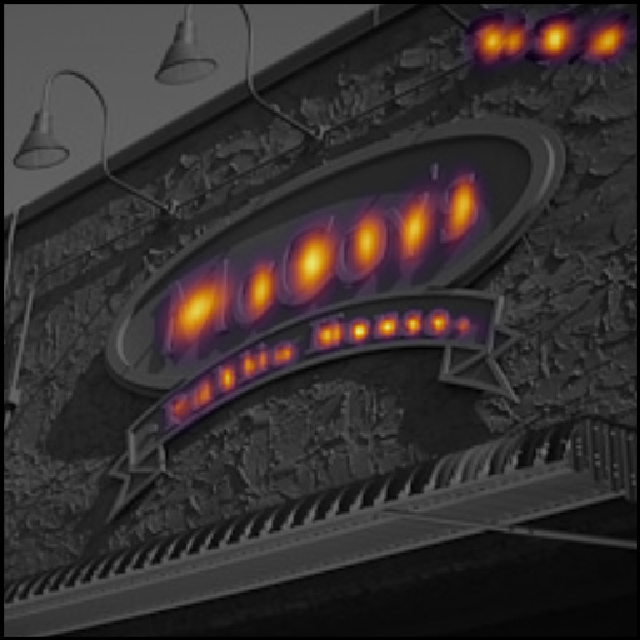}\\[1pt]\parbox[t][17.8pt][t]{\figcellw}{\centering\tiny 4 words}\end{tabular}&\begin{tabular}[c]{@{}c@{}}\includegraphics[width=\figcellw]{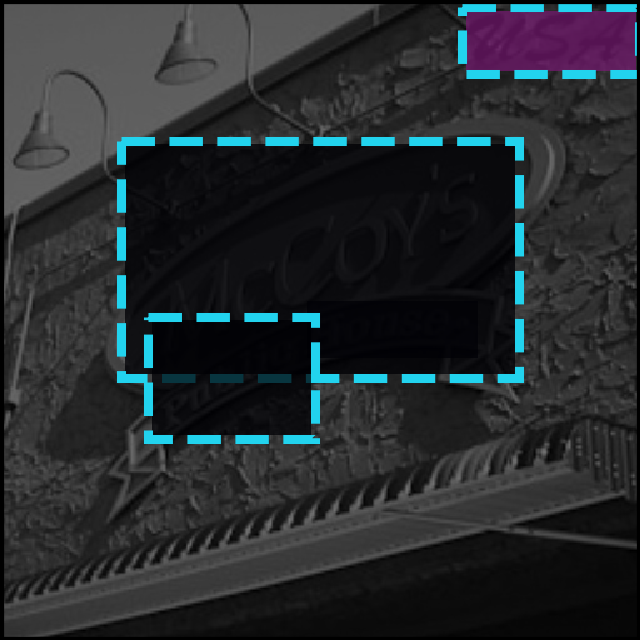}\\[1pt]\parbox[t][17.8pt][t]{\figcellw}{\centering\tiny text score 0.05\\(auth.) 0/0\\flagged edited}\end{tabular}&\begin{tabular}[c]{@{}c@{}}\includegraphics[width=\figcellw]{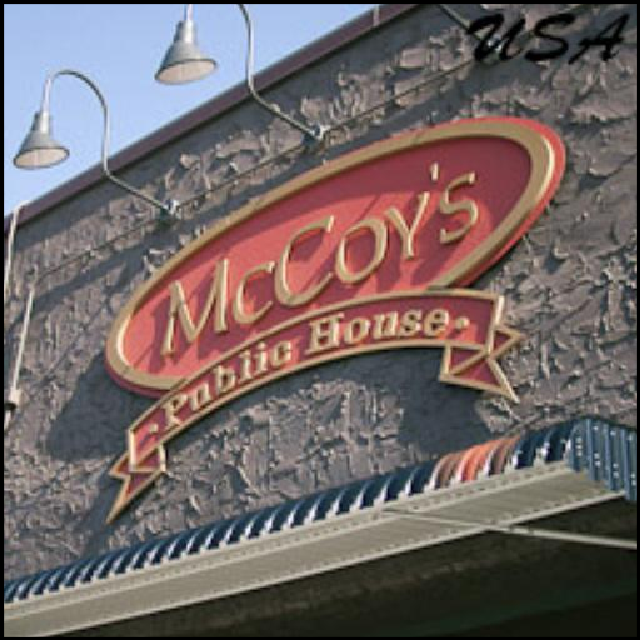}\\[1pt]\parbox[t][17.8pt][t]{\figcellw}{\centering\tiny IoU 0.00}\end{tabular}&\begin{tabular}[c]{@{}c@{}}\includegraphics[width=\figcellw]{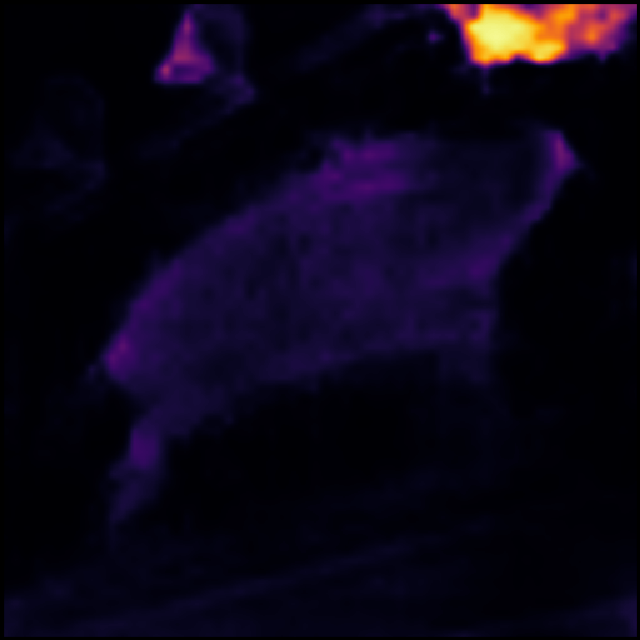}\\[1pt]\parbox[t][17.8pt][t]{\figcellw}{\centering\tiny score 0.56}\end{tabular}&\begin{tabular}[c]{@{}c@{}}\includegraphics[width=\figcellw]{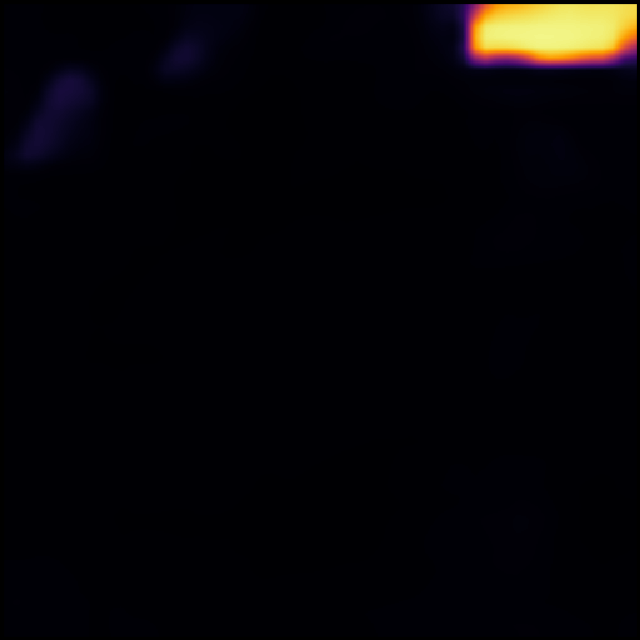}\\[1pt]\parbox[t][17.8pt][t]{\figcellw}{\centering\tiny score 0.97}\end{tabular}&\parbox[c]{.215\linewidth}{\raggedright\tiny Label: manipulated ('-' $\rightarrow$ 'USA')\\\relax System verdict: authentic [localizer\_guard]\\\relax Report: The image appears authentic: the localizer response is weak (mask\_score=0.01) and the forensic cues do not single out any region.}\\
\noalign{\vspace{2pt}}
\adjustbox{valign=c}{\rotatebox{90}{\parbox{\figcellw}{\centering\tiny TextSleuth: false alarm on an original}}}&\begin{tabular}[c]{@{}c@{}}\includegraphics[width=\figcellw]{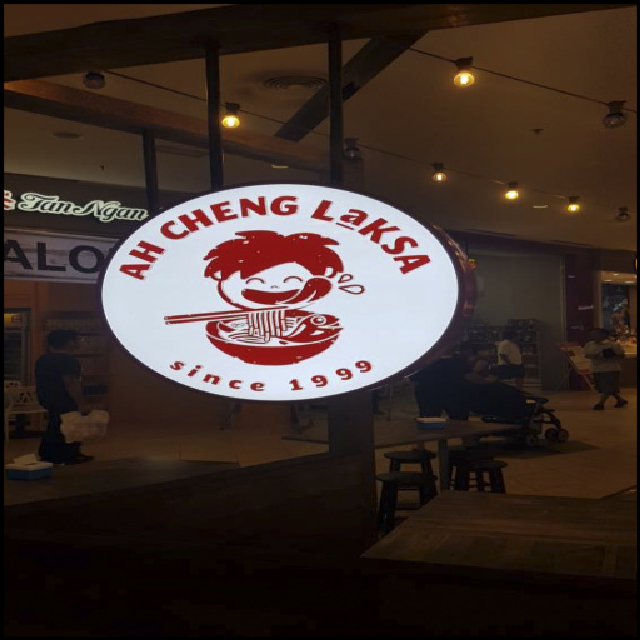}\\[1pt]\parbox[t][17.8pt][t]{\figcellw}{\centering\tiny }\end{tabular}&\begin{tabular}[c]{@{}c@{}}\includegraphics[width=\figcellw]{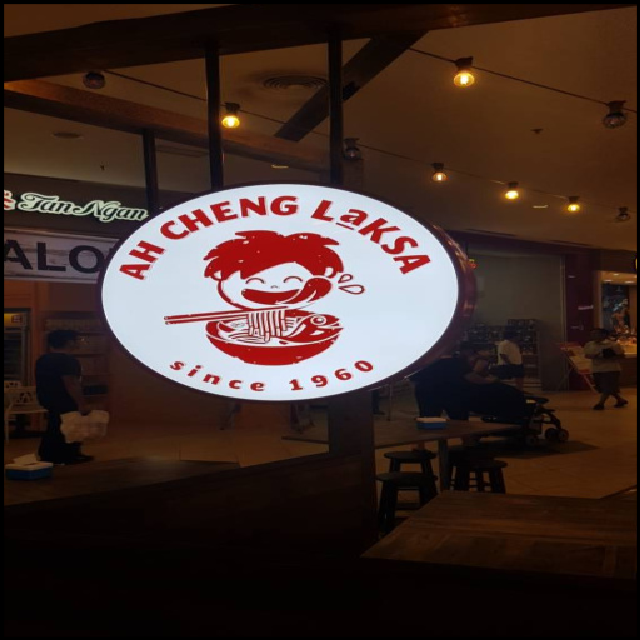}\\[1pt]\parbox[t][17.8pt][t]{\figcellw}{\centering\tiny }\end{tabular}&\begin{tabular}[c]{@{}c@{}}\includegraphics[width=\figcellw]{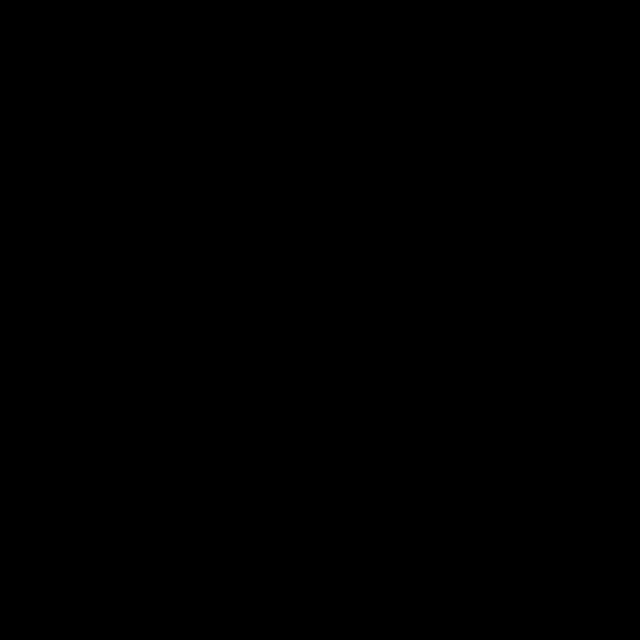}\\[1pt]\parbox[t][17.8pt][t]{\figcellw}{\centering\tiny authentic: empty}\end{tabular}&\begin{tabular}[c]{@{}c@{}}\includegraphics[width=\figcellw]{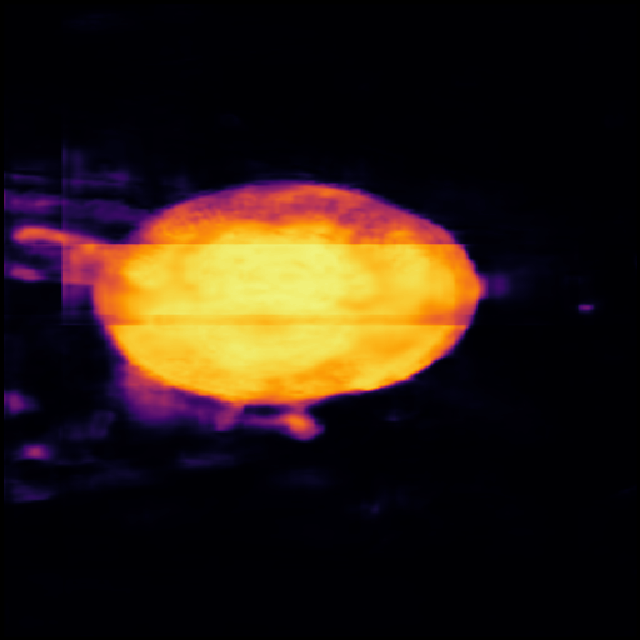}\\[1pt]\parbox[t][17.8pt][t]{\figcellw}{\centering\tiny score 1.00\\(manip.)}\end{tabular}&\begin{tabular}[c]{@{}c@{}}\includegraphics[width=\figcellw]{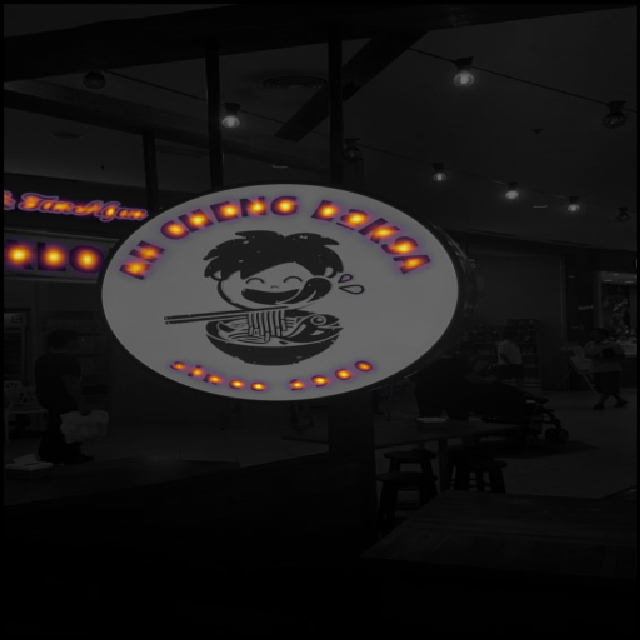}\\[1pt]\parbox[t][17.8pt][t]{\figcellw}{\centering\tiny 7 words}\end{tabular}&\begin{tabular}[c]{@{}c@{}}\includegraphics[width=\figcellw]{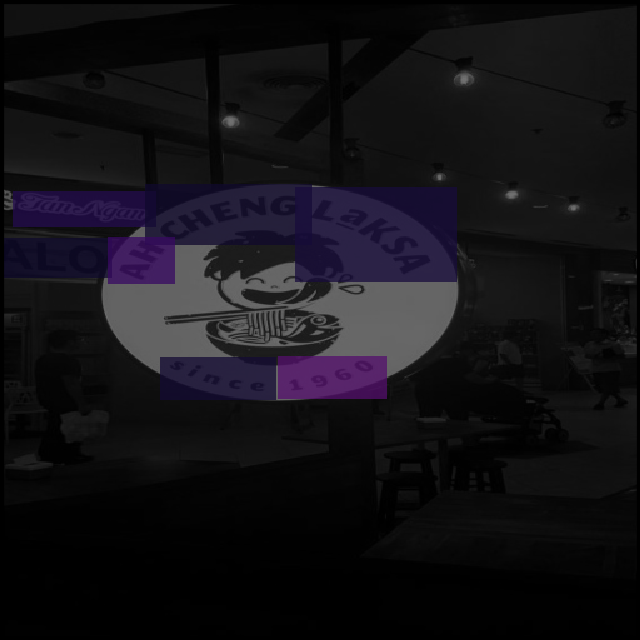}\\[1pt]\parbox[t][17.8pt][t]{\figcellw}{\centering\tiny text score 0.12\\(auth.) 0/0\\flagged edited}\end{tabular}&\begin{tabular}[c]{@{}c@{}}\includegraphics[width=\figcellw]{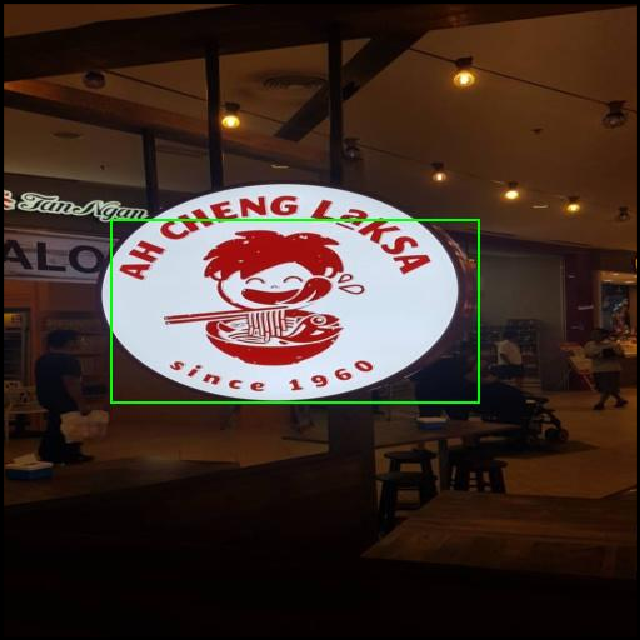}\\[1pt]\parbox[t][17.8pt][t]{\figcellw}{\centering\tiny }\end{tabular}&\begin{tabular}[c]{@{}c@{}}\includegraphics[width=\figcellw]{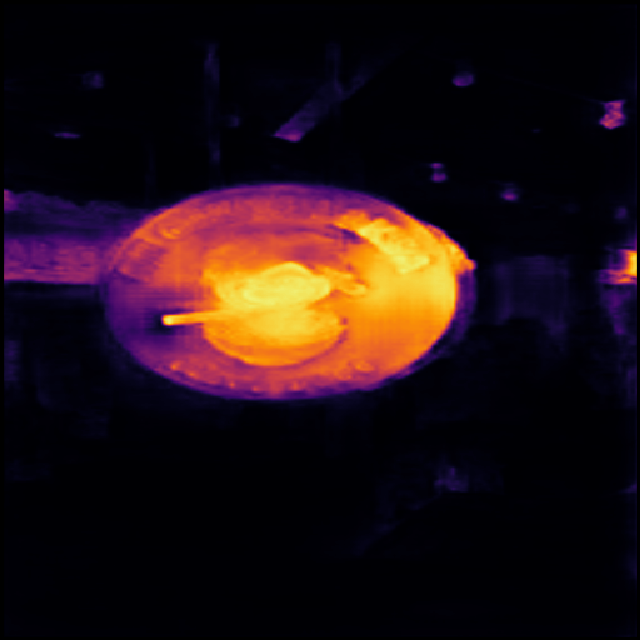}\\[1pt]\parbox[t][17.8pt][t]{\figcellw}{\centering\tiny score 0.41}\end{tabular}&\begin{tabular}[c]{@{}c@{}}\includegraphics[width=\figcellw]{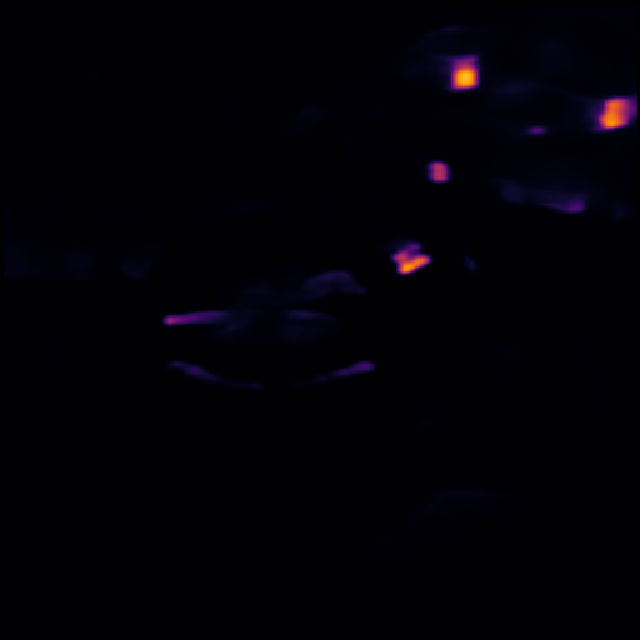}\\[1pt]\parbox[t][17.8pt][t]{\figcellw}{\centering\tiny score 0.86}\end{tabular}&\parbox[c]{.215\linewidth}{\raggedright\tiny Label: authentic\\\relax System verdict: manipulated [localizer\_guard]\\\relax Report: The central region shows signs of splicing: the modified area affects the image content. The localizer response there is strong (mask\_score=0.96), supported by superpixel outlier anomaly, isolation forest anomaly, noise wavelet cues.}\\
\noalign{\vspace{2pt}}
\end{tabular}

\caption{Failures: the lowest-scoring TextSleuth edit (missed; TruFor and CAT-Net v2 score it 0.56 and 0.97) and the highest-scoring TextSleuth original (false alarm). Columns as in Figure~\ref{fig:textsleuth}. On the false alarm the localizer's map covers the logo, while the highest word probability is only 0.24 and the scene-text model calls the image authentic.}
\label{fig:textsleuthfail}
\end{figure*}

\smallskip
\noindent
{\bf Held-out scene-text editing.} TextSleuth~\cite{textsleuth}, which no model here was trained on, pairs edited scene-text photographs with their originals (973 edited, 976 original; annotator pixel masks for 896 edits, the other 77 mask files are empty and count for image-level metrics only). The pHash audit finds no image within Hamming distance 4 of the 693,049 training images; the 39 matches within distance 8 (of 1,949) point to unrelated photo sets, none to a scene-text source. Table~\ref{tab:textsleuth} reports the image-manipulation localizer (not the scene-text model, whose TextSleuth results are in Table~4 of \mainpaper) with the seed that is best on validation, on every image, and the full system with the calibrated reasoner behind the validation band $[0.8, 0.99)$; the scene-text table of \mainpaper{} compares released detectors on the images all methods scored. On TextSleuth the localizer detects 53.0\% of the edits at 85.7\% specificity (AUC 0.728) with mean IoU 0.149, below CAT-Net v2 (AUC 0.853, IoU 0.221) and TruFor (0.779, 0.213); in-domain text strength does not transfer to this collection. Detection falls with the annotated difficulty (76.6\% of difficulty-1 edits, 38.9\% of difficulty-3) and is lowest for changed words (42.4\%; Table~\ref{tab:textsleuthbreak}). The reasoner fixes 57 localizer errors and breaks 57 correct decisions in its band, so the system is unchanged at 69.3\%; when it detects an edit it names a text manipulation 86\% of the time but quotes the edited word in only 4\% of reports. Figures~\ref{fig:textsleuth} and~\ref{fig:textsleuthfail} show cases chosen by fixed rules.

\begin{table*}[t]
\centering\small
\caption{Held-out scene-text editing. AUC, balanced accuracy (Bal.), TPR, TNR at the validation threshold 0.92, and mask IoU of the best-validation seed of our image-manipulation localizer on every image (not the scene-text model of Table~4 of \mainpaper); ``AUC, 3 seeds'': mean $\pm$ s.d.\ over three seeds on the paired images. Last column: balanced accuracy with the calibrated reasoner deciding inside $[0.8, 0.99)$, with its fixes / breaks there.}
\label{tab:textsleuth}
\adjustbox{max width=\linewidth}{\begin{tabular}{lrcccccccc}\toprule
Set & $n$ & AUC & AUC, 3 seeds & Bal. & TPR & TNR & IoU & Med. IoU & + reasoner (fix/break)\\\midrule
TextSleuth & 1,949 & .728 & .737$\pm$0.004 & 69.3 & 53.0 & 85.7 & .149 & .024 & 69.3 (57/57)\\
\bottomrule\end{tabular}
}
\end{table*}

\begin{table}[h]
\centering\small
\caption{TextSleuth edits with pixel masks by edit kind, annotated difficulty (0 easiest), and mask-coverage tercile: share detected at 0.92 and mean IoU (best-validation localizer seed). Five edits carry no difficulty annotation, so the difficulty rows sum to 891 of 896.}
\label{tab:textsleuthbreak}
\begin{tabular}{lrcc}\toprule
TextSleuth subset & $n$ & Detected (\%) & IoU\\\midrule
added & 167 & 75.4 & .231\\
changed & 547 & 42.4 & .102\\
font & 77 & 88.3 & .287\\
mixed & 31 & 58.1 & .186\\
other & 5 & 80.0 & .094\\
removed & 69 & 62.3 & .197\\
\midrule
difficulty 0 & 21 & 81.0 & .285\\
difficulty 1 & 295 & 76.6 & .243\\
difficulty 2 & 238 & 47.5 & .117\\
difficulty 3 & 337 & 38.9 & .090\\
\midrule
coverage 0.03-0.77\% & 299 & -- & .116\\
coverage 0.77-2.45\% & 298 & -- & .185\\
coverage 2.45-94.28\% & 299 & -- & .157\\
\bottomrule\end{tabular}

\end{table}

\section{Published comparisons, open reasoning data, and the word module}
\label{sec:nov02}
Tables in this section are produced by the same generator as Section~\ref{sec:oct25}. Published numbers are copied from the latest arXiv versions of the cited papers: FakeShield v4, ForgerySleuth v2, ForgeryGPT v4, SIDA v3, So-Fake v5, LEGION v1, FakeVLM v2, and \cite{textmanipvlm}; the bibliography lists the archival version of each paper. Two printed inconsistencies were noted and left as printed: in So-Fake Table~VII the F1 drops of SIDA and Qwen2.5-Omni do not equal the difference of the printed F1 values, and SIDA-13B's overall values in SIDA Table~2 differ by 0.1 from the mean of its class values. SIDA's SID-Set numbers follow Table~2 of its arXiv v3.

\smallskip
\noindent
{\bf Detection on shared benchmarks.} Table~\ref{tab:sotadet} compares image-level accuracy and F1 with the forensic VLMs evaluated by ForgeryGPT \cite{forgerygpt}, which retrained FakeShield and SIDA on CASIA v2 and FantasticReality. Our numbers use the validation threshold of each seed and all images of each set; FakeShield's own paper reports higher numbers (e.g., CASIA1+ 95\%, IMD2020 83\% accuracy) on its MMTD-Set subsets, which contain only manipulated images for Columbia, COVERAGE, DSO, and Korus.

\begin{table}[h]
\centering\small
\setlength{\tabcolsep}{2pt}
\caption{Image-level accuracy and F1 (\%). Published rows: ForgeryGPT \cite{forgerygpt} Tab.~II. Ours: max-window score at the validation threshold, mean of three seeds.}
\label{tab:sotadet}
\adjustbox{max width=\columnwidth}{\begin{tabular}{lcccccccc}\toprule
& \multicolumn{2}{c}{CASIA v1} & \multicolumn{2}{c}{Columbia} & \multicolumn{2}{c}{IMD2020} & \multicolumn{2}{c}{AutoSplice}\\
Method & Acc. & F1 & Acc. & F1 & Acc. & F1 & Acc. & F1\\\midrule
FakeShield \cite{fakeshield} & 70.3 & 68.9 & 85.9 & 84.5 & 64.5 & 63.3 & 66.1 & 65.9\\
SIDA \cite{sida} & 73.6 & 72.7 & 73.8 & 75.1 & 73.0 & 71.1 & 60.3 & 60.1\\
ForgeryGPT \cite{forgerygpt} & 80.5 & 79.4 & \textbf{90.3} & \textbf{90.0} & 72.7 & 70.9 & 78.0 & 76.0\\
\midrule
Ours w/o depth & 85.6 & 85.8 & 81.8 & 84.5 & 89.0 & 92.4 & 90.5 & 90.9\\
Ours & \textbf{87.0} & \textbf{87.3} & 81.5 & 84.4 & \textbf{89.8} & \textbf{93.0} & \textbf{91.7} & \textbf{92.1}\\
Ours: $n$ (authentic) & \multicolumn{2}{c}{1,720 (800)} & \multicolumn{2}{c}{363 (183)} & \multicolumn{2}{c}{1,414 (414)} & \multicolumn{2}{c}{2,000 (1,000)}\\
\bottomrule\end{tabular}
}
\end{table}

\smallskip
\noindent
{\bf Localization on forensic-VLM benchmarks.} Table~\ref{tab:vlmloc} expands \mainpaper{}'s VLM table with the baselines reported by SIDA and So-Fake. So-Fake converts box outputs to masks with SAM2.1-Tiny \cite{ravi2025sam2}; ours are the thresholded localizer masks. Our So-Fake-OOD numbers use 537 tampered images with masks from the 2,000-image held-out sample. On SynthScars (997 scored images, never trained on) our per-image F1 is 6.9 and IoU 4.3 for both localizers; LEGION \cite{legion} reports per-category foreground--background mIoU of 53.7--60.8 and F1 of 24.5--39.4 after training on SynthScars, so only the F1 values are roughly comparable.

\begin{table}[h]
\centering\small
\setlength{\tabcolsep}{4pt}
\caption{Tamper localization (IoU and F1, $\times100$) on SID-Set, So-Fake-Set, and So-Fake-OOD. Published rows: SIDA \cite{sida} Tab.~3 (including LISA-7B \cite{lisa} and PSCC-Net \cite{liu2022pscc}); So-Fake \cite{sofake} Tab.~VII (Qwen2.5-VL-7B's So-Fake-Set IoU, 42.7, is in Table~3 of \mainpaper). $n$: our tampered images with masks.}
\label{tab:vlmloc}
\begin{tabular}{lrcc}\toprule
Method & $n$ & IoU & F1\\\midrule
\multicolumn{4}{l}{\emph{SID-Set}}\\
\quad SIDA-7B \cite{sida} & -- & 43.8 & 73.9\\
\quad LISA-7B, from \cite{sida} & -- & 32.5 & 69.1\\
\quad PSCC-Net, from \cite{sida} & -- & 35.7 & 71.3\\
\quad Ours w/o depth & 515 & 80.8 & 87.7\\
\quad Ours & 515 & 81.5 & 88.4\\
\multicolumn{4}{l}{\emph{So-Fake-Set}}\\
\quad So-Fake-R1 \cite{sofake} & -- & 48.6 & 56.4\\
\quad SIDA, from \cite{sofake} & -- & 44.1 & 51.4\\
\quad TruFor, from \cite{sofake} & -- & 47.5 & 55.6\\
\quad FakeShield, from \cite{sofake} & -- & 33.7 & 46.1\\
\quad Ours w/o depth & 565 & 66.4 & 76.1\\
\quad Ours & 565 & 68.5 & 77.9\\
\multicolumn{4}{l}{\emph{So-Fake-OOD}}\\
\quad So-Fake-R1 \cite{sofake} & -- & 47.8 & 52.6\\
\quad SIDA, from \cite{sofake} & -- & 40.1 & 49.3\\
\quad Qwen2.5-VL-7B, from \cite{sofake} & -- & 41.2 & 47.9\\
\quad TruFor, from \cite{sofake} & -- & 26.4 & 37.1\\
\quad FakeShield, from \cite{sofake} & -- & 24.9 & 30.2\\
\quad Ours w/o depth & 537 & 9.1 & 12.8\\
\quad Ours & 537 & 8.2 & 11.7\\
\bottomrule\end{tabular}

\end{table}

\smallskip
\noindent
{\bf Scene text against zero-shot VLMs.} \cite{textmanipvlm} evaluates zero-shot VLMs and released forensic models on the OSTF test split with the mean of the pristine- and manipulated-class F1 (Table~\ref{tab:ostfvlm}). Our localizers are trained on OSTF's training split, so this compares a supervised detector with zero-shot models, not like with like; it shows that the released forensic VLMs do not transfer to text, and that our in-domain text detection exceeds GPT-4o's zero-shot judgment.

\begin{table}[h]
\centering\small
\caption{OSTF test: mean of the two per-class F1 scores. Published rows: \cite{textmanipvlm} Tab.~1 (2,238 images), including Qwen2.5-VL-72B \cite{qwen25vl} and GPT-4o \cite{openai2024gpt4o}. Ours: 1,913 OSTF test images, validation threshold, three seeds.}
\label{tab:ostfvlm}
\begin{tabular}{llc}\toprule
Method & Training & Avg. F1\\\midrule
TruFor (768 px) & zero-shot & 65\\
FakeShield & zero-shot & 51\\
SIDA & zero-shot & 47\\
Qwen2.5-VL-72B & zero-shot & 79\\
GPT-4o (high detail) & zero-shot & 86\\
\midrule
Ours w/o depth & OSTF train & 91.4$\pm$0.9\\
Ours & OSTF train & 92.2$\pm$0.7\\
\bottomrule\end{tabular}

\end{table}

\begin{figure*}[p]
\centering
\includegraphics[width=.80\linewidth]{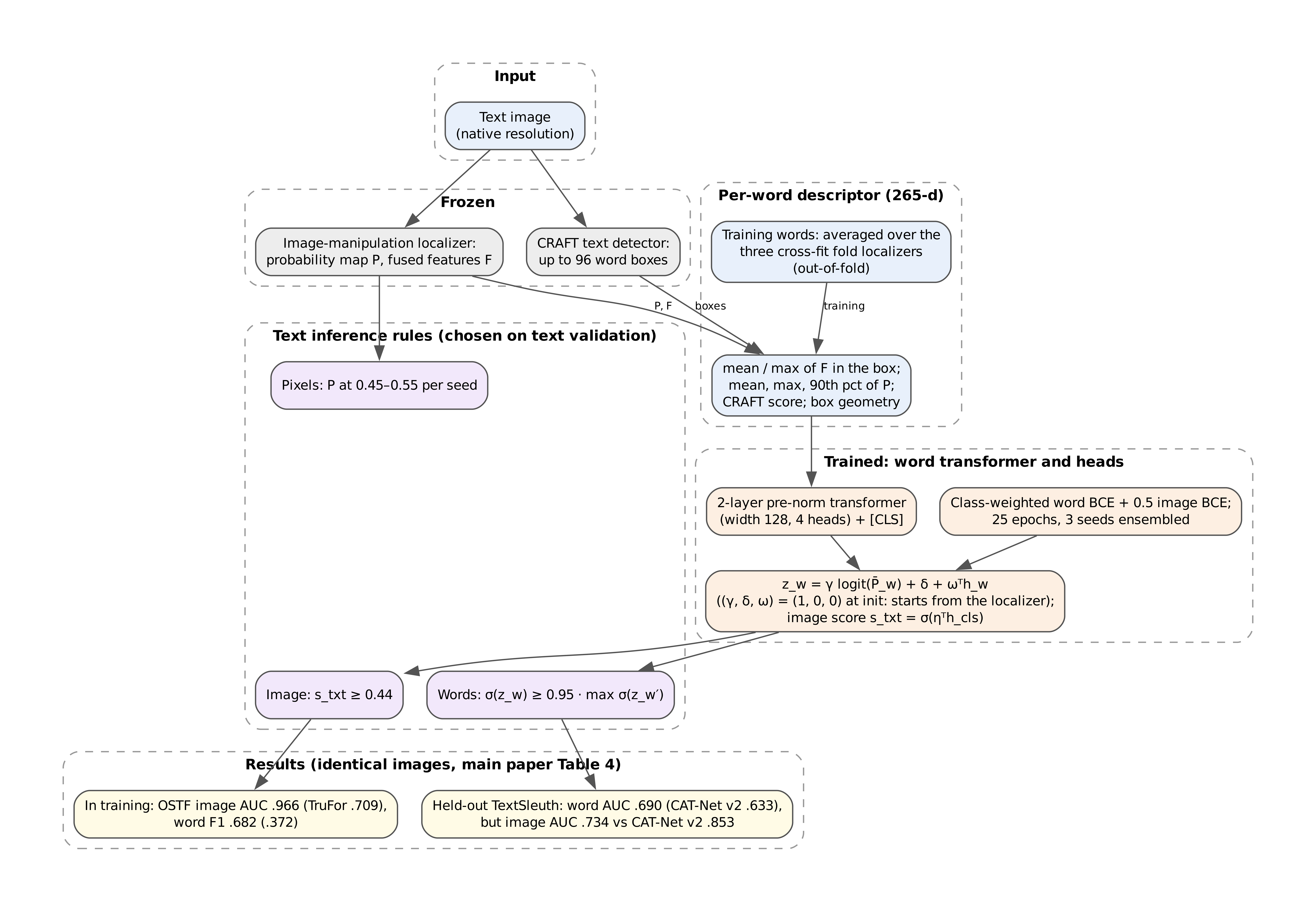}
\caption{The scene-text model of \mainpaper{}: CRAFT word boxes, per-word descriptors from the frozen localizer, a word transformer, and text inference rules chosen on validation.}
\label{fig:vis-diagrams2}
\end{figure*}

\smallskip
\noindent
{\bf Word module of the scene-text model.} Figure~\ref{fig:vis-diagrams2} shows the scene-text model. CRAFT \cite{baek2019craft} detects word boxes (long side 1,280). For each box $w$, the localizer's fused features (128 channels, window-averaged at 1/4 resolution) are mean- and max-pooled inside the box and concatenated with the mean, maximum, and 90th percentile of the mask probability, the CRAFT score, and the box geometry (position, size, log relative area), giving $\mathbf x_w\in\mathbb R^{265}$. Training features come from the three cross-fit fold localizers, so each training word is described by a localizer that never saw it; validation and test images are scored by every fold model and averaged. A word is edited if at least 30\% of its box lies inside the ground-truth mask. A [CLS] token and the normalized words pass through a two-layer pre-norm transformer (width 128, four heads) and give $z_w$ and $s_{\rm txt}$ by Eq.~\eqref{eq:word}: $\bar{\mathbf P}_w$ is the mean mask probability in $w$, $\mathbf h_w$ and $\mathbf h_{\rm cls}$ are the transformer outputs of word $w$ and of [CLS], $(\gamma,\delta)$ is initialized to $(1,0)$ and $\boldsymbol\omega$ to zero, so training starts from the localizer's own word score. Word and image BCE are minimized on 7,870 training images (249,201 words, 2.8\% edited); epochs and thresholds are selected on validation (mean word AUC 0.907--0.913 over three seeds). Table~\ref{tab:wordcons} reports the test and held-out results. The module raises word AUC on four of five sets and TextSleuth word IoU from 0.216 to 0.301, but its image-level decision is not better on held-out text and it raises authentic false alarms on OSTF (TNR 0.79 vs.\ 0.90).

\begin{table*}[t]
\centering\small
\caption{Word module (fixed F1-tuned threshold) vs.\ the localizer's mean mask probability inside each word (Loc.), three-seed ensemble. Word IoU: per-image IoU of predicted edited words. Image balanced accuracy: module [CLS] head vs.\ localizer maximum over words, thresholds from validation.}
\label{tab:wordcons}
\adjustbox{max width=\linewidth}{\begin{tabular}{lrrcccccc}\toprule
& & & \multicolumn{2}{c}{Word AUC} & \multicolumn{2}{c}{Word IoU} & \multicolumn{2}{c}{Image bal. acc.}\\
Set & Words & Edited & Loc. & Module & Loc. & Module & Loc. & Module\\\midrule
OSTF & 17,649 & 2,321 & 0.953 & 0.978 & 0.727 & 0.800 & 91.1 & 87.1\\
RealTextManip. & 221,712 & 1,576 & 0.776 & 0.847 & 0.083 & 0.060 & 65.0 & 76.1\\
Tampered-IC13 & 249 & 146 & 0.989 & 0.985 & 0.819 & 0.903 & 97.2 & 98.2\\
FindIt (held out) & 20,439 & 46 & 0.829 & 0.843 & 0.133 & 0.068 & 54.3 & 52.6\\
TextSleuth (held out) & 15,731 & 1,248 & 0.663 & 0.688 & 0.216 & 0.301 & 69.3 & 67.7\\
\bottomrule\end{tabular}
}
\end{table*}

\smallskip
\noindent
{\bf Open-reasoning-data reasoner (OSR).} Starting from the calibrated reasoner, each of three seeds continues the LoRA for two epochs (learning rate $5\times10^{-5}$, effective batch 16) on 11,814 rows: the 5,814 band rows of band SFT and 6,000 image-only rows from public forensic-reasoning data, label-balanced per source: TFR \cite{qu2026textshield} text-tampering reasoning chains with the edited word and box (2,400), FakeClue artifact explanations (1,600), MMTD-Set (FakeShield) explanations (1,400), and ForgeryGPT question--answer pairs (600). Each row keeps its source's question and answer. Only images that map to our training split are used; for example, 2,046 FakeClue images that are SynthScars held-out images are excluded. Validation selects the band $[0.92,0.99)$ for every seed; routed held-out balanced accuracy is 81.0$\pm$0.0\% (3 fixes, 4 breaks per seed) against the localizer's 81.0\%. Deciding on the whole range $[0.2,0.99)$, it reaches 76.7$\pm$0.4\% held out with 36 fixes and 58--64 breaks per seed, between band SFT (75.9\%) and GRPO (77.6\%). Its evidence-check flags are no more precise than band SFT's (the localizer is wrong on 28\% of flagged held-out images).

\section{Domain-separated evaluation, scene-text inference, and efficiency}
\label{sec:nov02b}
\smallskip
\noindent
{\bf Two models, two evaluations.} The main text reports the image-manipulation model (our tiled localizer) only on image-manipulation sets and the scene-text model (\S3.6 of \mainpaper) only on text sets. Pooling text into the image numbers had lowered them: over all 15 held-out sets (FindIt included) the localizer reaches 79.8$\pm$0.5\% balanced accuracy and 94.0$\pm$0.1\% in-domain, against 80.3$\pm$0.5\% and 96.1$\pm$0.0\% on image manipulation alone. The in-domain test set here is the capped one of Section~\ref{sec:oct25} (at most 1,000 images per dataset and class), with all of its image-manipulation datasets. The reasoner evaluation of Table~\ref{tab:reasonerfull} is split the same way in \mainpaper{}; the held-out reasoner images contain no text.

\smallskip
\noindent
{\bf Identical-image baselines.} TruFor and CAT-Net v2 were re-run with their official code on every image our localizer scores on the 14 held-out image sets (17,352 images); TruFor exhausted GPU memory on 8 very large images, which are re-run on CPU, and any still missing are left out of TruFor's scores only (at most 8 of 17,352; CAT-Net v2 failed on 1). On the same CASIA v1 and CocoGlide images the high-pass localizer reaches image AUC 0.904 and 0.821, against 0.923 and 0.935 for ours without depth and 0.935 and 0.984 for ours. Table~\ref{tab:sotaloc} lists published pixel F1.

\smallskip
\noindent
{\bf Scene-text inference rules.} We choose each rule on the 522 text validation images (OSTF, RealTextManipulation, Tampered-IC13, synthetic scene text) and apply it unchanged. Image score, by mean validation balanced accuracy over the three localizer seeds: word-module image head 0.861, tile maximum 0.842, maximum over windows that contain a CRAFT word 0.840, top word probability 0.785. Word rule, by validation word IoU: relative ($\alpha=0.95$) 0.615, best fixed threshold (0.72) 0.575, the module's F1 threshold (0.96) 0.527. Pixel map: no gate, per-seed threshold 0.45--0.55; gating to CRAFT words dilated by 0--1 box heights, or to flagged words, scored lower. Table~\ref{tab:textrules} shows the held-out effect. The relative rule always flags at least one word of an image the image head calls edited, so it trades word F1 on in-domain OSTF (0.846 $\rightarrow$ 0.682) for word IoU on images whose edits it would otherwise miss. Released detectors get the same procedure (pooling and rule chosen on validation; both choose mean pooling and the relative rule).

\begin{table}[!t]
\centering\small
\setlength{\tabcolsep}{2.5pt}
\caption{Held-out text: generic vs.\ scene-text inference rules. Image balanced accuracy (\%, three seeds) with the tile maximum or the word-module image head, each at its validation threshold. Word IoU and F1 with the localizer's word score or the module's at fixed (F1-tuned) thresholds, and the module with the relative rule (Eq.~(11) of \mainpaper{}). $^*$Held out.}
\label{tab:textrules}
\resizebox{\columnwidth}{!}{\begin{tabular}{lccccccc}\toprule
& \multicolumn{2}{c}{Image bal.\ acc.} & \multicolumn{3}{c}{Word IoU} & \multicolumn{2}{c}{Word F1}\\
\cmidrule(lr){2-3}\cmidrule(lr){4-6}\cmidrule(lr){7-8}
Set & tile max & module & loc., fixed & module, fixed & module, rel. & fixed & rel.\\\midrule
FindIt$^*$ & 53.6 & 52.6 & .133 & .068 & .314 & .145 & .093\\
TextSleuth$^*$ & 68.3 & 67.7 & .216 & .301 & .578 & .322 & .278\\
\bottomrule\end{tabular}
}
\end{table}

\smallskip
\noindent
{\bf Efficiency.} We time each model on one otherwise idle A100-80GB, one image at a time, from the decoded file to the image score and map; TruFor and CAT-Net times include their own file decoding. The scene-text model runs CRAFT and three cross-fit fold localizers; deploying it with the single final localizer would need the word module retrained on that localizer's features. Reasoner time is the median interval between completed reports during evaluation (two processes per GPU); with band routing, the reasoner runs only on images in its band (5.5\% in-domain, 12.4\% held out).

\begin{table*}[!tp]
\centering\small
\setlength{\tabcolsep}{5pt}
\caption{Pixel F1 ($\times100$) on shared held-out benchmarks. Published rows are quoted from the named tables, whose images, thresholds, and averaging differ. CASIA v2, which shares a photograph with 71\% of CASIA v1 (Table~\ref{tab:overlapverified}), is in every method's training data. Ours: mean per-image F1 over three seeds, at each seed's pixel threshold (0.7 or 0.8).}
\label{tab:sotaloc}
\adjustbox{max width=\linewidth}{\begin{tabular}{lccccccc}\toprule
Method & CASIA v1 & Columbia & COVERAGE & IMD2020 & Korus & CocoGlide & AutoSplice\\\midrule
\multicolumn{8}{l}{\emph{Retrained on CASIA v2 + FantasticReality; ForgeryGPT \cite{forgerygpt}, Tab.~I, threshold 0.5}}\\
\quad FakeShield \cite{fakeshield} & 38.7 & 72.6 & -- & 37.5 & 15.6 & -- & 21.1\\
\quad SIDA \cite{sida} & 29.8 & 73.7 & -- & 35.1 & 12.7 & -- & 11.0\\
\quad ForgeryGPT \cite{forgerygpt} & 56.9 & 77.3 & -- & 53.0 & 25.8 & -- & 57.0\\
\multicolumn{8}{l}{\emph{ForgerySleuth \cite{forgerysleuth}, Tab.~1, fixed threshold 0.5}}\\
\quad TruFor \cite{guillaro2023trufor} & 73.7 & 85.9 & 60.0 & -- & -- & 52.3 & --\\
\quad CAT-Net v2 \cite{kwon2022catnetv2} & 75.2 & 85.9 & 38.1 & -- & -- & 43.4 & --\\
\quad ForgerySleuth \cite{forgerysleuth} & \textbf{80.4} & \textbf{92.5} & \textbf{68.4} & -- & -- & 56.2 & --\\
\multicolumn{8}{l}{\emph{FakeShield \cite{fakeshield}, Tab.~4, MMTD-Set test subsets}}\\
\quad FakeShield \cite{fakeshield} & 60.0 & 75.0 & -- & 57.0 & 20.0 & -- & --\\
\midrule\multicolumn{8}{l}{\emph{Ours, never trained on these sets; per-image F1, three seeds}}\\
\quad Ours w/o depth & 69.4 & 86.3 & 34.1 & 69.7 & \textbf{35.7} & 58.2 & 67.0\\
\quad Ours & 72.1 & 87.3 & 27.7 & \textbf{72.4} & 31.6 & \textbf{76.8} & \textbf{74.0}\\
\quad masks ($n$) & 920 & 180 & 94 & 1,000 & 220 & 512 & 1,000\\
\bottomrule\end{tabular}
}
\end{table*}

\begin{table*}[!tp]
\centering\small
\caption{Scene-text and document comparison with our image-manipulation localizer, Ours (loc.); the scene-text model is in Table~4 of \mainpaper. DocTamper and TFR \cite{qu2026textshield} contain only manipulated images, so image AUC is undefined.}
\label{tab:textold}
\adjustbox{max width=\linewidth}{\begin{tabular}{lrcccccccc}\toprule
& & \multicolumn{4}{c}{Image AUC} & \multicolumn{4}{c}{Mask IoU}\\
Set & $n$ & TruFor & CAT-Net v2 & SIDA & Ours (loc.) & TruFor & CAT-Net v2 & SIDA & Ours (loc.)\\\midrule
OSTF & 1,913 & .709 & .683 & .580 & \textbf{.975} & .371 & .201 & .010 & \textbf{.648}\\
RealTextManip. & 2,000 & .626 & .565 & .465 & \textbf{.823} & .071 & .034 & .000 & \textbf{.101}\\
Tampered-IC13 & 65 & .857 & .830 & .740 & \textbf{.985} & .528 & .254 & .030 & \textbf{.759}\\
DocTamper & 1,000 & -- & -- & -- & -- & .120 & .574 & .000 & \textbf{.741}\\
TFR & 1,000 & -- & -- & -- & -- & .116 & .022 & .001 & \textbf{.483}\\
FindIt (held out) & 188 & .513 & \textbf{.744} & .499 & .733 & .153 & \textbf{.178} & .000 & .142\\
TextSleuth (held out) & 1,770 & .779 & \textbf{.853} & .541 & .737 & .213 & \textbf{.221} & .004 & .148\\
\bottomrule\end{tabular}
}
\end{table*}

\section{Reproducibility and limitations}
Every reported number is computed by script from saved predictions, and the table generators record a hash of each source file; we will release the code, generators, and predictions. Not covered here: a source audit beyond image-level hashing, grouped resampling, counterfactual replication across seeds, complete auxiliary-mask evaluation, and independently annotated explanation quality.

\section{Visual results and system diagrams}
\label{sec:visual}
All panels are generated by script from saved outputs; none is drawn by hand. Image-manipulation panels use the best-validation localizer seed at its validation threshold (0.92); reports, where shown, come from the balanced reasoner of Section~\ref{sec:oct25}. The in-domain text panels of \mainpaper{} (Figure~\ref{fig:textindomain}) also use this localizer, not the scene-text model. TruFor and CAT-Net v2 use their released checkpoints. Held-out TextSleuth results are in Figures~\ref{fig:textsleuth} and~\ref{fig:textsleuthfail}.

\begin{figure*}[p]
\centering
\ifdefined\figcellw\else\newlength{\figcellw}\fi
\setlength{\figcellw}{\dimexpr(\linewidth-1.1em-4pt)/7\relax}
\setlength{\tabcolsep}{0.5pt}\renewcommand{\arraystretch}{0}
\begin{tabular}{@{}cccccccc@{}}
&\parbox[b]{\figcellw}{\centering\scriptsize Original (authentic)}&\parbox[b]{\figcellw}{\centering\scriptsize Modified (input)}&\parbox[b]{\figcellw}{\centering\scriptsize Ground-truth mask}&\parbox[b]{\figcellw}{\centering\scriptsize Ours: probability}&\parbox[b]{\figcellw}{\centering\scriptsize Ours: mask + boxes}&\parbox[b]{\figcellw}{\centering\scriptsize TruFor}&\parbox[b]{\figcellw}{\centering\scriptsize CAT-Net v2}\\[2pt]
\adjustbox{valign=c}{\rotatebox{90}{\parbox{\figcellw}{\centering\scriptsize CASIA v1 splice (held out)}}}&\begin{tabular}[c]{@{}c@{}}\includegraphics[width=\figcellw]{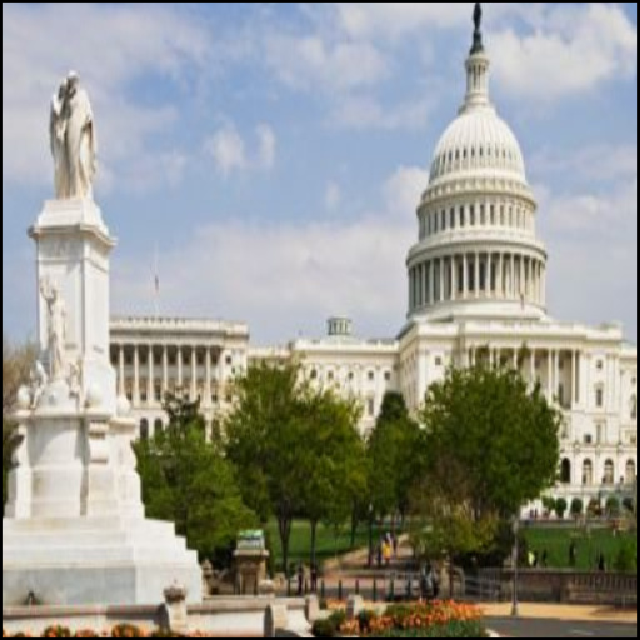}\\[1pt]\parbox[t][6.6pt][t]{\figcellw}{\centering\tiny }\end{tabular}&\begin{tabular}[c]{@{}c@{}}\includegraphics[width=\figcellw]{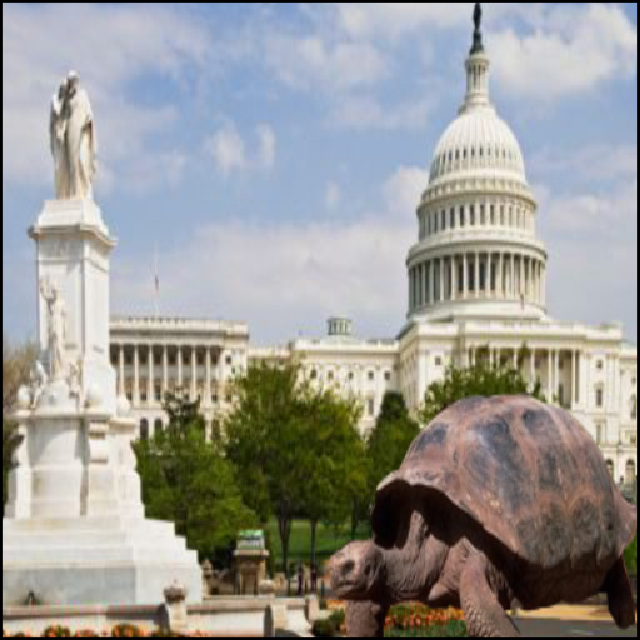}\\[1pt]\parbox[t][6.6pt][t]{\figcellw}{\centering\tiny }\end{tabular}&\begin{tabular}[c]{@{}c@{}}\includegraphics[width=\figcellw]{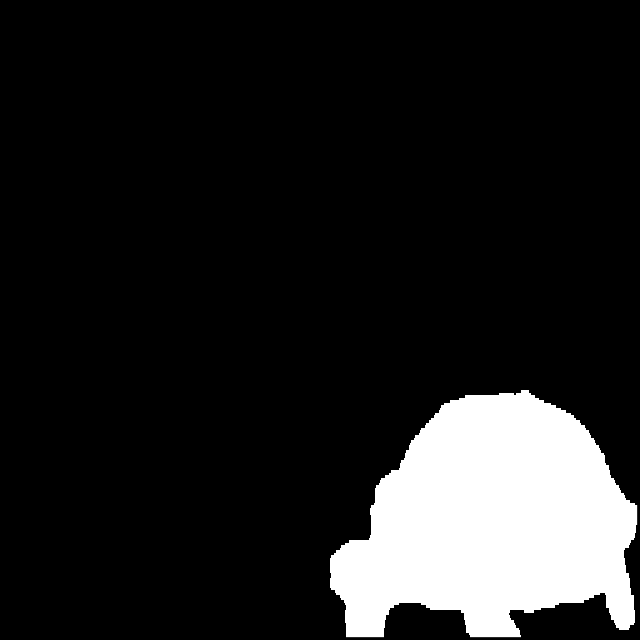}\\[1pt]\parbox[t][6.6pt][t]{\figcellw}{\centering\tiny }\end{tabular}&\begin{tabular}[c]{@{}c@{}}\includegraphics[width=\figcellw]{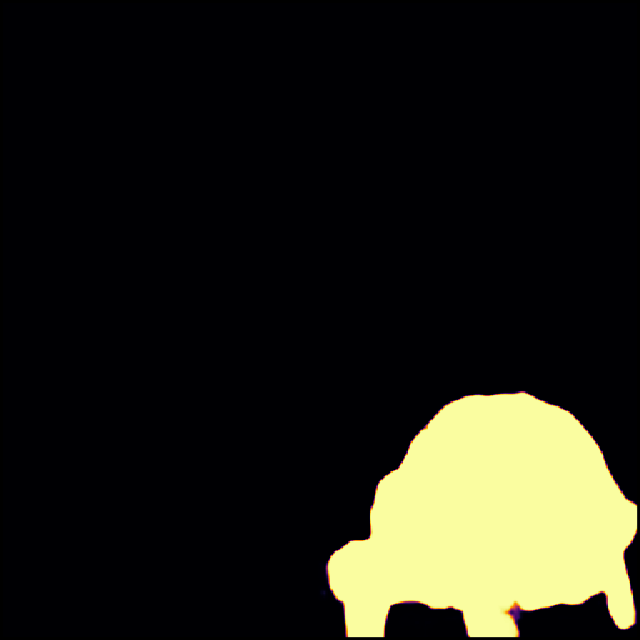}\\[1pt]\parbox[t][6.6pt][t]{\figcellw}{\centering\tiny score 1.00}\end{tabular}&\begin{tabular}[c]{@{}c@{}}\includegraphics[width=\figcellw]{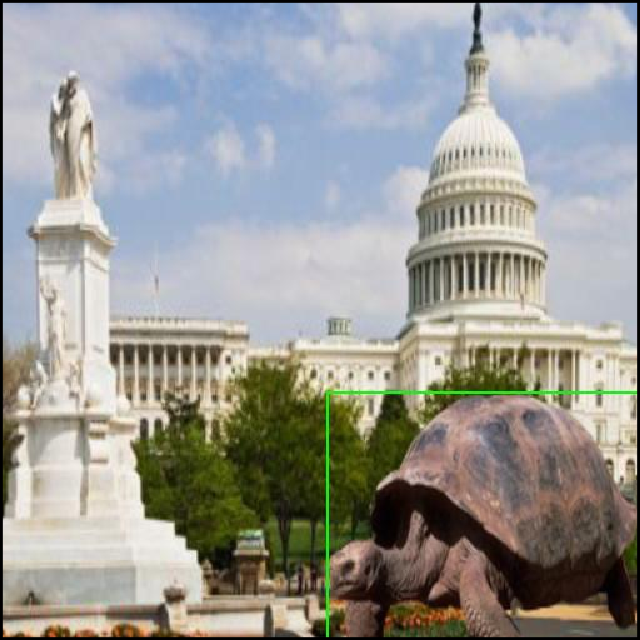}\\[1pt]\parbox[t][6.6pt][t]{\figcellw}{\centering\tiny IoU 0.98}\end{tabular}&\begin{tabular}[c]{@{}c@{}}\includegraphics[width=\figcellw]{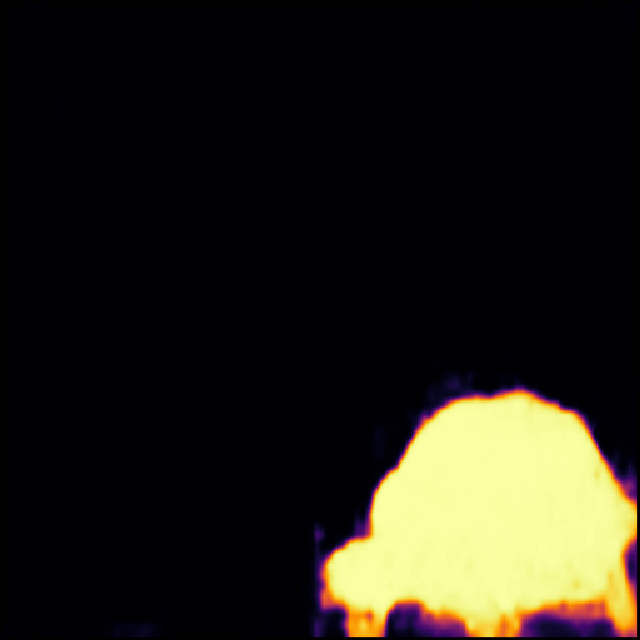}\\[1pt]\parbox[t][6.6pt][t]{\figcellw}{\centering\tiny score 1.00}\end{tabular}&\begin{tabular}[c]{@{}c@{}}\includegraphics[width=\figcellw]{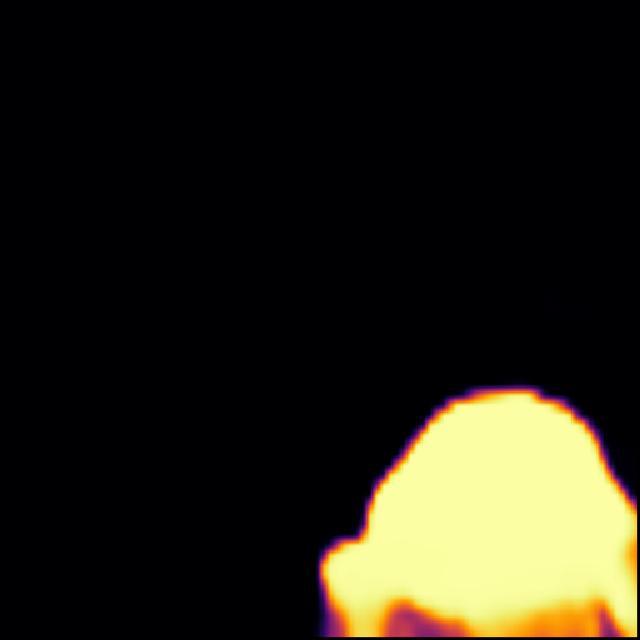}\\[1pt]\parbox[t][6.6pt][t]{\figcellw}{\centering\tiny score 1.00}\end{tabular}\\
\noalign{\vspace{2pt}}
\adjustbox{valign=c}{\rotatebox{90}{\parbox{\figcellw}{\centering\scriptsize CocoGlide diffusion inpainting (held out)}}}&\begin{tabular}[c]{@{}c@{}}\includegraphics[width=\figcellw]{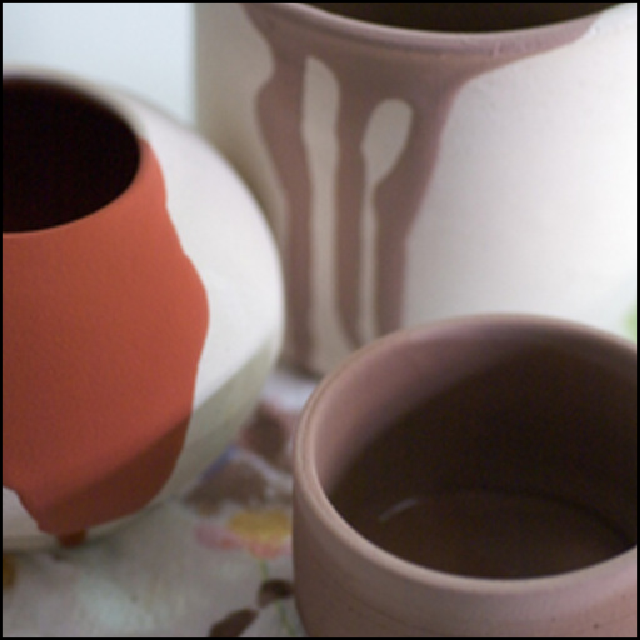}\\[1pt]\parbox[t][6.6pt][t]{\figcellw}{\centering\tiny }\end{tabular}&\begin{tabular}[c]{@{}c@{}}\includegraphics[width=\figcellw]{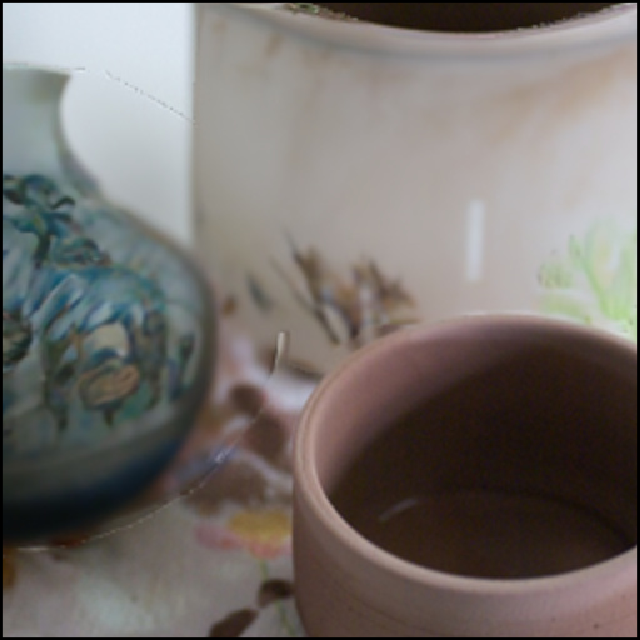}\\[1pt]\parbox[t][6.6pt][t]{\figcellw}{\centering\tiny }\end{tabular}&\begin{tabular}[c]{@{}c@{}}\includegraphics[width=\figcellw]{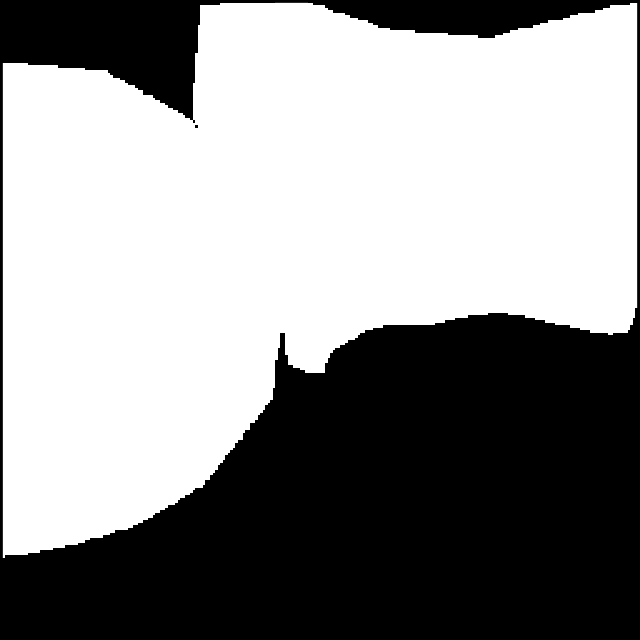}\\[1pt]\parbox[t][6.6pt][t]{\figcellw}{\centering\tiny }\end{tabular}&\begin{tabular}[c]{@{}c@{}}\includegraphics[width=\figcellw]{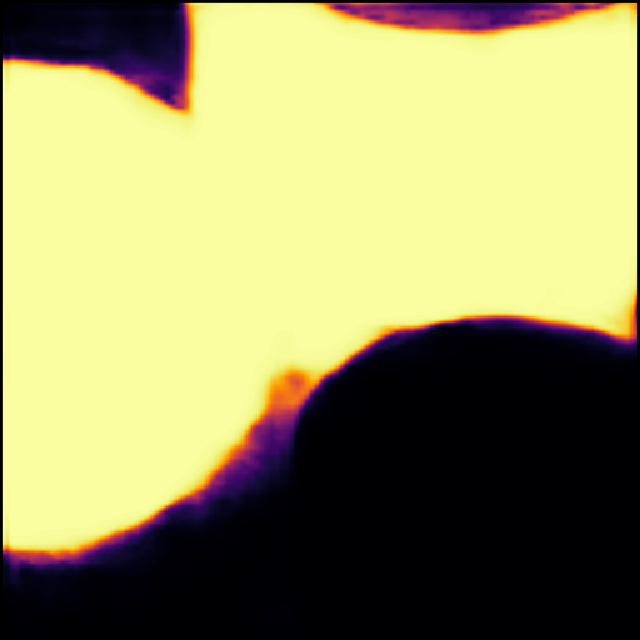}\\[1pt]\parbox[t][6.6pt][t]{\figcellw}{\centering\tiny score 1.00}\end{tabular}&\begin{tabular}[c]{@{}c@{}}\includegraphics[width=\figcellw]{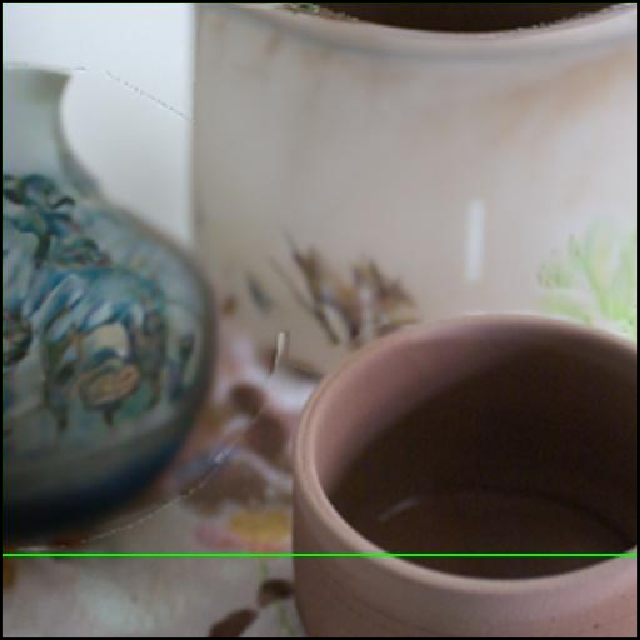}\\[1pt]\parbox[t][6.6pt][t]{\figcellw}{\centering\tiny IoU 0.98}\end{tabular}&\begin{tabular}[c]{@{}c@{}}\includegraphics[width=\figcellw]{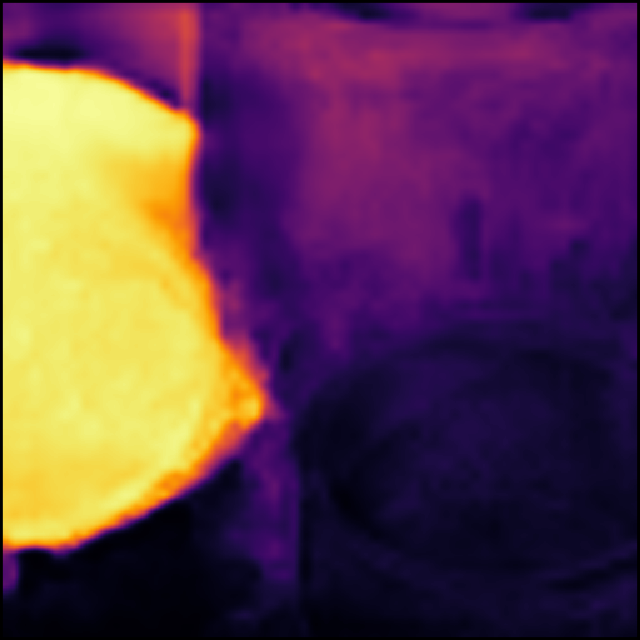}\\[1pt]\parbox[t][6.6pt][t]{\figcellw}{\centering\tiny score 0.92}\end{tabular}&\begin{tabular}[c]{@{}c@{}}\includegraphics[width=\figcellw]{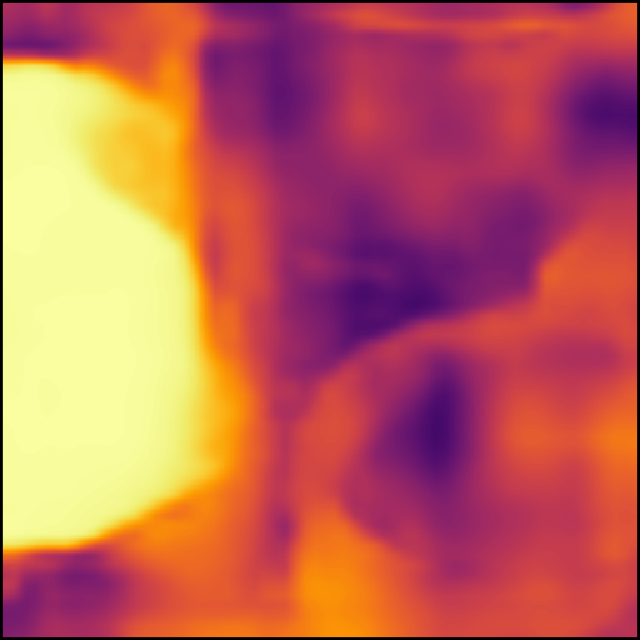}\\[1pt]\parbox[t][6.6pt][t]{\figcellw}{\centering\tiny score 0.99}\end{tabular}\\
\noalign{\vspace{2pt}}
\adjustbox{valign=c}{\rotatebox{90}{\parbox{\figcellw}{\centering\scriptsize AutoSplice text-guided splice (held out)}}}&\begin{tabular}[c]{@{}c@{}}\includegraphics[width=\figcellw]{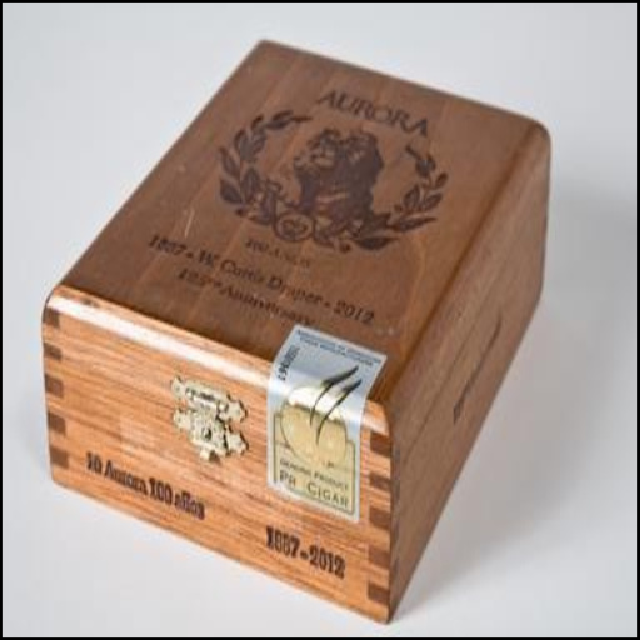}\\[1pt]\parbox[t][6.6pt][t]{\figcellw}{\centering\tiny }\end{tabular}&\begin{tabular}[c]{@{}c@{}}\includegraphics[width=\figcellw]{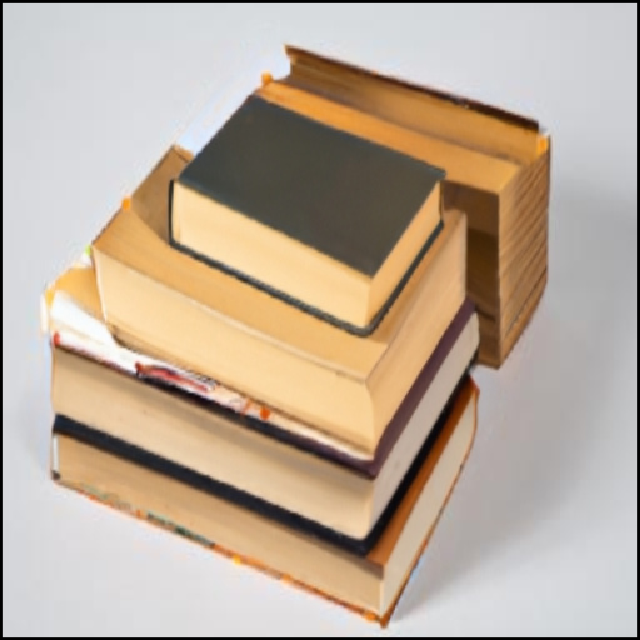}\\[1pt]\parbox[t][6.6pt][t]{\figcellw}{\centering\tiny }\end{tabular}&\begin{tabular}[c]{@{}c@{}}\includegraphics[width=\figcellw]{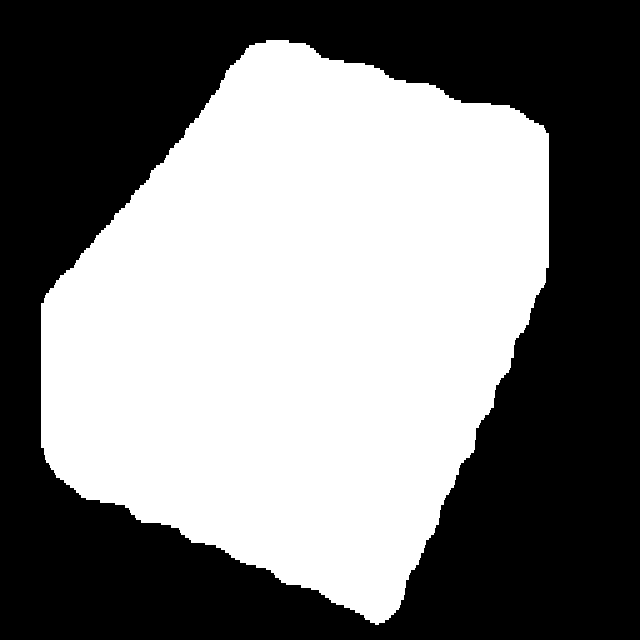}\\[1pt]\parbox[t][6.6pt][t]{\figcellw}{\centering\tiny }\end{tabular}&\begin{tabular}[c]{@{}c@{}}\includegraphics[width=\figcellw]{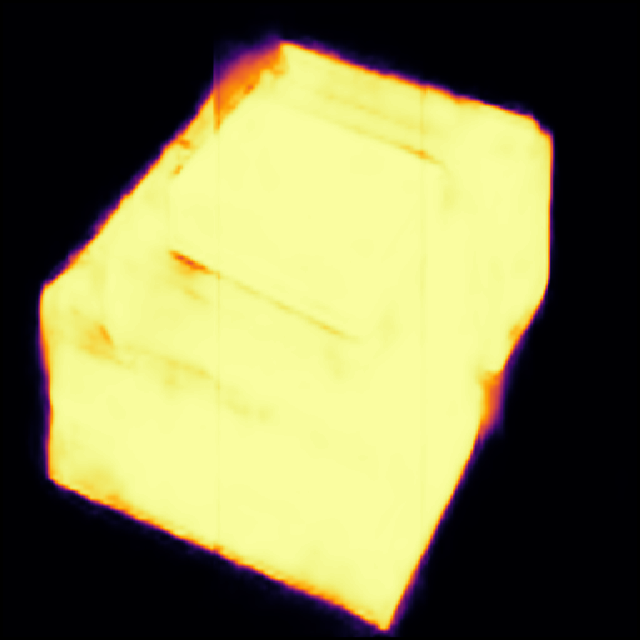}\\[1pt]\parbox[t][6.6pt][t]{\figcellw}{\centering\tiny score 1.00}\end{tabular}&\begin{tabular}[c]{@{}c@{}}\includegraphics[width=\figcellw]{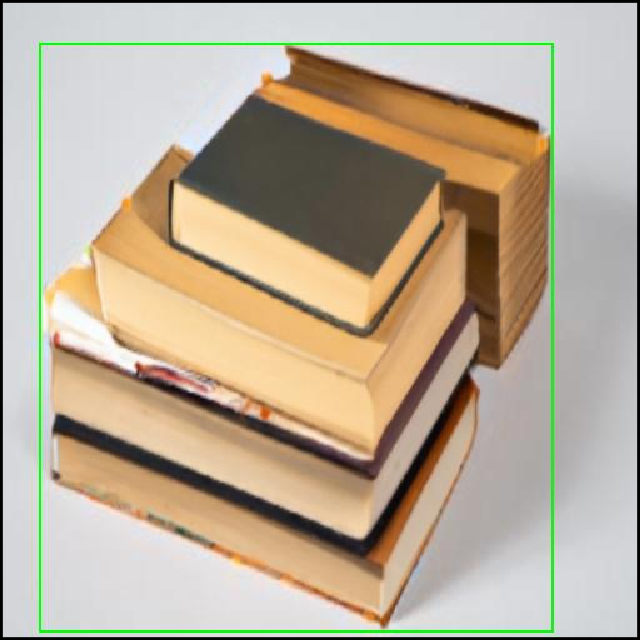}\\[1pt]\parbox[t][6.6pt][t]{\figcellw}{\centering\tiny IoU 0.97}\end{tabular}&\begin{tabular}[c]{@{}c@{}}\includegraphics[width=\figcellw]{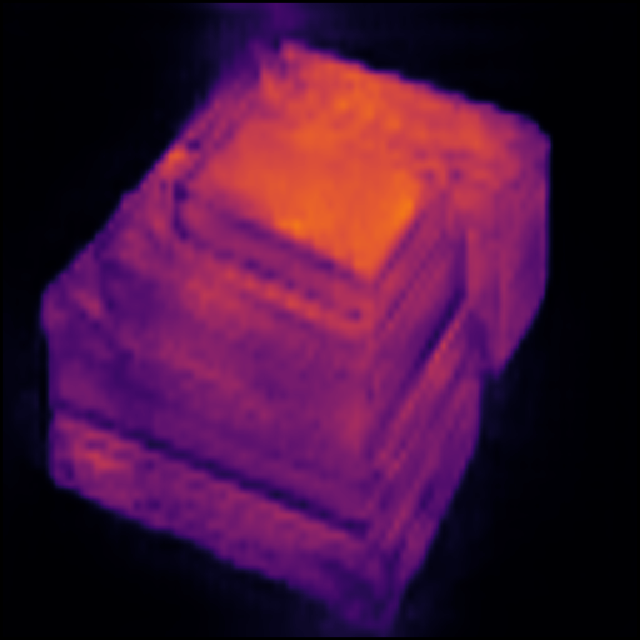}\\[1pt]\parbox[t][6.6pt][t]{\figcellw}{\centering\tiny score 0.29}\end{tabular}&\begin{tabular}[c]{@{}c@{}}\includegraphics[width=\figcellw]{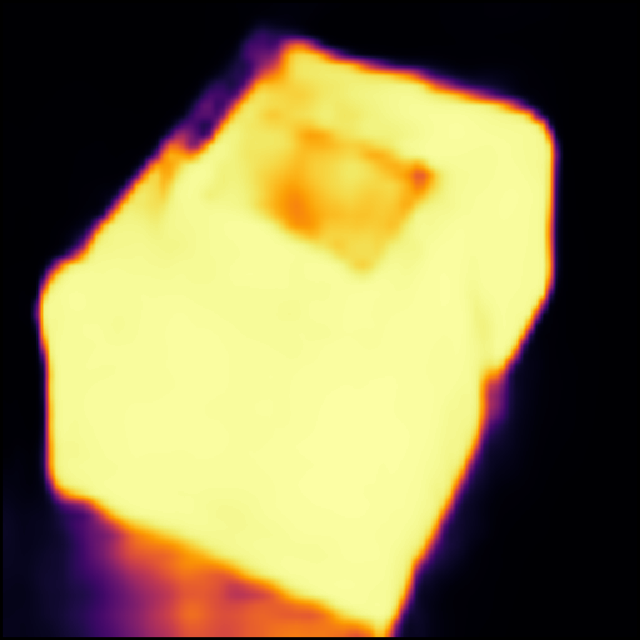}\\[1pt]\parbox[t][6.6pt][t]{\figcellw}{\centering\tiny score 1.00}\end{tabular}\\
\noalign{\vspace{2pt}}
\end{tabular}

\caption{Dataset-held-out forgeries with their authentic originals: a CASIA v1 splice, CocoGlide diffusion inpainting, and an AutoSplice splice. Columns: original, modified input, ground truth, our probability map (image score), our mask with boxes (IoU), and TruFor and CAT-Net v2 maps (image scores). 71\% of CASIA v1 shares a photograph with CASIA v2 training images (Table~\ref{tab:overlapverified}).}
\label{fig:vis-heldout}
\end{figure*}

\begin{figure*}[p]
\centering
\ifdefined\figcellw\else\newlength{\figcellw}\fi
\setlength{\figcellw}{\dimexpr(.46\linewidth-1.1em-2pt)/3\relax}
\setlength{\tabcolsep}{0.5pt}\renewcommand{\arraystretch}{0}
\begin{tabular}{@{}cccc@{\hspace{4pt}}l@{}}
&\parbox[b]{\figcellw}{\centering\scriptsize Input}&\parbox[b]{\figcellw}{\centering\scriptsize Ground truth}&\parbox[b]{\figcellw}{\centering\scriptsize Ours: probability}&\parbox[b]{.50\linewidth}{\scriptsize Localizer and reasoner}\\[2pt]
\adjustbox{valign=c}{\rotatebox{90}{\parbox{\figcellw}{\centering\tiny Missed small text inpainting (RealTextManipulation)}}}&\adjustbox{valign=c}{\includegraphics[width=\figcellw]{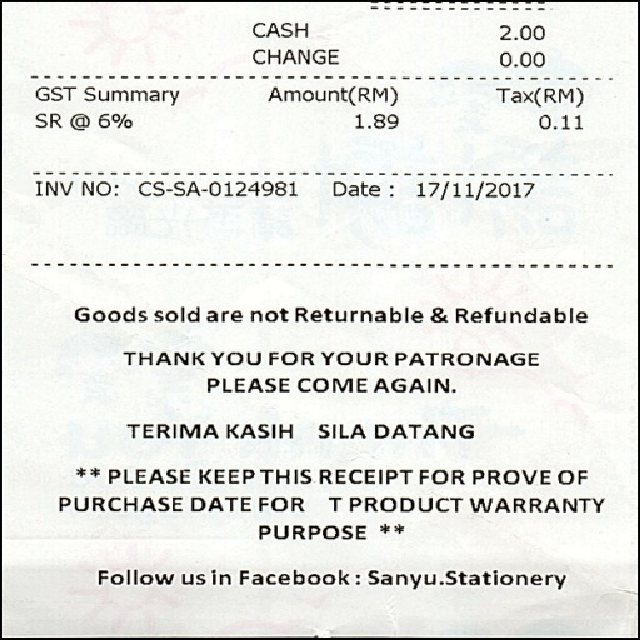}}&\adjustbox{valign=c}{\includegraphics[width=\figcellw]{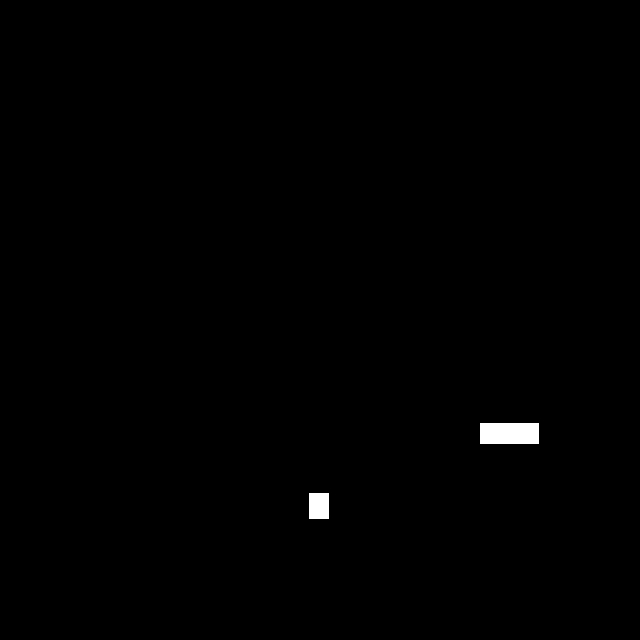}}&\adjustbox{valign=c}{\includegraphics[width=\figcellw]{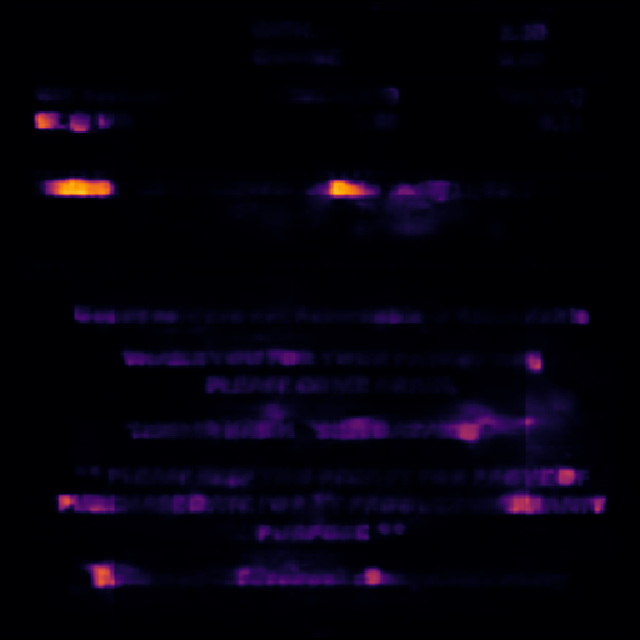}}&\parbox[c]{.50\linewidth}{\raggedright\tiny label: manipulated\\\relax localizer score: 0.863 (threshold 0.92)\\\relax localizer verdict: authentic\\\relax reasoner verdict: authentic\\\relax \rule{0pt}{.6ex}\\\relax The image appears authentic. The localizer gives a strong response (mask\_score=0.88) in the upper left region, but no independent forensic cue corroborates it, so the flag is treated as a false alarm.}\\
\noalign{\vspace{2pt}}
\adjustbox{valign=c}{\rotatebox{90}{\parbox{\figcellw}{\centering\tiny False alarm on an authentic photo (CocoGlide)}}}&\adjustbox{valign=c}{\includegraphics[width=\figcellw]{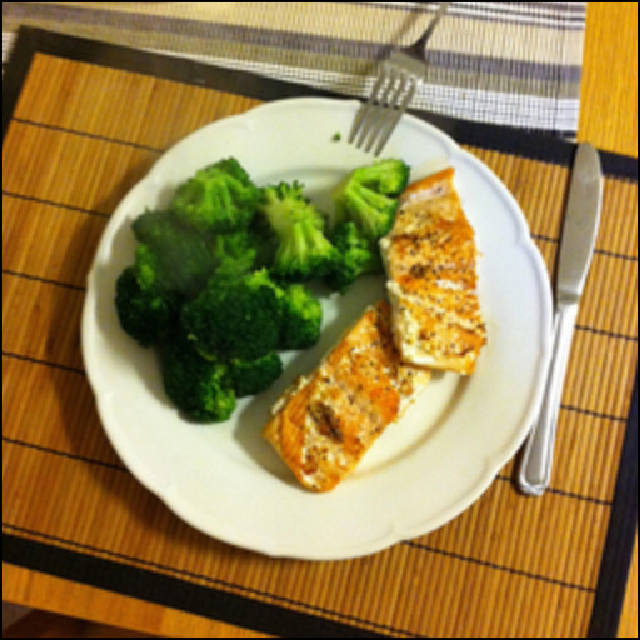}}&\adjustbox{valign=c}{\includegraphics[width=\figcellw]{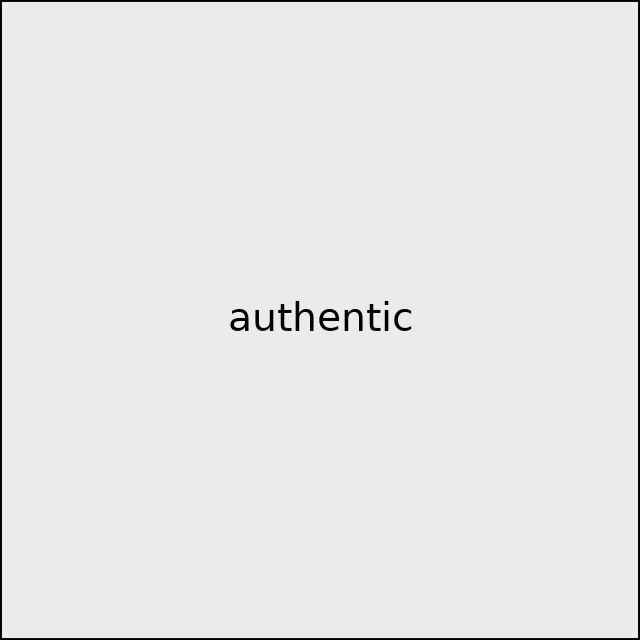}}&\adjustbox{valign=c}{\includegraphics[width=\figcellw]{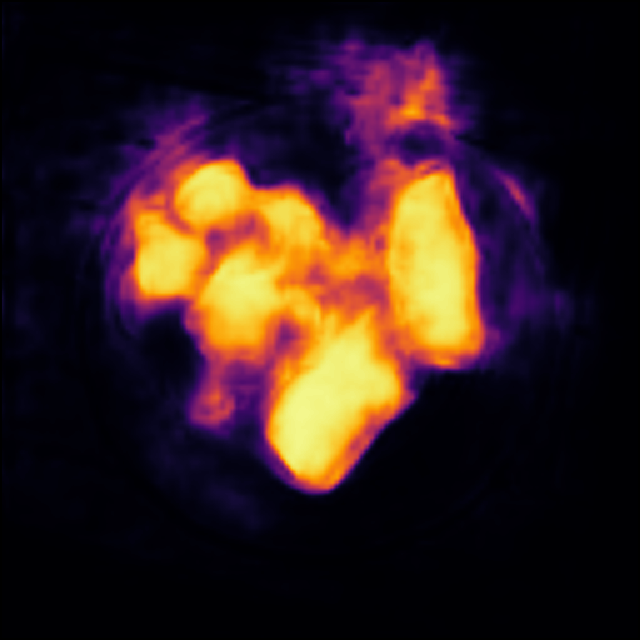}}&\parbox[c]{.50\linewidth}{\raggedright\tiny label: authentic\\\relax localizer score: 1.000 (threshold 0.92)\\\relax localizer verdict: manipulated\\\relax reasoner verdict: manipulated\\\relax \rule{0pt}{.6ex}\\\relax This is a fake image. The texture of the broccoli and salmon appears unnatural, with the broccoli having an overly smooth and uniform texture, and the salmon having an inconsistent and overly saturated color. The lighting and shadows on the plate and the fork are inconsistent, with some areas [...truncated]}\\
\noalign{\vspace{2pt}}
\adjustbox{valign=c}{\rotatebox{90}{\parbox{\figcellw}{\centering\tiny Fully synthetic image missed (CIFake)}}}&\adjustbox{valign=c}{\includegraphics[width=\figcellw]{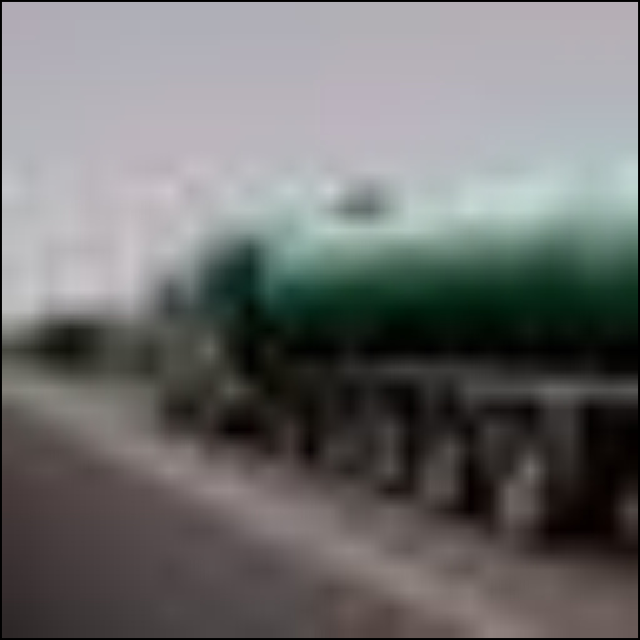}}&\adjustbox{valign=c}{\includegraphics[width=\figcellw]{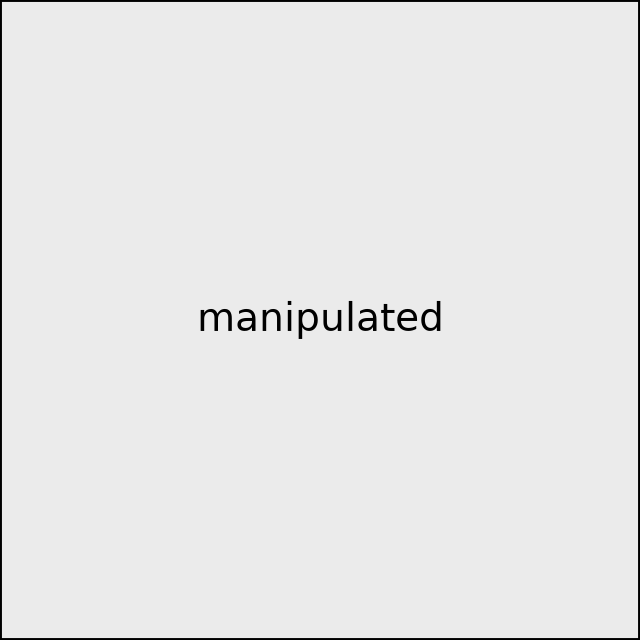}}&\adjustbox{valign=c}{\includegraphics[width=\figcellw]{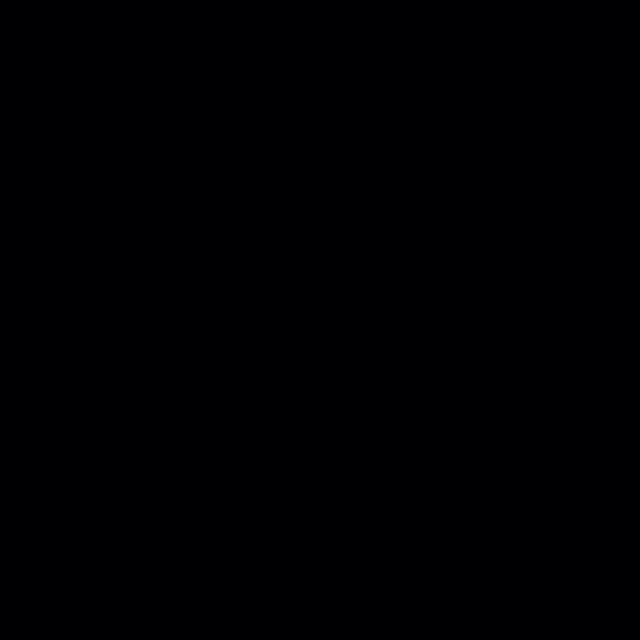}}&\parbox[c]{.50\linewidth}{\raggedright\tiny label: manipulated\\\relax localizer score: 0.013 (threshold 0.92)\\\relax localizer verdict: authentic\\\relax reasoner verdict: manipulated\\\relax \rule{0pt}{.6ex}\\\relax This is a fake image. The overall saturation is too high; the waves and materials do not match reality; the boundary between the waves and the shore is blurred, lacking realism; the lighting in the upper part of the image differs from that in the lower part; the boundary between the waves and the [...truncated]}\\
\noalign{\vspace{2pt}}
\end{tabular}

\caption{Failures of the image-manipulation localizer at its 0.92 threshold: a missed small text inpainting on a receipt (RealTextManipulation, score 0.863), a false alarm on an authentic CocoGlide photograph (1.000), and a missed fully synthetic CIFake image (0.013). The reasoner repeats the first two errors and corrects only the third.}
\label{fig:vis-fail}
\end{figure*}

\begin{figure*}[p]
\centering
\ifdefined\figcellw\else\newlength{\figcellw}\fi
\setlength{\figcellw}{\dimexpr(\linewidth-5pt)/6\relax}
\setlength{\tabcolsep}{0.5pt}\renewcommand{\arraystretch}{0}
\begin{tabular}{@{}cccccc@{}}
\multicolumn{2}{c}{\begin{tabular}[b]{@{}c@{}}\parbox[b]{\dimexpr2\figcellw+.5pt\relax}{\centering\scriptsize 1. Native image 4032x3024: 30 windows}\\[2pt]\includegraphics[width=\dimexpr2\figcellw+.5pt\relax]{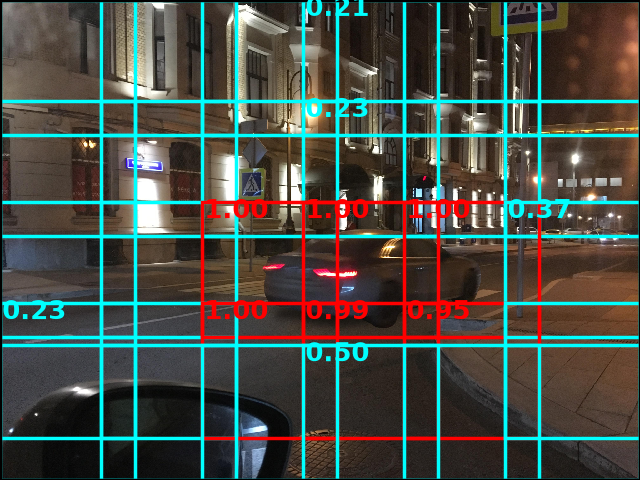}\end{tabular}}&\begin{tabular}[b]{@{}c@{}}\parbox[b]{\figcellw}{\centering\scriptsize 2. Mask probability}\\[2pt]\includegraphics[width=\figcellw]{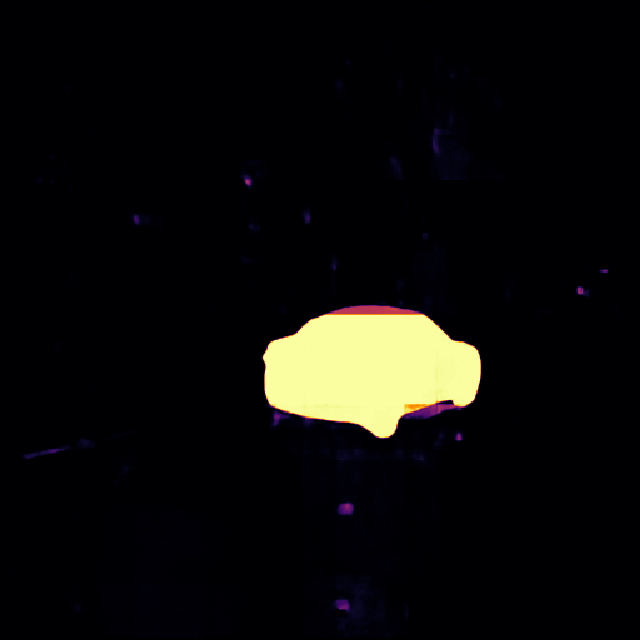}\end{tabular}&\begin{tabular}[b]{@{}c@{}}\parbox[b]{\figcellw}{\centering\scriptsize 3. Boundary head}\\[2pt]\includegraphics[width=\figcellw]{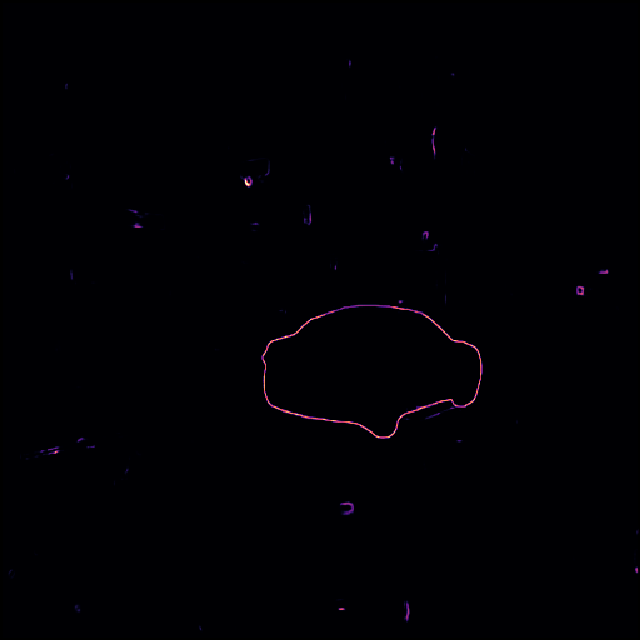}\end{tabular}&\begin{tabular}[b]{@{}c@{}}\parbox[b]{\figcellw}{\centering\scriptsize 4. Pixel uncertainty}\\[2pt]\includegraphics[width=\figcellw]{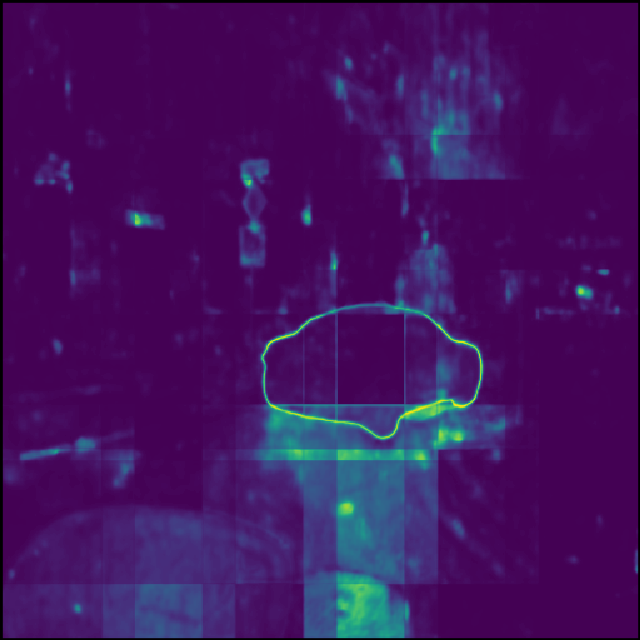}\end{tabular}&\begin{tabular}[b]{@{}c@{}}\parbox[b]{\figcellw}{\centering\scriptsize Ground truth}\\[2pt]\includegraphics[width=\figcellw]{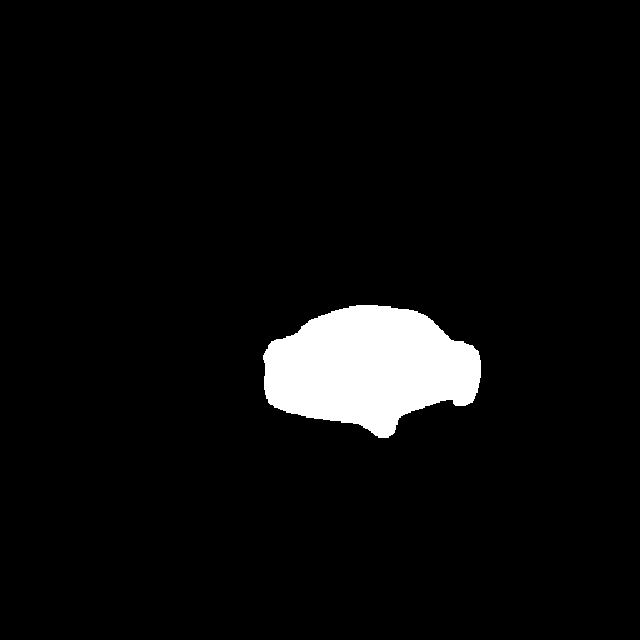}\end{tabular}\\[4pt]
\end{tabular}\\
\begin{tabular}{@{}ccccc@{}}
\begin{tabular}[b]{@{}c@{}}\parbox[b]{\figcellw}{\centering\scriptsize 5. Heatmap overlay}\\[2pt]\includegraphics[width=\figcellw]{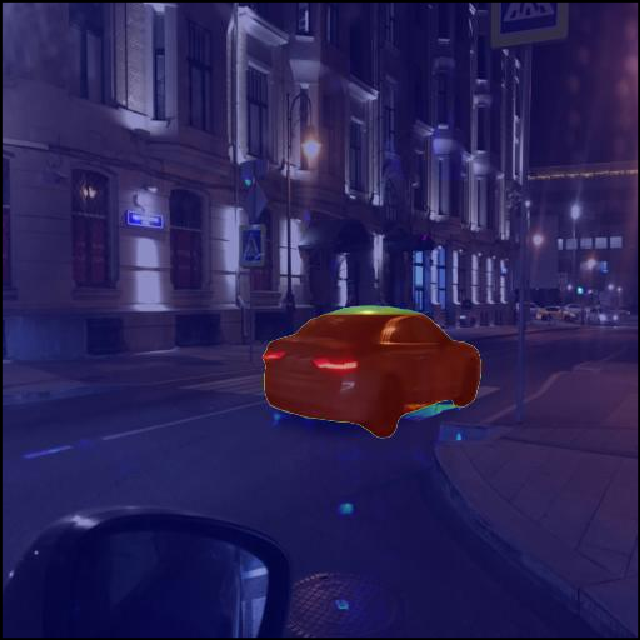}\end{tabular}&\begin{tabular}[b]{@{}c@{}}\parbox[b]{\figcellw}{\centering\scriptsize 6. Binary mask + boxes}\\[2pt]\includegraphics[width=\figcellw]{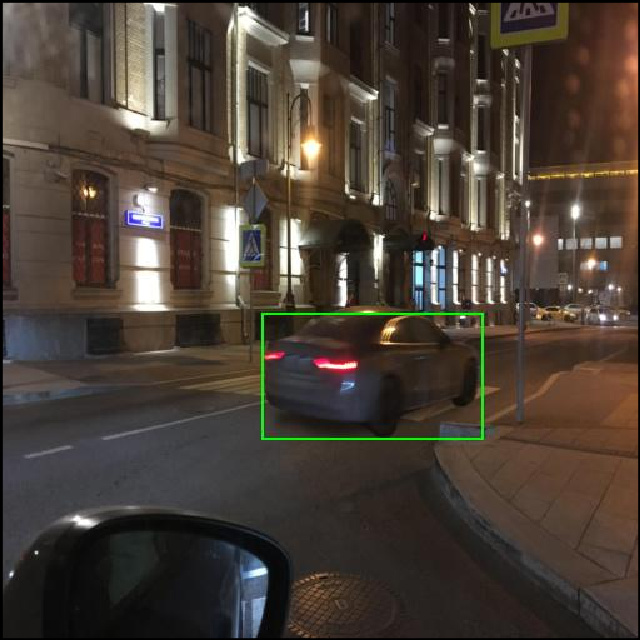}\end{tabular}&\begin{tabular}[b]{@{}c@{}}\parbox[b]{\figcellw}{\centering\scriptsize 7. Region crop 1}\\[2pt]\includegraphics[width=\figcellw]{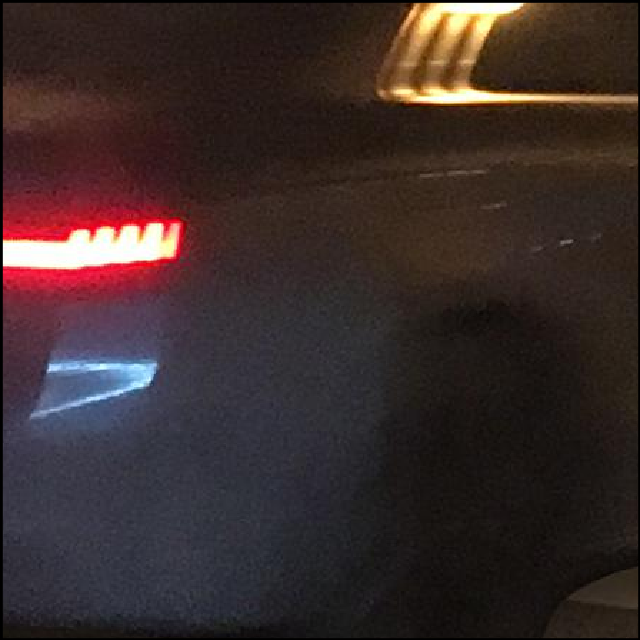}\end{tabular}&\begin{tabular}[b]{@{}c@{}}\parbox[b]{\figcellw}{\centering\scriptsize 8. Depth (Depth-Anything-V2)}\\[2pt]\includegraphics[width=\figcellw]{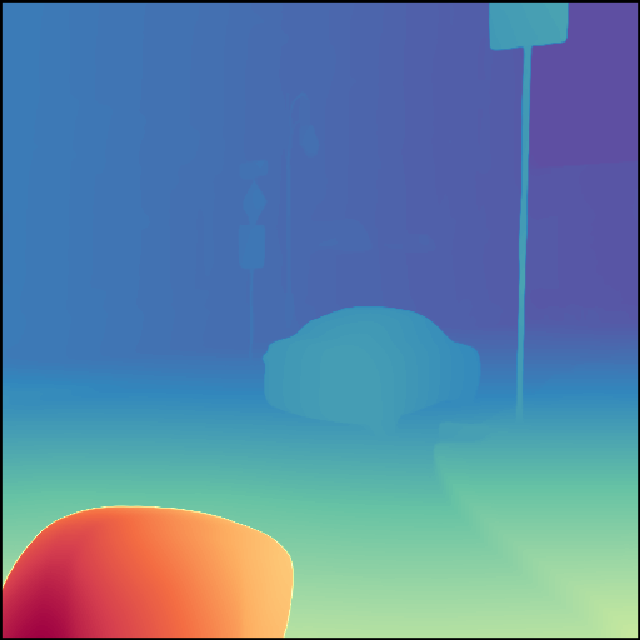}\end{tabular}&\begin{tabular}[b]{@{}c@{}}\parbox[b]{\figcellw}{\centering\scriptsize 9. Depth discontinuities}\\[2pt]\includegraphics[width=\figcellw]{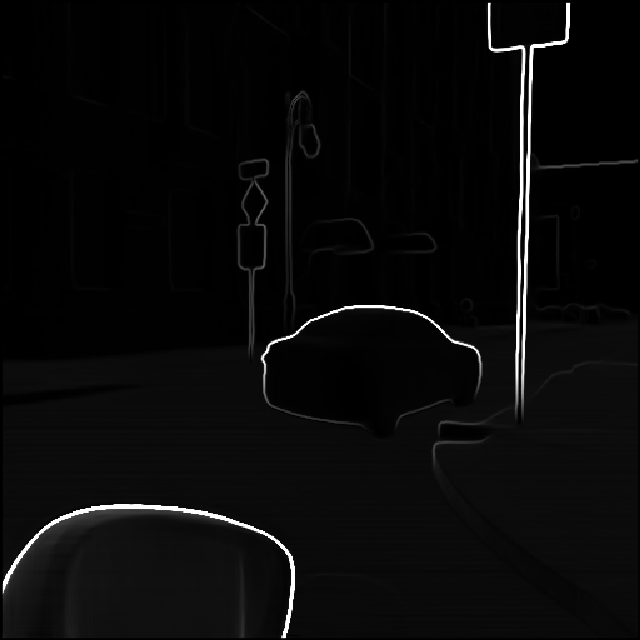}\end{tabular}\\
\end{tabular}\\[6pt]
\begin{minipage}[t]{.38\linewidth}\centering{\scriptsize 10. Regional forensic cues (inside flagged region)}\\[2pt]
\begin{tikzpicture}\begin{axis}[xbar, width=\linewidth, height=4.2cm, xmin=0, xmax=1, bar width=5pt,
  symbolic y coords={noise,isolation forest,noise wavelet,texture lbp,contrast enhancement,cfa,copy move,ela,bit plane lsb}, ytick=data, y tick label style={font=\tiny}, x tick label style={font=\tiny},
  axis x line*=bottom, axis y line*=left, xmajorgrids, grid style={black!12}, enlarge y limits=0.07,
  nodes near coords, nodes near coords style={font=\tiny, /pgf/number format/.cd, fixed, zerofill, precision=2}]
\addplot[fill=cvprblue!80, draw=none] coordinates {(0.346,noise) (0.353,isolation forest) (0.360,noise wavelet) (0.372,texture lbp) (0.408,contrast enhancement) (0.413,cfa) (0.473,copy move) (0.545,ela) (0.588,bit plane lsb)};
\end{axis}\end{tikzpicture}\end{minipage}\hfill
\begin{minipage}[t]{.6\linewidth}{\scriptsize 11. Reasoner report (Qwen2.5-VL-7B + LoRA), abridged}\\[2pt]
\parbox[c]{\linewidth}{\raggedright\tiny\ttfamily\linespread{0.9}\selectfont \{\\\relax ~"evidence\_check": "consistent",\\\relax ~"prediction": "manipulated",\\\relax ~"confidence": 1.0,\\\relax ~"manipulation\_type": "splicing",\\\relax ~"regions": [\\\relax ~~[\\\relax ~~~209,\\\relax ~~~243,\\\relax ~~~384,\\\relax ~~~349\\\relax ~~]\\\relax ~],\\\relax ~"decision\_factors": [\\\relax ~~"localizer mask response (high): mask\_score=1.000; area\_ratio=0.048",\\\relax ~~"bit plane lsb (medium): cue\_score=0.588",\\\relax ~~"compression inconsistency (medium): cue\_score=0.545",\\\relax ~~"ela (medium): cue\_score=0.545"\\\relax ~]\\\relax \}}\\[3pt]\parbox[c]{\linewidth}{\raggedright\tiny Explanation: The central region shows signs of splicing: the modified area affects the image content. The localizer response there is strong (mask\_score=1.00), supported by bit plane lsb, compression inconsistency, ela cues.}
\end{minipage}

\caption{One 4032$\times$3024 in-domain FantasticReality photograph through the pipeline: the 30 tile windows with their probabilities; the mask, boundary, and uncertainty heads and the ground truth; the overlay, mask boxes, a region crop, depth, and depth edges; the regional cue scores; and the reasoner's JSON report (abridged).}
\label{fig:vis-walk}
\end{figure*}

\begin{figure*}[p]
\centering
\ifdefined\figcellw\else\newlength{\figcellw}\fi
\setlength{\figcellw}{\dimexpr(.5\linewidth-3pt)/3\relax}
\setlength{\tabcolsep}{0.5pt}\renewcommand{\arraystretch}{0}
\begin{tabular}{@{}ccc@{\hspace{6pt}}l@{}}
\parbox[b]{\figcellw}{\centering\scriptsize Input}&\parbox[b]{\figcellw}{\centering\scriptsize Ground truth}&\parbox[b]{\figcellw}{\centering\scriptsize Localizer 1.000 (manipulated)}&\parbox[b]{.48\linewidth}{\scriptsize Reasoner overrules a confident, correct localizer}\\[2pt]
\adjustbox{valign=c}{\includegraphics[width=\figcellw]{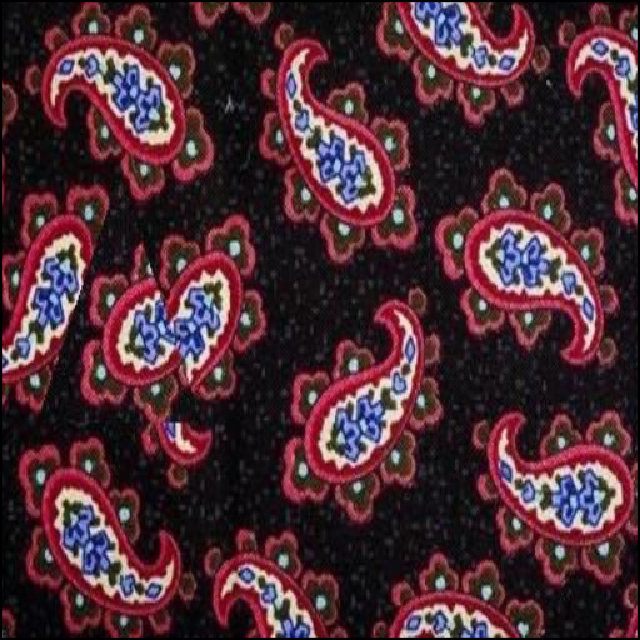}}&\adjustbox{valign=c}{\includegraphics[width=\figcellw]{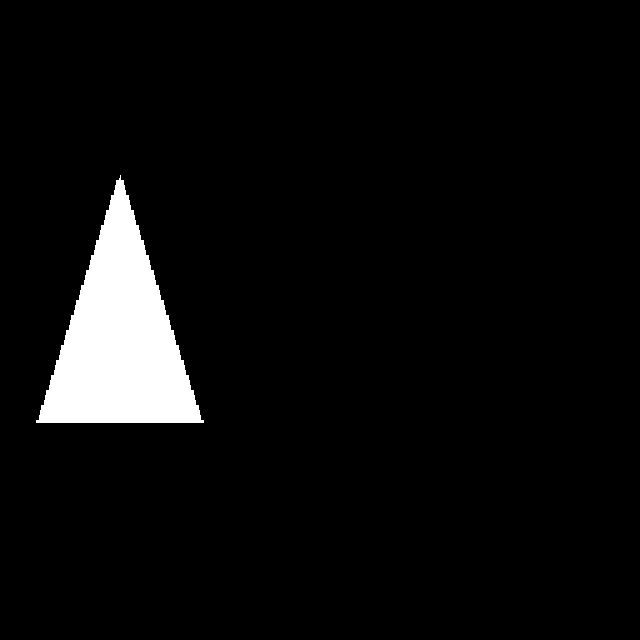}}&\adjustbox{valign=c}{\includegraphics[width=\figcellw]{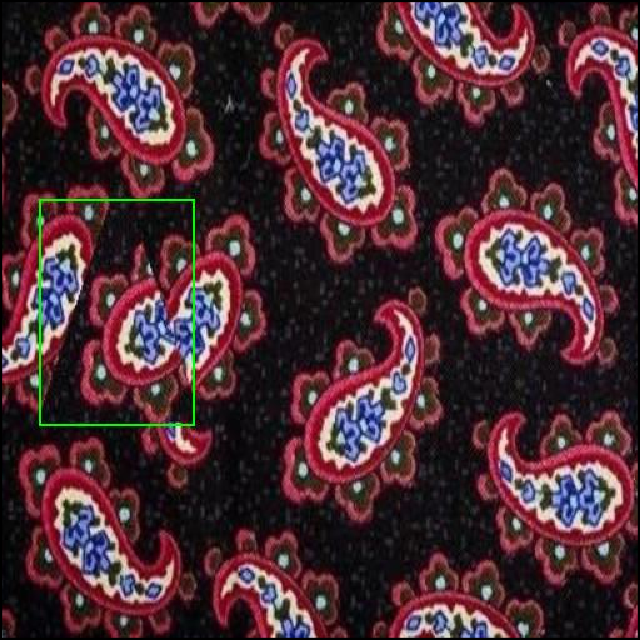}}&\parbox[c]{.48\linewidth}{\raggedright\tiny reasoner evidence\_check: misleading\\\relax reasoner verdict: authentic (confidence 0.2)\\\relax \rule{0pt}{.6ex}\\\relax 1. Whether the picture has been tampered with / Description of the tampered area: The picture has not been tampered with. It is a picture taken directly by the camera.  2. Judgment basis: The image displays a patterned fabric with a consistent and repeating design. The colors and patterns are uniform throughout, with no signs of duplication or mirroring that would suggest a copy and paste operation. The edges of the patterns are smooth and continuous, with no unnatural pixel distribution or jagged edges that would indicate tampering. The resolution appears consistent across the entire image, with no areas of blurring or excessive compression that would suggest manipulation. The perspective and scale of the patterns are consistent with what would be expected on a flat surface, and there are no odd reflections or shadows that would imply editing. There is no text or logos present to assess for tampering. Lastly, the image does not violate any physical laws; the patterns are symmetrical and follow a natural, repeating pattern that would be expected in a real-world scenario. If placed among tampered images, this image would stand out as authentic due to the absence of common tampering indicators such as inconsistent resolution, unnatural edges, or suspicious perspective.}
\end{tabular}

\caption{A held-out CASIA v1 copy-move on a repeating pattern. The localizer is confident and correct (score 1.000), but the balanced reasoner marks the evidence misleading and calls the image authentic, the failure mode analyzed in Table~\ref{tab:bands}.}
\label{fig:vis-overrule}
\end{figure*}

\clearpage

\end{document}